\documentclass[11pt]{article}
\usepackage[T1]{fontenc}
\usepackage{lmodern,microtype}
\usepackage[margin=1in]{geometry}
\usepackage{amsmath,amssymb,amsthm,mathtools}
\usepackage{enumitem,booktabs,needspace}
\usepackage{xcolor}
\usepackage{tikz}
\usetikzlibrary{arrows.meta,calc}
\usepackage[colorlinks=true,linkcolor=blue!55!black,citecolor=blue!55!black,
  urlcolor=blue!55!black]{hyperref}
\usepackage[nameinlink,noabbrev]{cleveref}
\usepackage{fancyhdr}
\numberwithin{equation}{section}
\newtheorem{theorem}{Theorem}[section]
\newtheorem{lemma}[theorem]{Lemma}
\newtheorem{proposition}[theorem]{Proposition}
\newtheorem{corollary}[theorem]{Corollary}
\theoremstyle{definition}
\newtheorem{definition}[theorem]{Definition}
\theoremstyle{remark}
\newtheorem{remark}[theorem]{Remark}

\newcommand{\R}{\mathbb R}
\newcommand{\E}{\mathbb E}
\newcommand{\Prob}{\mathbb P}
\newcommand{\HS}{\mathrm{HS}}
\newcommand{\normbar}{\mathchoice{\big\Vert}{\Vert}{\Vert}{\Vert}}
\newcommand{\norm}[1]{\mathopen{\normbar}#1\mathclose{\normbar}_2}
\newcommand{\opnorm}[1]{\left\|#1\right\|}
\newcommand{\hsnorm}[1]{\left\|#1\right\|_{\HS}}
\newcommand{\ip}[2]{%
  \mathopen{\mathchoice{\big\langle}{\langle}{\langle}{\langle}}%
  #1,#2%
  \mathclose{\mathchoice{\big\rangle}{\rangle}{\rangle}{\rangle}}}
\newcommand{\pos}[1]{(#1)_+}
\newcommand{\ind}{\mathbf 1}

\newcommand{\varalpha}{{\mathord{\text{\usefont{U}{eur}{m}{n}\symbol{11}}}}}

\DeclareMathOperator{\diag}{diag}
\DeclareMathOperator{\tr}{tr}
\DeclareMathOperator{\Var}{Var}
\DeclareMathOperator{\vecop}{vec}
\title{Deep Networks Learn Gaussian Mixtures\\
at Near Optimal Separation}
\author{Konstantin Tikhomirov\footnote{Department of Mathematical Sciences, Carnegie Mellon University. Email: ktikhomi@andrew.cmu.edu.}}
\date{}

\begin{document}
\maketitle

\begin{abstract}
This work is an exposition of an AI-generated mathematical argument.

Consider a fully connected neural network with leaky ReLU activations
and any fixed number \(L\ge2\) of hidden layers, each of width \(m\).
Assume that \(m\) is even and satisfies
\(C_w'\bigl(\log n+\log(2/\varepsilon)\bigr)\le m\le C_w n\),
where \(n\) is the input dimension and \(\varepsilon\) is the target
misclassification probability.
We study binary classification for a balanced Gaussian mixture
\(X=aYu+G\), where \(G\sim N(0,\Sigma)\) and
\(Y\sim\mathrm{Unif}\{-1,1\}\) are independent, \(u\) is an unknown
unit vector, and \(\Lambda^{-1}I_n\preceq\Sigma\preceq\Lambda I_n\)
for fixed \(\Lambda\ge1\).

Starting from Gaussian initialization, all hidden layers are trained
jointly by minibatch stochastic gradient descent on the logistic loss,
using fresh observations at each step. The output layer is fixed.
It is proved that, provided \(a\ge\widehat C\sqrt{\log(2/\varepsilon)}\),
with high probability over initialization and training,
the resulting network has classification accuracy at least
\(1-\varepsilon\). The dimension-free assumption on $a$ matches
the optimal classifier up to a constant factor as
\(\varepsilon\to0\). In particular, for fixed target accuracy and
constant separation satisfying the above bound, logarithmic hidden width
and \(O(n\log n)\) training observations suffice.
\end{abstract}

\tableofcontents

\section{Introduction}

\subsection{Motivation}

One of major problems in mathematical theory of neural networks is to
explain when a gradient-based training produces a classifier that predicts
unseen observations accurately. 
There is a very large and growing body of literature 
dealing with various aspects of the problem, 
involving different neural net architectures, 
multiple models of the input data, and varying training schemes.

Consider a balanced Gaussian mixture in $\R^n$:
\[
 X=aYu+G,\qquad
 Y\sim{\rm Unif}\{-1,1\},\qquad G\sim N(0,\Sigma),\qquad \Lambda^{-1}I_n\preceq\Sigma\preceq\Lambda I_n,
\]
where \(Y\) and \(G\) are independent, \(u\in\R^n\) is an unknown unit
vector, and $\Lambda\geq 1$.
This is a classical model for two overlapping classes,
for which the optimal classifier is linear, with classification error
\(\Phi(-a\sqrt{u^\top\Sigma^{-1}u})\), where \(\Phi\) is the standard
normal distribution function. In particular, as \(\varepsilon\to0\),
the minimum separation parameter \(a\) required to achieve classification
error at most \(\varepsilon\) is
\(\Theta_\Lambda(\sqrt{\log(1/\varepsilon)})\).

For the above Gaussian mixture, a single neuron
can learn the model using classical gradient methods \cite{Bishop,BV}.
Nevertheless, obtaining matching learning and generalization
guarantees in the context of deep networks
is highly non-trivial.
While the classification problem itself admits a linear solution, a deep
network must acquire and preserve the relevant information through
multiple successive nonlinear transformations. 

As an illustration of the complexity of the problem, 
take \(\Sigma=I_n\). Consider a network of width \(m\) and let
\(E\) be the row space of its first $m\times n$ weight matrix. The network ``sees''
a fresh input \(X\) only through its
orthogonal projection \(P_E X\) onto \(E\).
It can be checked that
under Gaussian initialization with i.i.d \(N(0,1/n)\) variables in the
first weight matrix, the second moment $\E\norm{P_{E}u}^2=\frac mn=o(1)$
at the start of the training, as long as \(m=o(n)\).
On the other hand, at constant separation $a$, the first layer must develop 
a large constant magnitude of the projection $\norm{P_Eu}$
for a $99\%$ classification guarantee.
The problem is whether gradients propagated through all the other
layers can produce this change in the first layer while those layers
are themselves being trained.

In this paper, we study the above classification problem under the
following assumptions.
\begin{itemize}
    \item Fully connected networks with an arbitrary fixed number
    \(L\ge2\) of hidden layers.
    \item Joint training of all hidden layers by minibatch stochastic
    gradient descent.
    \item Hidden layers' width ranging from logarithmic to linear in the
    input dimension.
\end{itemize}
Our goal is to recover, up to a constant factor, the optimal dependence
of the separation parameter $a$ on the target classification error.
In particular, we seek a \(99\%\) classification guarantee under a
dimension-free separation assumption.
To the best of our knowledge, no previous result provides such a
guarantee under the above assumptions simultaneously.

\subsection{Contributions}

The paper provides a classification guarantee for fully connected
networks with any fixed number \(L\ge2\) of hidden layers of common
width \(m\) and leaky ReLU activations. 
All hidden weight matrices are trained jointly by the
minibatch SGD on the logistic loss, using fresh observations at each
step. The output layer is frozen. Upon initialization,
the hidden matrices have
independent Gaussian entries with variance equal to the reciprocal
of the incoming dimension. Both zero biases and biases
initialized at zero and trained jointly with the weights are treated in this work.

Theorem~\ref{thm:main} gives the following parameter range. Fix the
depth, the leaky ReLU slope \(0<\varalpha<1\), the covariance spectral bound
\(\Lambda\), and a width coefficient \(C_w\).
For an accuracy parameter
\(0<\varepsilon<1\) and for sufficiently large \(n\), the hidden width $m$ may be any even integer satisfying
\[
 C_w'\bigl((K+1)\log n+\log(2/\varepsilon)\bigr)
 \le m\le C_w n,
\]
and the separation parameter $a$ is required to satisfy
\(a\geq \widehat C\sqrt{\log(2/\varepsilon)}\),
where \(C_w'\) and \(\widehat C\) depend
only on \(\varalpha,L,\Lambda,C_w\).
For any batch size \(1\le B\le n\), and at the largest learning rate
allowed by the theorem, the number of updates \(T\) and the total number
of training observations \(BT\) satisfy
\[
 \begin{aligned}
 T&=O\,\Big(e^{C\sqrt{\log(2/\varepsilon)}}\,
        (m+a_{ub}^2)(1+(n+a_{ub}^2)/B)\Big),\\
 BT&=O\,\Big(e^{C\sqrt{\log(2/\varepsilon)}}\,
        (m+a_{ub}^2)(n+a_{ub}^2)\Big),
 \end{aligned}
\]
where \(a_{ub}\) is a
given upper bound on the separation parameter \(a\).
In particular, \emph{\(O(n\log n)\) training observations suffice at
logarithmic hidden width and constant separation}.

\begin{table}[!ht]
\centering
\begin{tabular}{@{}cccc@{}}
\toprule
Target classif.\ error $\varepsilon$ & Separation \(a\) & Width \(m\) & Total training observ.\ \(BT\)\\
\midrule
Constant & \(\Theta(1)\) & \(\Theta(\log n)\) & \(O(n\log n)\)\\
\(n^{-p}\) & \(\Theta(\sqrt{\log n})\) & \(\Theta(\log n)\) & \(n^{1+o(1)}\)\\
Constant & \(\Theta(1)\) & \(\Theta(n)\) & \(O(n^2)\)\\
\(n^{-p}\) & \(\Theta(\sqrt{\log n})\) & \(\Theta(n)\) & \(n^{2+o(1)}\)\\
\bottomrule
\end{tabular}
\caption{Some bounds from the main Theorem~\ref{thm:main} at the largest admissible
learning rate. Here \(p>0\) is fixed, and $\varepsilon$ and $a$ are assumed
to satisfy the above constraint $a\geq \widehat C\sqrt{\log(2/\varepsilon)}$.}
\end{table}

As another illustration, if it is known ahead of training that the separation parameter $a$
ranges between $\widehat C\sqrt{\log(2/\varepsilon)}$ and $\sqrt{n}$
then the theorem guarantees at least $1-\varepsilon$ classification accuracy
after \(O_\varepsilon(n^2/B)\) steps with learning rate $\eta=\Theta_\varepsilon(B/n^2)$.
Comparison with the Bayes error shows that the dependence of the
{\it required separation} on \(\varepsilon\) is optimal up to a constant
factor.

One of the main elements of the proof is controlling the change in
the population risk under discrete SGD updates, given the non-smoothness
of the leaky ReLU activation. By averaging over the Gaussian input within
each class, we obtain a quadratic bound on the error of the first order
approximation of the population risk. The dependence of this bound on the
width $m$ determines how large a learning rate we can use to obtain the
sample bounds above (see Remark~\ref{rem:risk-regularity}).

\subsection{Related work}
\label{sec:context}

A number of influential results provide rigorous foundations for training deep
networks. The neural tangent kernel was introduced in~\cite{JGH}.
In~\cite{Lee} it is shown that
in the infinite width limit, the network's linearization at initialization
governs the training dynamics.
Convergence guarantees for gradient methods in sufficiently
overparameterized deep networks were established
in~\cite{AZLS,DuDeep,ZCZG}. These advances
motivate seeking generalization guarantees that
combine {\it moderate width} with a {\it sharp dependence} of classification error
on parameters of the input model.

\smallskip

In the usual
terminology in the literature, a \emph{two layer} network has one
hidden layer, and a \emph{three layer} network has two hidden layers.

\paragraph{Shallow networks.}
Rigorous learning and generalization guarantees for neural networks
with one hidden layer trained with various types
of gradient descent were considered, among others, in
\cite{APVZ} (learning low degree polynomials),
\cite{Solt} (learning ReLU function by projected gradient descent),
\cite{Zhong} (recovering teacher networks with one hidden layer);
\cite{BGMS} (generalization guarantees for SGD on a
leaky ReLU network with linearly separable data);
\cite{LiLiang} (SGD on ReLU
networks for mixtures of well-separated distributions);
\cite{BGJ} (Gaussian mixture classification);
\cite{FCG} (learning with adversarial label noise and arbitrary hidden
width); \cite{DuShallow} (convergence of gradient descent
to zero training loss); \cite{Arora} (learnability of a broad class of smooth functions);
\cite{CB,MMN,RVE,SS} (mean field analysis);
\cite{Glasgow} (XOR learning); \cite{DLS} (learning beyond NTK/linear/lazy regime);
\cite{JT,LWYZ,TT} (shallow networks of polylogarithmic width).
Among closely relevant works
is~\cite{FCG} which obtains
generalization guarantees for leaky ReLU networks
by controlling the inner product of the score gradient with a suitably
chosen rank one matrix.

\paragraph{Deep networks near initialization.}
Dynamics of gradient descent training in relatively close vicinity from
parameter initialization, including the 
neural tangent kernel (NTK) framework \cite{JGH},
has been actively studied.
Among many others, we refer to works
\cite{AAK}, \cite{AZLL}, \cite{AZLS}, \cite{CG}, \cite{CCZG}, 
\cite{Daniely}, \cite{DuDeep}, \cite{Lee}, \cite{LLGY}, \cite{TTM}, \cite{XZ},
and \cite{ZCZG}.
Our analysis also relies on controlling the training trajectory in a
neighborhood of initialization. The main quantitative distinctions
concern the required network width and the dependence of the classification
guarantee on the separation parameter. We discuss these distinctions
for several closely related results below.

\paragraph{Other approaches to deep network training.}
Mean field analyses cover three layer networks~\cite{PN} and networks
of arbitrary fixed depth~\cite{NP}. In the setting of \cite{NP}, 
the generalization guarantees assume correlated initialization and
give no explicit bounds on the training time or sample size needed to
attain a prescribed classification accuracy. Further, the work~\cite{NDL}
studies nonlinear feature learning by layer-wise gradient descent (for networks 
with two hidden layers).
Works \cite{MS} and \cite{AZLi} provide theoretical guarantees for
deep networks under non-standard modifications of gradient descent.

\paragraph{Comparison with \cite{CCZG}.}
The result of Chen, Cao, Zou,
and Gu~\cite{CCZG} bounds the trained network's classification error in terms
of the smallest empirical logistic loss over a reference family of
predictors, called the \emph{comparator class} \(\mathcal F_R\).
For any fixed number \(L\ge2\) of hidden layers, this family consists of the initialized score
plus its first order change under parameter increments (i.e first order Taylor approximation), 
with each weight matrix increment having the Hilbert--Schmidt norm at most
\(R/\sqrt m\). 
Their sufficient width condition is
\(m=\widetilde\Omega(R^8)\) at fixed \(L\).
For \(m=n\), this permits at most \(R=O(n^{1/8})\),
i.e, for $m=n$, the weight change at most $n^{-3/8}$
in the Hilbert--Schmidt norm.
It can be checked that for constant, or slowly growing \(a\),
this allowed departure from initialization is not sufficient
to accurately classify our Gaussian mixture\footnote{The paper \cite{CCZG}
deals with normalized inputs; considering $X/\norm X$ in place of $X$
does not change the stated conclusion.}.

\paragraph{Comparison with \cite{TTM}.}
Taheri, Thrampoulidis, and Mazumdar~\cite{TTM}
prove generalization bounds for deep smooth networks trained by gradient
descent. For \(m=n\), their first theorem~\cite[Theorem~2.1]{TTM}
effectively restricts movement, expressed in our
coordinates as
$
 \norm{\theta-\theta_0}\lesssim n^{-1/2+1/(6L+4)}.
$
This neighborhood is too small to obtain a strong classification guarantees
when the separation parameter \(a\) is constant or grows sufficiently slowly.
On the other hand, the noisy data theorem~\cite[Theorem~2.3]{TTM}
instead requires \(m\ge C\,N^{3L+3}\), where \(N\) is sample size
and \(L\) controls depth. This latter condition does not
cover \(m=O(n)\) 
in our Gaussian mixture setting for constant or slowly growing $a$
since $99\%$ classification accuracy in that case requires the sample size of order 
at least $n^{1-o(1)}$.

\paragraph{Comparison with \cite{LLGY}.}
Li, Lei, Guo, and Ying~\cite{LLGY}
prove generalization bounds for gradient descent on deep ReLU networks.
Their generalization theorem~\cite[Theorem~2]{LLGY} requires, in
particular, \(m\gtrsim N^3n\), where \(N\) is sample size and \(n\)
is input dimension, with additional depth dependent
factors. Thus the stated
generalization results do not cover the range \(m=O(n)\) as the sample
size grows.

\paragraph{Comparison with \cite{ZWWLKY}.}
Zhou, Wang, Wagner, Lei, Kloft, and Ying~\cite{ZWWLKY}
obtain optimal squared loss rates
for deep networks with bounded twice differentiable
activations.
At fixed depth and confidence, their SGD theorem~\cite[Theorem~4]{ZWWLKY}
requires, in particular, $m\gtrsim n(\eta T)^5\log^2 m$, with $\eta T\ge1$
where $\eta$ is the learning rate.
Thus the required width is at least of order \(n\log^2 n\), which
excludes the range \(m=O(n)\). The smoothness assumptions also exclude
leaky ReLU.

\section{Input data, network architecture, and main theorem}
\label{sec:model}

By \(\vecop W\) we denote matrix vectorization,
stacking columns of the matrix $W$.
Matrix norm without
a subscript is the spectral norm, and the subscript HS denotes the Hilbert--Schmidt norm.
Expectation subscripts specify the variables being averaged. In particular,
\(\E_{X,Y}\) means expectation with respect to an observation $(X,Y)$.

\subsection{Input data}

Fix parameter
\(\Lambda\ge1\).
Let \(\Sigma\) be any positive definite matrix satisfying
\(\Lambda^{-1}I_n\preceq\Sigma\preceq \Lambda\,I_n\),
and let $u$ be a unit vector in $\R^n$.
The input data distribution is
\begin{equation}
 Y\sim\operatorname{Unif}\{-1,1\},\qquad
 G\sim N(0,\Sigma),\qquad X=aYu+G,
 \label{eq:data}
\end{equation}
with \(Y\) and \(G\) independent,
with a deterministic ``amplitude'' \(a\), which may grow with
\(n\). 
Everywhere throughout this paper, $G$ 
and $X$ have distributions given by \eqref{eq:data}.
We note that the optimal (linear) classifier 
for this model is given by
\[
\widehat Y(x)=\operatorname{sgn}\,\bigl(u^\top\Sigma^{-1}x\bigr),
\]
with the classification error
\[
\mathbb P\{\widehat Y(X)\ne Y\}
=\Phi\!\left(-a\sqrt{u^\top\Sigma^{-1}u}\right),
\]
where $\Phi$ denotes the c.d.f of standard Gaussian.
Throughout the paper, a target upper bound for misclassification
error is denoted by $\varepsilon$.
Thus, the optimal classifier $\hat Y$
has at most $\varepsilon$ misclassification probability
whenever $a\geq C_\Lambda\,\sqrt{\log(2/\varepsilon)}$,
for an appropriate constant $C_\Lambda>0$
depending on $\Lambda.$
This optimal interdependence between $a$ and $\varepsilon$
is the reference point in our analysis.

\subsection{Architecture of the neural net}\label{ss:architecture}

Fix parameters
$$
0<\varalpha<1,\quad L\ge2.
$$
All \(L\) hidden layers have the same even width \(m\);
the input dimension is \(n\). Put
\[
 \sigma(s)=\max\{s,\varalpha s\},\qquad \sigma'(0):=\varalpha,
 \qquad
 b_j=\begin{cases}m^{-1/2},&j\le m/2,\\-m^{-1/2},&j>m/2.\end{cases}
\]
The vector of output weights \(b\) is fixed throughout training. For
\(W^{(1)}\in\R^{m\times n}\),
\(W^{(\ell)}\in\R^{m\times m}\) for \(2\le\ell\le L\), and
\(c^{(\ell)}\in\R^m\), the
complete forward pass is
\begin{equation}
 h^{(0)}(x)=x,\;\;
 z^{(\ell)}(x)=W^{(\ell)}h^{(\ell-1)}(x)+c^{(\ell)},\;\;
 h^{(\ell)}(x)=\sigma(z^{(\ell)}(x)),\;\;
 f(x)=b^\top h^{(L)}(x),
 \label{eq:forward}
\end{equation}
where in the definition of $h^{(\ell)}$'s the 
leaky ReLU activation function $\sigma$
is applied coordinatewise.
Equivalently, as an explicit function of its input,
the neural net is given by
\[
 f(x)=b^\top\sigma\!\left(W^{(L)}
 \sigma\!\left(W^{(L-1)}\cdots
 \sigma(W^{(1)}x+c^{(1)})\cdots+c^{(L-1)}\right)+c^{(L)}\right).
\]
The corresponding binary classifier is
$$
x \longrightarrow \operatorname{sgn}\,f(x).
$$
During the training, we will use subscripts
for the parameters $W^{(\ell)}$ and $c^{(\ell)}$
to denote time or a point in the parameter space.

\medskip

We will consider two parameter spaces in this work.
\begin{itemize}
\item 
For the setting of zero biases, we take
\(c^{(\ell)}=0\) at every time and define the network parametrization
\(\theta=(\vecop W^{(1)},\ldots,\vecop W^{(L)})\).
\item 
With trained biases, we append
\((c^{(1)},\ldots,c^{(L)})\) to the above vector. 
\end{itemize}
Thus
\(\theta\) has \(mn+(L-1)m^2\) coordinates without biases and
\(mn+(L-1)m^2+Lm\) with trained biases.
We will often write $f_\theta$ to emphasize dependence
on the trained parameters.

\medskip

\noindent {\bf Initialization.}
At time zero, the entries of \(W_{\theta_0}^{(1)}\) have distribution
\(N(0,1/n)\), and the entries of \(W_{\theta_0}^{(\ell)}\),
\(2\le\ell\le L\), have distribution \(N(0,1/m)\).
All entries of all hidden weight matrices are mutually independent.
For trained biases, every bias is initialized at zero.

\subsection{Training scheme}\label{sec:training oskfjns}

We write \(h_\theta^{(\ell)}(x)\) and \(z_\theta^{(\ell)}(x)\)
for the quantities in \eqref{eq:forward} evaluated at input
\(x\) and parameter \(\theta\). Let
$$
 \mathcal{L}(s)=\log(1+e^{-s})
$$
be the logistic loss, and set 
\begin{equation}\label{eq:rho}
\rho(s)=(1+e^s)^{-1}=-\mathcal{L}'(s),\qquad
\rho_\theta(x,y)=\rho(yf_\theta(x))=-\mathcal{L}'(yf_\theta(x)).
\end{equation}
Define the population risk by
\[
 R(\theta)=\E_{X,Y}\mathcal{L}(Yf_\theta(X)),
\]
where the pair $(X,Y)$ is given by \eqref{eq:data} and is independent of training and initialization.
For each input \(x\) and for every $1\leq \ell\leq L$, 
define the diagonal $m\times m$ matrix
\begin{equation}\label{eq:activation-derivatives}
 D_\theta^{(\ell)}(x)
 =\diag\!\left(\sigma'(z_{\theta,1}^{(\ell)}(x)),\ldots,
                    \sigma'(z_{\theta,m}^{(\ell)}(x))\right).
\end{equation}
The vectors used in the backward pass are defined recursively by
\begin{equation}
\label{eq: vvectors}
 \begin{split}
 &v_\theta^{(L)}(x)=D_\theta^{(L)}(x)\,b,\\
 &v_\theta^{(\ell)}(x)
 =D_\theta^{(\ell)}(x)\,\bigl(W^{(\ell+1)}\bigr)^\top
                         v_\theta^{(\ell+1)}(x)
                    \quad(1\le\ell<L).
 \end{split}
\end{equation}
The vector
\(v_\theta^{(\ell)}(x)\) measures the first order change in the
output $f_\theta(x)$ 
when the preactivation at layer \(\ell\) is perturbed and
the subsequent layers are recomputed, keeping the
parameters in those layers fixed.

\begin{lemma}[Sample gradients]\label{lem:sample-gradients}
Fix \(\theta\), \(x\in\R^n\), and \(y\in\{-1,1\}\). If
\(z_{\theta,j}^{(k)}(x)\ne0\) for every hidden layer \(k\) and
neuron \(j\), then, for every \(1\le\ell\le L\),
\begin{equation}
 \begin{aligned}
 -\nabla_{W^{(\ell)}}\mathcal{L}(yf_\theta(x))
     &=y\,\rho_\theta(x,y)\,v_\theta^{(\ell)}(x)
                           \bigl(h_\theta^{(\ell-1)}(x)\bigr)^\top,\\
 -\nabla_{c^{(\ell)}}\mathcal{L}(yf_\theta(x))
     &=y\,\rho_\theta(x,y)\,v_\theta^{(\ell)}(x),
 \end{aligned}
 \label{eq:sample-gradients}
\end{equation}
where we use the convention \(\sigma'(0)=\varalpha\).
In particular, writing \(W_{j,:}^{(\ell)}\) for the \(j\)-th row of
\(W^{(\ell)}\),
\begin{equation}
 \begin{aligned}
 -\nabla_{W_{j,:}^{(1)}}\mathcal{L}(yf_\theta(x))
   &=y\,\rho_\theta(x,y)\,v_{\theta,j}^{(1)}(x)\,x^\top,\\
 -\nabla_{W_{j,:}^{(\ell)}}\mathcal{L}(yf_\theta(x))
   &=y\,\rho_\theta(x,y)\,v_{\theta,j}^{(\ell)}(x)
        \bigl(h_\theta^{(\ell-1)}(x)\bigr)^\top
        \qquad(2\le\ell\le L),
 \end{aligned}
 \label{eq:sample-row-gradients}
\end{equation}
for every \(1\le j\le m\).
Here, \(\rho_\theta\) is given by \eqref{eq:rho}.
\end{lemma}
The above lemma is standard, and we omit its proof. 

\medskip

With the above remarks, we can formally describe the training scheme.
Let $\eta>0$ be a common learning rate for all trainable parameters.
Choose an integer \(1\le B\le n\). The training observations
\((X_{t,i},Y_{t,i})\), \(t\ge0\), \(1\le i\le B\), are mutually
independent copies of \((X,Y)\) from \eqref{eq:data}. The entire
array is independent of the initialization \(\theta_0\).
Define
\begin{equation}
 \widehat g_t=\frac1B\sum_{i=1}^B
 \nabla_\theta\mathcal{L}(Y_{t,i}f_{\theta_t}(X_{t,i})),
 \qquad \theta_{t+1}=\theta_t-\eta\widehat g_t.
 \label{eq:sgd}
\end{equation}
At points of non-differentiability,
we use the convention \(\sigma'(0)=\varalpha\).
In coordinates, for every hidden layer,
\begin{equation}\label{eq:updates}
\begin{split}
 W_{t+1}^{(\ell)}&=W_t^{(\ell)}+
 \frac\eta B\sum_{i=1}^B Y_{t,i}\,\rho_{\theta_t}(X_{t,i},Y_{t,i})\,
       v_{\theta_t}^{(\ell)}(X_{t,i})
       \bigl(h_{\theta_t}^{(\ell-1)}(X_{t,i})\bigr)^\top,\\
 c_{t+1}^{(\ell)}&=c_t^{(\ell)}+
 \frac\eta B\sum_{i=1}^B Y_{t,i}\,\rho_{\theta_t}(X_{t,i},Y_{t,i})\,
       v_{\theta_t}^{(\ell)}(X_{t,i})
       \quad\text{when biases are trained}.
\end{split}    
\end{equation}
Thus, the above scheme is a standard minibatch stochastic gradient descent with batch size $B$.

\subsection{Main results}

Our first result gives a classification guarantee for minibatch SGD.

\begin{theorem}[Classification by SGD]\label{thm:main}
Let
$$
0<\varalpha<1,\quad L\ge2,\quad
\Lambda\geq 1,\quad C_w\ge1,
\quad K>0.
$$
There are constants \(\widehat C,C_w',C,c_\eta,c_T>0\) depending only on
\(\varalpha,L,\Lambda,C_w\), and a constant
\(C_0>0\) depending only on \(\varalpha,L,\Lambda,C_w,K\),
with the following property.
Let $0<\varepsilon<1$, let \(n\ge\lceil C_0\log(2/\varepsilon)\rceil\),
let an even integer $m$ satisfy
\begin{equation}
 C_w'\bigl((K+1)\log n+\log(2/\varepsilon)\bigr)\le m\le C_w n,
 \label{eq:width}
\end{equation}
let the covariance matrix $\Sigma$
satisfy
\(\Lambda^{-1}I_n\preceq\Sigma\preceq\Lambda I_n\),
fix a unit direction \(u\in\R^n\), and batch size \(1\le B\le n\).
Suppose that for a known upper bound \(a_{ub}\) we have
\begin{equation}
 \widehat C\,\sqrt{\log(2/\varepsilon)}\le a\le a_{ub}.
 \label{eq:separation-assumption}
\end{equation}
Choose any deterministic learning rate satisfying
\begin{equation}
 0<\eta\le\frac{c_\eta\exp\!\bigl(-2C\sqrt{\log(2/\varepsilon)}\bigr)}
 {(m+a_{ub}^2)(1+(n+a_{ub}^2)/B)},
 \label{eq:learning-rate}
\end{equation}
and run minibatch SGD \eqref{eq:sgd} with the independent observations
specified in Subsection~\ref{sec:training oskfjns} for
\begin{equation}
 T=\left\lfloor\frac{c_T}{\eta}
       \exp\!\bigl(C\sqrt{\log(2/\varepsilon)}\bigr)\right\rfloor
 \label{eq:complexity}
\end{equation}
steps. The following conclusions hold for the network and
initialization specified above, each with probability at least
\(1-n^{-K}\) over initialization and the SGD samples.
\begin{enumerate}[label=(\roman*)]
\item \textbf{Zero biases.} If every hidden bias is fixed at zero,
ordinary SGD (the first formula in \eqref{eq:updates}) satisfies
\begin{equation}
 \Prob_{X,Y}\{\operatorname{sgn}(f_{\theta_T}(X))\ne Y\}\le\varepsilon,
 \label{eq:conclusion}
\end{equation}
where \((X,Y)\) is a fresh observation independent of training.
\item \textbf{Trained biases.} If every hidden bias is initialized at
zero and trained jointly with the weights according
to the second formula in \eqref{eq:updates}, the
same classification bound \eqref{eq:conclusion} holds.
\end{enumerate}
\end{theorem}

\begin{remark}[Dependence of the learning rate on the width]\label{rem:risk-regularity}
The factor \(m+a_{ub}^2\) in the denominator 
of \eqref{eq:learning-rate}
is determined by the quantitative regularity of the population risk.
Specifically, it is shown in Section~\ref{sec:regularity} that there are constants \(r,c,C>0\) depending
only on \(\varalpha,L,\Lambda,C_w\) such that, with probability at least
\(1-Ce^{-cm}\) over the initialization, 
for every pair \(\theta,\widetilde\theta\)
of parameters at distance at most $r$ from $\theta_0$,
\[
 \left|R(\widetilde\theta)-R(\theta)
       -\ip{\nabla R(\theta)}{\widetilde\theta-\theta}\right|
 \le C(m+a^2)\norm{\widetilde\theta-\theta}^2.
\]
For fixed \(a\) and \(L\), the right hand side of the last expression
grows at most linearly with the
width.
Disregarding discrepancies between population and sample gradient,
at constant gradient magnitude the above approximation
guarantees risk decay after a training step as long at the learning rate
has order $O((m+a^2)^{-1})$, with a small underlying constant multiple.
\end{remark}

\begin{remark}[Deterministic training horizon]
Once \(\eta\) is fixed, the horizon \eqref{eq:complexity} is independent
of \(a,a_{ub}\).
At the largest admissible learning rate in \eqref{eq:learning-rate},
\eqref{eq:complexity} gives
\begin{equation}
 \begin{aligned}
 T&=O\!\left(e^{3C\sqrt{\log(2/\varepsilon)}}
              (m+a_{ub}^2)(1+(n+a_{ub}^2)/B)\right),\\
 BT&=O\!\left(e^{3C\sqrt{\log(2/\varepsilon)}}
              (m+a_{ub}^2)(2n+a_{ub}^2)\right).
 \end{aligned}
 \label{eq:max-rate-complexity}
\end{equation}
Here the implicit constants depend only on \(\varalpha,L,\Lambda,C_w\).
\end{remark}

\begin{remark}[Choice of the upper bound]
If \(a\) is known, one can take \(a_{ub}=a\).
Otherwise, for unknown $a\leq a_{ub}$ we get a bound on $T$ polynomial in $a_{ub}$.
For example, if it is known ahead of training that $\widehat C\,\sqrt{\log(2/\varepsilon)}\le a\le 
\sqrt{n}$ then we can take
\[
 \eta=\frac{c_\eta\exp\!\bigl(-2C\sqrt{\log(2/\varepsilon)}\bigr)}
 {(m+n)(1+2n/B)},
\]
which gives \(T=O_\varepsilon(n^2/B)\) and \(BT=O_\varepsilon(n^2)\).
\end{remark}

\begin{remark}[Comparison with optimal classifier]
For fixed \(\Lambda\), the Bayes benchmark stated
above shows that \eqref{eq:separation-assumption} has the optimal
\(\Omega(\sqrt{\log(2/\varepsilon)})\) dependence.
\end{remark}

\begin{remark}[Dependence of $T$ and $\eta$ on the target accuracy]
\label{rem:accuracy-constants}
The factor \(e^{3C\sqrt{\log(2/\varepsilon)}}\) in \eqref{eq:max-rate-complexity}
grows more slowly than any positive power of \(1/\varepsilon\).
\end{remark}

\begin{remark}[Parameter movement]\label{rem:movement}
For either bias convention, on the same event as the classification
guarantee in Theorem~\ref{thm:main},
we show that
\begin{equation}
 \max_{t\le T}\norm{\theta_t-\theta_0}\le r_{\ref{rem:movement}},
 \label{eq:movement}
\end{equation}
where \(r_{\ref{rem:movement}}>0\) depends only on
\(\varalpha,L,\Lambda,C_w\). 
This means that the parameters of the net change 
infinitesimally compared to their initial magnitude,
which scales like $\sqrt{m}$ (considering the Hilbert--Schmidt norm).
In that aspect, the present work
falls into a large body of research dealing with
analysis of neural nets near their initialization point.
\end{remark}

\begin{remark}[First layer movement in the signal direction]
\label{rem:first-layer-movement}
Under the assumptions of Theorem~\ref{thm:main}, let \(\Sigma=I_n\),
fix \(a>0\) and \(0<\varepsilon<1/2\), and suppose \(m=o(n)\).
It can be shown that for either bias convention and all sufficiently large \(n\), with
probability at least \(1-2n^{-K}\) over initialization and training,
\[
 \norm{(W_{\theta_T}^{(1)}-W_{\theta_0}^{(1)})u}
 \ge \frac{\Phi^{-1}(1-\varepsilon)}{2a}.
\]
\end{remark}

\begin{remark}[Relation to lazy training and neural tangent kernel]\label{rem:ntk}
In the terminology of \cite{COB},
lazy training means that the training dynamics are well approximated
by those of the network linearized in its parameters at initialization.
Although \eqref{eq:movement} gives vanishing {\it relative} parameter displacement
as \(m\to\infty\),
and the proof shows that at superlogarithmic width $m$, 
the initialized tangent feature space
contains a classifier with error close to the Bayes error
(see Remark~\ref{rem:tangent-classifier}),
the proof 
does not establish equivalence to training the network linearized at
initialization.
Precise relation of the presented training regime
to linearized/NTK regime is not identified in this work.
\end{remark}

\section{High-level overview of the argument}
\label{sec:overview}

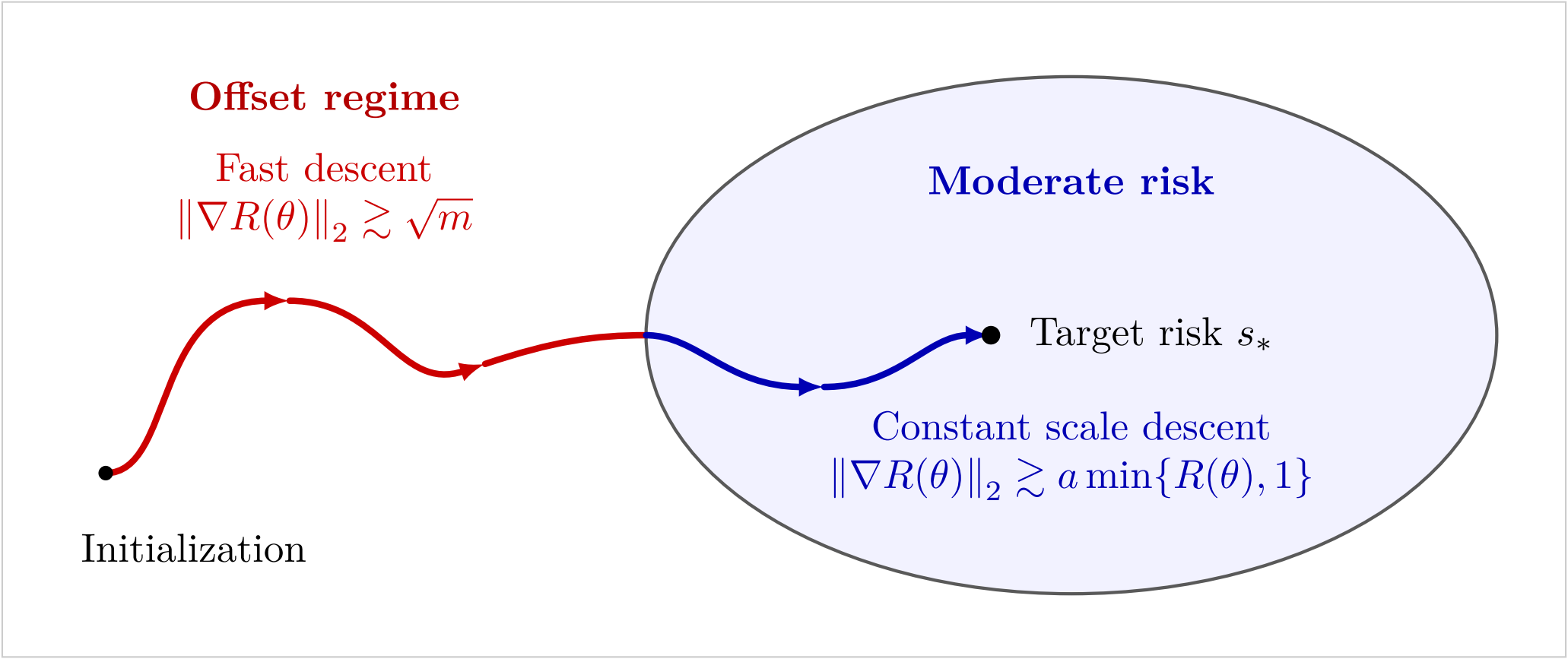
\begin{figure}[!ht]
\centering
\begin{tikzpicture}[x=1cm,y=1cm,font=\small,
  fast/.style={draw=red!80!black,line width=1.6pt,line cap=round},
  moderate/.style={draw=blue!70!black,line width=1.6pt,line cap=round},
  direction/.style={-{Latex[length=2.2mm,width=1.7mm]}}
]
\draw[draw=black!20] (0,0) rectangle (13.6,5.7);
\filldraw[fill=blue!5,draw=black!65,line width=0.8pt]
  (9.3,2.8) ellipse [x radius=3.7cm,y radius=2.25cm];

\coordinate (start) at (0.9,1.6);
\coordinate (crossing) at (5.6,2.8);
\coordinate (target) at (8.6,2.8);
\draw[fast,direction] (start)
  .. controls (1.5,1.6) and (1.3,3.1) .. (2.5,3.1);
\draw[fast,direction] (2.5,3.1)
  .. controls (3.3,3.1) and (3.45,2.3) .. (4.2,2.55);
\draw[fast] (4.2,2.55)
  .. controls (4.8,2.75) and (5.15,2.8) .. (crossing);
\draw[moderate,direction] (crossing)
  .. controls (6.05,2.8) and (6.3,2.35) .. (7.15,2.35);
\draw[moderate,direction] (7.15,2.35)
  .. controls (7.8,2.35) and (8.05,2.8) .. (target);
\fill[black] (start) circle [radius=1.8pt];
\fill[black] (target) circle [radius=2.3pt];

\node[red!70!black,font=\small\bfseries] at (2.8,4.85)
  {Offset regime};
\node[red!80!black,align=center] at (2.8,4.0)
  {Fast descent\\$\norm{\nabla R(\theta)}\gtrsim\sqrt m$};
\node[anchor=west] at (0.55,0.95) {Initialization};
\node[blue!70!black,align=center] at (9.3,4.15)
  {\textbf{Moderate risk}};
\node[blue!70!black,align=center] at (9.3,1.75)
  {Constant scale descent\\$\norm{\nabla R(\theta)}\gtrsim  a\min\{R(\theta),1\}$};
\node[anchor=west] at (8.8,2.8) {Target risk \(s_*\)};
\end{tikzpicture}
\caption{The trajectory is red in the outer ``offset'' regime and turns
blue on entering the moderate risk region, where a first layer
estimate controls convergence to the target risk \(s_*\).
The closed curve represents the
boundary between the two regimes.}
\label{fig:risk-regimes}
\end{figure}

At a high level, the training structure 
is presented in Figure~\ref{fig:risk-regimes}.
The training process has two distinct stages, called the {\it offset}
and {\it moderate risk} regimes in the diagram.
The {\it offset regime} is defined as the part of the training trajectory
in which the risk \(R(\theta_k)\) exceeds
certain $a$--dependent threshold (the threshold
is defined in Lemma~\ref{lem:offset-gradient} of the paper).
It is proved that in the offset regime,
the population gradient has norm at least a constant times \(\sqrt m\).
Thus, the corresponding
risk decrease at each step is at least a constant times \(\eta m\).
This decrease is controlled cumulatively: it is shown that
\(R(\theta_s)-R(\theta_t)\ge c\eta m(t-s)-s_*/400\)
as long as the trajectory between $\theta_s$ and $\theta_t$ remains in
this regime, 
and where $s_*$ is defined by
\[
 s_*=\frac12\log\!\left(1+e^{-F\sqrt{2\log(2/\varepsilon)}}\right),
 \qquad F=\sqrt\Lambda\,(5+4\sqrt{C_w})5^{L-1}
\]
(see Lemma~\ref{lem:energy}).
Thus, while staying within a small neighborhood of initialization,
the training trajectory leads to a parameter value corresponding to a 
{\it moderate} risk.
At that stage the gradient can be bounded from below as
\(\norm{\nabla R(\theta)}\gtrsim a\min\{R(\theta),1\}\).
In particular, below risk one, the risk decrease is of order
\(\eta a^2R(\theta)^2\) after each step.
After $O(\eta^{-1})$ training steps, 
the target population logistic risk is
\(R(\theta)\le s_*\).
Within a permitted neighborhood of initialization, this implies
classification error at most \(\varepsilon\), as is shown in
Lemma~\ref{lem:classification} of this paper.

This short description highlights the following three key features of the proof:
\begin{enumerate}
    \item Lower bounds on the gradient lead to an actual decay of the risk
    with an inverse polynomial learning rate $\eta$ because
    the risk is sufficiently smooth as a function of parameters;
    \item The risk decay is superconstant in the {\it offset} regime;
    \item In the {\it moderate risk} regime, the lower bound on the gradient
    yields quantitative decay down to the fixed positive target \(s_*\) before the trajectory
    leaves the permitted small constant radius neighborhood of $\theta_0$.
\end{enumerate}
Below, we comment on each of the three items separately.

\medskip

{\bf 1. Risk regularity.}
The score $f_\theta(x)$ viewed as a function of parameters $\theta$
for a fixed $x$ is not smooth due to non-differentiability of leaky ReLU
at zero. This makes the problem of establishing risk regularity non-trivial.
The regularity is ultimately obtained via averaging over the
Gaussian input.
In particular, Lemma~\ref{lem:density} bounds
the distribution density 
of any preactivation $z_{\theta,i}^{(\ell)}(Q)$ computed with respect to a
Gaussian input $Q\sim N(\mu,\Sigma)$, {\it uniformly} in a
permitted neighborhood around initialization $\theta_0$ by a dimension- and width-independent
quantity.
This result is further amplified in Lemma~\ref{lem:summed-crossing}
to treat the product $|\dot z_i^{(\ell)}(X)|\ind_{\{|z_{\theta,i}^{(\ell)}(X)|
                         \le |\dot z_i^{(\ell)}(X)|\}}$,
where, for \(\Delta=\widetilde\theta-\theta\),
\[
 \dot z_i^{(\ell)}(X)=
 \left.\frac{d}{ds}z_{\theta+s\Delta,i}^{(\ell)}(X)\right|_{s=0}.
\]
The error in linearizing the activation function on an interval $[z,z+\dot z]$ can be nonzero only if
the segment from \(z\) to \(z+\dot z\) meets zero. In particular,
$
 |\sigma(z+\dot z)-\sigma(z)-\sigma'(z)\dot z|
 \le |\dot z|\ind_{\{|z|\le |\dot z|\}},
$
motivating the study of the product $|\dot z|\ind_{\{|z|\le |\dot z|\}}$.
Summing over the neurons of a given layer $\ell$,
Lemma~\ref{lem:summed-crossing} gives
\[
 \sum_{i=1}^m\E_X\left[
 |\dot z_i^{(\ell)}(X)|\ind_{\{|z_{\theta,i}^{(\ell)}(X)|
                         \le |\dot z_i^{(\ell)}(X)|\}}\right]
 \le C(m+a^2)\norm\Delta^2.
\]
Propagating these errors through the layers and applying
Taylor's formula to the logistic loss yields the quadratic remainder
of Proposition~\ref{prop:taylor} for \(\theta,\widetilde\theta\) in a small
neighborhood of \(\theta_0\),
\[
 \left|R(\widetilde\theta)-R(\theta)
       -\ip{\nabla R(\theta)}{\widetilde\theta-\theta}\right|
 \le C_{\ref{prop:taylor}}(m+a^2)
                   \norm{\widetilde\theta-\theta}^2.
\]

\medskip

\begin{figure}[!ht]
\centering
\begin{tikzpicture}[
  x=1cm,y=1cm,font=\small,
  neuron/.style={circle,draw=black!70,fill=white,
    minimum size=4.8mm,inner sep=0pt},
  connection/.style={draw=black!28,line width=0.35pt,
    -{Latex[length=1.3mm,width=0.9mm]}}
]
\foreach \i in {1,...,6} {
  \node[neuron] (input-\i) at (0,{(3.5-\i)*0.65}) {};
  \node[neuron,fill=blue!7] (first-\i) at (2.5,{(3.5-\i)*0.65}) {};
  \node[neuron,fill=blue!7] (penultimate-\i) at (6.3,{(3.5-\i)*0.65}) {};
  \node[neuron,fill=blue!7] (last-\i) at (9,{(3.5-\i)*0.65}) {};
}
\node[neuron,minimum size=7mm,fill=blue!12] (output) at (11.5,0) {$\sum$};
\foreach \i in {1,...,6} {
  \foreach \j in {1,...,6} {
    \draw[connection] (input-\i.east) -- (first-\j.west);
    \draw[connection] (penultimate-\i.east) -- (last-\j.west);
  }
  \draw[draw=black!28,line width=0.35pt]
    (first-\i.east) -- (3.7,{(3.5-\i)*0.65});
  \node at (4.4,{(3.5-\i)*0.65}) {$\cdots$};
  \draw[connection] (5.1,{(3.5-\i)*0.65}) -- (penultimate-\i.west);
  \draw[connection] (last-\i.east) -- (output.west);
}
\foreach \i in {1,...,6} {
  \draw[connection,draw=red!80!black,line width=0.85pt]
    (penultimate-\i.east) -- (last-4.west);
}
\node[neuron,draw=red!80!black,fill=red!10] at (last-4.center) {};
\node[red!80!black,anchor=north west] at (last-4.south east) {$i$};
\node[align=center] at (0,2.65) {$x\in\R^n$};
\node[align=center] at (2.5,2.65)
  {$h_\theta^{(1)}(x)$};
\node[align=center] at (6.3,2.65)
  {$h_\theta^{(L-1)}(x)$};
\node[align=center] at (9,2.65)
  {$h_\theta^{(L)}(x)$};
\node[align=center] at (11.5,2.65) {$f_\theta(x)$};
\node at (1.25,-2.15) {$W_\theta^{(1)}$};
\node[align=center] at (4.4,-2.15) {Intermediate\\hidden layers};
\node at (7.65,-2.15) {$W_\theta^{(L)}$};
\node[align=center] at (10.3,1.35) {$b$};
\end{tikzpicture}
\caption{The red edges are the incoming weights of a fixed neuron
\(i\) in the last hidden layer. 
The corresponding row gradient is tested against
\(b_i\mathbf1_m\) in the offset regime to guarantee that the risk decays
sufficiently fast. The output weights \(b\) remain fixed.}
\label{fig:offset-row-gradient}
\end{figure}
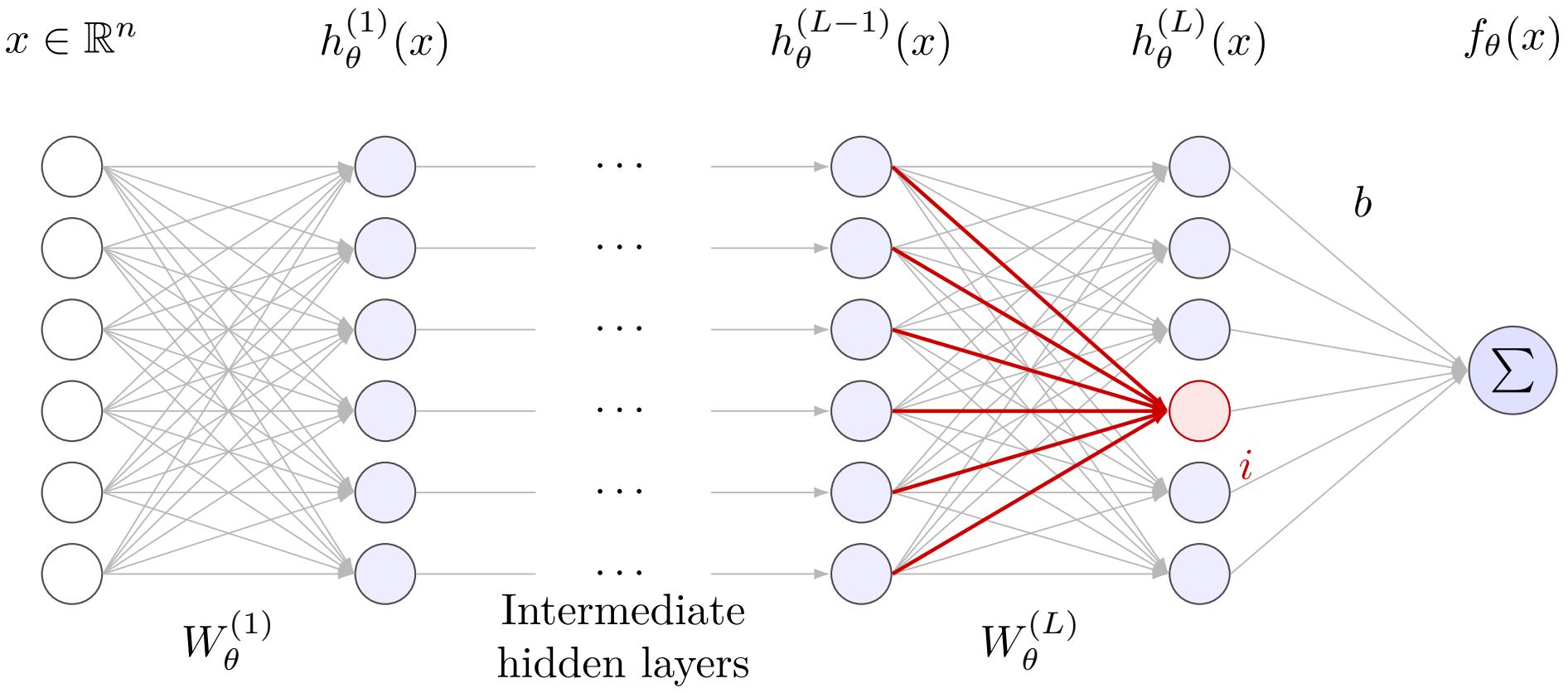

{\bf 2. Fast decay in the offset regime.}
If the risk is very large (superconstant) at initialization, a constant gradient lower bound would
not be sufficient to guarantee risk decay to the target value while 
staying within a small neighborhood of $\theta_0$.
It turns out that in the case
the last hidden layer supplies an efficient direction for correcting
this large offset (see Figure~\ref{fig:offset-row-gradient}).

For the selected row \(W_{\theta,i,:}^{(L)}\), we use the direction
\(m^{-1/2}\,b_i\mathbf1_m\), where \(\mathbf1_m=(1,\ldots,1)^\top\in\R^m\).
Since \(v_{\theta,i}^{(L)}(x)=b_i\,\sigma'(z_{\theta,i}^{(L)}(x))\),
Lemma~\ref{lem:sample-gradients} gives
\begin{equation*}
 \ip{\bigl(-\nabla_{W_{i,:}^{(L)}}\mathcal L(yf_\theta(x))\bigr)^\top}
    {m^{-1/2}\,b_i\mathbf1_m}
 =y\rho_\theta(x,y)\,b_i^2\,\sigma'(z_{\theta,i}^{(L)}(x))\,
                    m^{-1/2}\,\mathbf1_m^\top h_\theta^{(L-1)}(x).
 \label{eq:overview-offset-row}
\end{equation*}
When summing up over $i$, and exchanging the order of expectation and gradient, we obtain
\begin{equation}\label{palskfnpafjnsopfkjnfk}
 \begin{aligned}
 &-\operatorname{sgn}\!\bigl(\E_Xf_\theta(X)\bigr)
   \ip{-\nabla_{W^{(L)}}R(\theta)}{m^{-1/2}b\mathbf1_m^\top}\\
 &\quad=-\operatorname{sgn}\!\bigl(\E_Xf_\theta(X)\bigr)
   \E_{X,Y}\Bigl[Y\rho_\theta(X,Y)
       \bigl(b^\top D_\theta^{(L)}(X)b\bigr)
       \bigl(m^{-1/2}\mathbf1_m^\top h_\theta^{(L-1)}(X)\bigr)\Bigr].
 \end{aligned}
\end{equation}
For the diagonal matrix of activation derivatives, we have
\(b^\top D_\theta^{(L)}(x)b=\sum_i b_i^2\sigma'(z_{\theta,i}^{(L)}(x))
\in[\varalpha,1]\).
The factor \(Y\rho_\theta(X,Y)\) does not allow cancellation between the
two classes: it is shown that in the offset regime, the average
$\E\,[\rho_\theta(X,Y)\,|\,Y=y]$ is 
small for the class whose label has the same sign as $\E_Xf_\theta(X)$, 
and is close
to one for the opposite class (see proof of Lemma~\ref{lem:offset-gradient}).
A key Lemma~\ref{lem:hidden-mean} shows that
\(m^{-1/2}\mathbf1_m^\top h_\theta^{(L-1)}(X)\) has positive mean
of order \(\sqrt m\), with controlled fluctuations. The source of
this positive mean is the identity
\[
 \E_g\sigma(g)=\frac{1-\varalpha}{\sqrt{2\pi}}>0,
 \qquad g\sim N(0,1).
\]
Indeed, at initialization, conditionally on the preceding layers and for a fixed
input, each $(L-1)$--st layer neuron's preactivation 
is a centered Gaussian over its
weight row $W_{\theta,i,:}^{(L-1)}$. The identity therefore gives a positive constant mean for
each coordinate of $h_{\theta_0}^{(L-1)}(X)$, after averaging over both its 
corresponding weights and \(X\). Routine concentration bounds
and the Lipschitz property 
imply the required assertion in a small enough neighborhood of $\theta_0$.
That, in turn, leads to the desired lower bound $\Omega(\sqrt{m})$ for the expression in \eqref{palskfnpafjnsopfkjnfk}, and hence for the risk gradient norm $\norm{\nabla R(\theta)}$.

\medskip

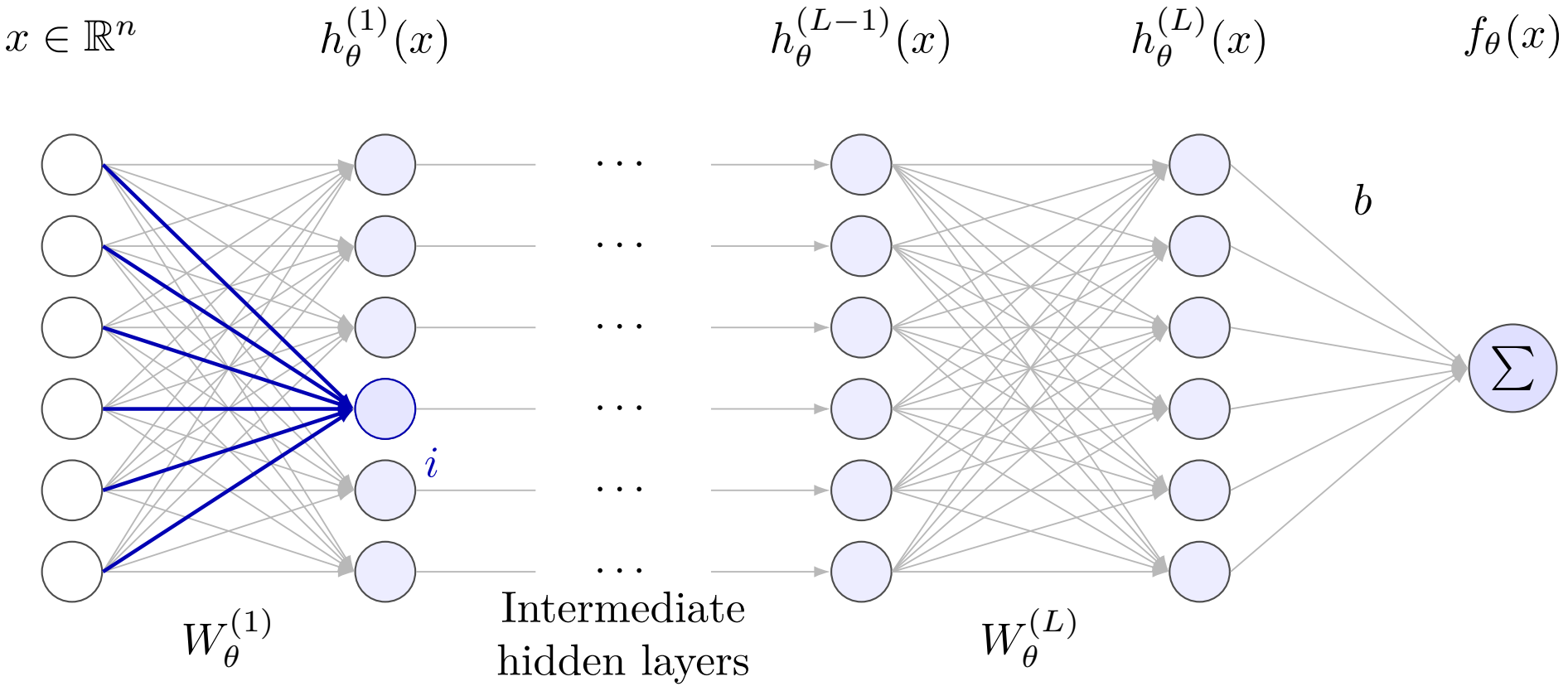
\begin{figure}[!ht]
\centering
\begin{tikzpicture}[
  x=1cm,y=1cm,font=\small,
  neuron/.style={circle,draw=black!70,fill=white,
    minimum size=4.8mm,inner sep=0pt},
  connection/.style={draw=black!28,line width=0.35pt,
    -{Latex[length=1.3mm,width=0.9mm]}}
]
\foreach \i in {1,...,6} {
  \node[neuron] (input-\i) at (0,{(3.5-\i)*0.65}) {};
  \node[neuron,fill=blue!7] (first-\i) at (2.5,{(3.5-\i)*0.65}) {};
  \node[neuron,fill=blue!7] (penultimate-\i) at (6.3,{(3.5-\i)*0.65}) {};
  \node[neuron,fill=blue!7] (last-\i) at (9,{(3.5-\i)*0.65}) {};
}
\node[neuron,minimum size=7mm,fill=blue!12] (output) at (11.5,0) {$\sum$};
\foreach \i in {1,...,6} {
  \foreach \j in {1,...,6} {
    \draw[connection] (input-\i.east) -- (first-\j.west);
    \draw[connection] (penultimate-\i.east) -- (last-\j.west);
  }
  \draw[draw=black!28,line width=0.35pt]
    (first-\i.east) -- (3.7,{(3.5-\i)*0.65});
  \node at (4.4,{(3.5-\i)*0.65}) {$\cdots$};
  \draw[connection] (5.1,{(3.5-\i)*0.65}) -- (penultimate-\i.west);
  \draw[connection] (last-\i.east) -- (output.west);
}
\foreach \i in {1,...,6} {
  \draw[connection,draw=blue!70!black,line width=0.85pt]
    (input-\i.east) -- (first-4.west);
}
\node[neuron,draw=blue!70!black,fill=blue!10] at (first-4.center) {};
\node[blue!70!black,anchor=north west] at (first-4.south east) {$i$};
\node[align=center] at (0,2.65) {$x\in\R^n$};
\node[align=center] at (2.5,2.65)
  {$h_\theta^{(1)}(x)$};
\node[align=center] at (6.3,2.65)
  {$h_\theta^{(L-1)}(x)$};
\node[align=center] at (9,2.65)
  {$h_\theta^{(L)}(x)$};
\node[align=center] at (11.5,2.65) {$f_\theta(x)$};
\node at (1.25,-2.15) {$W_\theta^{(1)}$};
\node[align=center] at (4.4,-2.15) {Intermediate\\hidden layers};
\node at (7.65,-2.15) {$W_\theta^{(L)}$};
\node[align=center] at (10.3,1.35) {$b$};
\end{tikzpicture}
\caption{The blue edges are the incoming weights of a fixed neuron
\(i\) in the first hidden layer. Their gradient is the \(i\)-th row of the gradient with
respect to \(W^{(1)}\), and is a scalar multiple of the input $X$.}
\label{fig:first-row-gradient}
\end{figure}

{\bf 3. Decay in the moderate risk regime.}
When the parameter trajectory enters the moderate risk regime
(with the risk value below certain $a$--dependent constant),
the argument used in the offset regime is no longer applicable
since we can no longer guarantee a sufficiently large imbalance between
$\mathbb E[\rho_\theta(X,Y)\mid Y=1]$
and $\mathbb E[\rho_\theta(X,Y)\mid Y=-1]$. 
Instead, a lower bound on the risk gradient is obtained by
considering the first hidden layer and measuring the gradient
projection onto the class direction $u$.
In Figure~\ref{fig:first-row-gradient},
the highlighted weights form the row \(W_{\theta,i,:}^{(1)}\).
To measure progress along the class direction \(u\), define
\[
 \mathfrak w=\bigl(W_{\theta_0}^{(2)}\bigr)^\top\cdots
             \bigl(W_{\theta_0}^{(L)}\bigr)^\top b,
\]
and keep this vector fixed during training. By
Lemma~\ref{lem:sample-gradients}, the inner product of the negative
sample gradient (the descent direction) with \(\mathfrak w_i u\) is
\begin{equation}
 \ip{\bigl(-\nabla_{W_{i,:}^{(1)}}\mathcal L(yf_\theta(x))\bigr)^\top}
    {\mathfrak w_i u}
 =y\rho_\theta(x,y)\,\mathfrak w_i v_{\theta,i}^{(1)}(x)\,(u^\top x).
 \label{eq:overview-row-gradient}
\end{equation}
Here \(v_{\theta,i}^{(1)}(x)\), defined by \eqref{eq: vvectors}, is the
sensitivity of the score to this neuron's preactivation. 
For fixed initialization, the proof
of Proposition~\ref{prop:gradient} gives, under its assumptions,
\begin{equation*}
 \begin{aligned}
 \sum_{i=1}^m
 \ip{\bigl(-\nabla_{W_{i,:}^{(1)}}R(\theta)\bigr)^\top}{\mathfrak w_i u}
 =\E_{X,Y}\Bigl[\rho_\theta(X,Y)Y(u^\top X)
                  \sum_{i=1}^m\mathfrak w_i v_{\theta,i}^{(1)}(X)\Bigr]
 \ge\frac{\kappa\,a}{2}\,
                \E_{X,Y}\rho_\theta(X,Y)
 \end{aligned}
 \label{eq:overview-population-direction}
\end{equation*}
for a constant $\kappa>0$.
The key is the positive correlation
\(\sum_i\mathfrak w_i v_{\theta,i}^{(1)}(X)
=\ip{\mathfrak w}{v_\theta^{(1)}(X)}\), established near initialization
in Section~\ref{sec:witness}.

\medskip

{\bf A remark on parameter movement.}
For multiple technical reasons, it is critical for the proof
to keep the parameters within a small constant
neighborhood of initialization during the training.
The lower bounds on the risk gradient implicitly control how far the parameters move.
To see this, consider a stage starting at risk at most \(q\), where \(q\ge s_*\),
and stopped upon first reaching risk at most \(q/2\), exiting the
permitted neighborhood, or reaching time \(T\), whichever comes first.
Before that stopping time,
\(\norm{\nabla R(\theta_k)}\gtrsim a\min\{q,1\}\), while
Lemma~\ref{lem:energy} gives
\(\eta\sum_k\norm{\nabla R(\theta_k)}^2\lesssim q\).
Here and in the next display, the sums run over updates in this stage.
Consequently,
\[
 \eta\sum_k\norm{\nabla R(\theta_k)}
 \lesssim
 \frac{\eta\sum_k\norm{\nabla R(\theta_k)}^2}{a\min\{q,1\}}
 \lesssim\frac{\max\{q,1\}}a.
\]
Summing over successively halved risk levels from \(U_a\ge1\),
defined in \eqref{eq:risk-levels}, down to \(s_*\), therefore bounds
the total contribution of the population gradients to movement by
\[
 \frac{C}{a}\bigl(U_a+\log(1/s_*)\bigr).
\]
Since \(\log(1/s_*)\lesssim\sqrt{\log(2/\varepsilon)}\), the assumed
separation makes the second term small. Our width and separation
assumptions also make \(U_a/a\) small by \eqref{eq:distance-budget}.
Lemma~\ref{lem:energy} separately controls the accumulated error
due to minibatch sampling.
The full argument, including the movement after first reaching the
target risk, is given in Lemma~\ref{lem:controlled-risk-descent}.

\smallskip

Throughout the remainder of the paper, we assume that the width \(m\)
is even and satisfies \(2\le m\le C_w n\) for a fixed \(C_w\ge1\).

\section{Auxiliary norm and Lipschitz bounds}
\label{sec:initialization}

We use the following standard facts (see~\cite{Vershynin}). For
\(v\sim N(0,I_d/d)\), a fixed \(h\in\R^d\), and \(p\ge1\),
\begin{equation}
 \begin{aligned}
 (\E_v|v^\top h|^p)^{1/p}\le C\sqrt{p/d}\norm h,\;\;
 \E_v(v^\top h)^4=\frac{3\norm h^4}{d^2},\;\;
 \E_v|v^\top h|=\sqrt{2/(\pi d)}\norm h.
 \end{aligned}
 \label{eq:gaussian-row-facts}
\end{equation}
Here \(C\) is universal, and all three assertions follow from the
law \(v^\top h\sim N(0,\norm h^2/d)\).

For a \(J\)-Lipschitz function \(F\) of a standard Gaussian vector
\(g\), Gaussian concentration gives
\begin{equation}
 \E_g e^{t(F(g)-\E_g F(g))}\le e^{t^2J^2/2},\qquad
 \Var_g(F(g))\le J^2.
 \label{eq:gaussian-concentration}
\end{equation}
The first inequality holds for every real \(t\).
For an array of independent \(N(0,1/d)\) entries, the same bounds
hold with \(J/\sqrt d\) in place of \(J\), when the Lipschitz
constant is measured in the Euclidean or Hilbert--Schmidt norm.
If, more generally, the Gaussian has covariance \(\Sigma\), compose the function
with \(x\mapsto\Sigma^{1/2}x\). Its Lipschitz constant
is at most \(J\sqrt{\opnorm\Sigma}\). Thus
\eqref{eq:gaussian-concentration} holds with \(J\sqrt\Lambda\)
in place of \(J\) 
as long as $\Lambda^{-1}I_n\preceq\Sigma\preceq \Lambda\,I_n$.
Below, we use these basic observations to
establish several useful inequalities for the network parameters.

Several ingredients of Lemmas~\ref{lem:norms}, \ref{lem:moments},
and~\ref{lem:basic} below are standard.
For the Gaussian spectral and vector norm bounds, see, for example,
\cite{DS} and \cite{Vershynin}.
A layer-wise induction
for parameter perturbations is considered, for example, in \cite[Lemma~2]{NBS}. 
We include the proofs for completeness.

\begin{lemma}[Norm bounds]\label{lem:norms}
Consider the network architecture as described in Subsection~\ref{ss:architecture}.
There are constants \(C_{\ref{lem:norms}},c_{\ref{lem:norms}}>0\), depending
only on \(L,\Lambda,C_w\), such that, except with probability
\(C_{\ref{lem:norms}}e^{-c_{\ref{lem:norms}}m}+C_{\ref{lem:norms}}m e^{-c_{\ref{lem:norms}}n}\),
the following bounds hold.

\noindent {\bf At initialization},
\[
 \begin{aligned}
 \opnorm{W_{\theta_0}^{(1)}}\le4(1+\sqrt{C_w}),\quad
 \opnorm{W_{\theta_0}^{(\ell)}}\le4\quad(2\le\ell\le L),\quad
 \norm{W_{\theta_0}^{(1)}u}^2\le C_{\ref{lem:norms}}m/n.
 \end{aligned}
\]
The row norms satisfy
\[
 \frac34\le\norm{W_{\theta_0,j,:}^{(\ell)}}\le\frac54,
 \qquad 1\le j\le m,\quad 1\le\ell\le L.
\]

\noindent {\bf At any point $\theta$ of the parameter space,
such that \(\norm{\theta-\theta_0}\le 1/2\)}, we have
$$
\opnorm{W_\theta^{(1)}}\le5+4\sqrt{C_w},\quad
\opnorm{W_\theta^{(\ell)}}\le5\quad\mbox{ for }\;\;2\le\ell\le L,
$$
\[
 \frac14\le\norm{W_{\theta,j,:}^{(\ell)}}\le2,
 \qquad 1\le j\le m,\quad 1\le\ell\le L.
\]
Moreover, for every \(x\in\R^n\) and \(1\le\ell\le L\),
\[
 \begin{aligned}
 \norm{h_\theta^{(\ell)}(x)}&\le C_{\ref{lem:norms}}(1+\norm x),\\
 \norm{z_\theta^{(\ell)}(x)}&\le C_{\ref{lem:norms}}(1+\norm x).
 \end{aligned}
\]
\end{lemma}
\begin{proof}
For a \(k\times d\) matrix \(W\) with independent \(N(0,1/d)\)
entries, the standard Gaussian spectral norm bound is
\[
 \Prob\Big\{\opnorm W>1+\sqrt{k/d}+t\Big\}\le2e^{-dt^2/2}
 \qquad(t>0)
\]
(see~\cite{DS}).
Apply this with \((k,d)=(m,n)\) in the first layer and
\((k,d)=(m,m)\) thereafter, using the width assumption
\(m\le C_w n\) for the first layer bound. Each row \(v\) satisfies
\(d\norm v^2\sim\chi_d^2\), so the probability that its norm
lies outside \([3/4,5/4]\) is at most \(Ce^{-cd}\).
A union bound gives the asserted row bounds; the factor \(m\)
in \(Cm e^{-cm}\) is absorbed by decreasing the exponential constant.
Moreover, \(n\norm{W_{\theta_0}^{(1)}u}^2\sim\chi_m^2\), giving
the stated directional bound with failure \(Ce^{-cm}\). 
Perturbation in Hilbert--Schmidt norm controls spectral and row norms.
If \(\norm{\theta-\theta_0}\le1/2\), each matrix block changes
in spectral norm by at most \(1/2\), and each row changes in
Euclidean norm by at most \(1/2\). Thus every current row has
norm in \([1/4,7/4]\), and the stated matrix bounds follow.
Each bias vector at $\theta$ has
norm at most \(1/2\). The forward recursion and
\(\norm{\sigma(v)}\le\norm v\) complete the proof.
\end{proof}

\begin{lemma}[Second moments]\label{lem:moments}
On the event of Lemma~\ref{lem:norms}, the following bounds hold
with a constant \(C_{\ref{lem:moments}}>0\), depending only on
\(L,\Lambda,C_w\).
Assume \(\norm{\theta-\theta_0}\le 1/2\).
Uniformly
in \(|s|\le a\), $1\le\ell\le L$,
\begin{equation}
 \begin{aligned}
 \E_G\norm{h_{\theta_0}^{(\ell)}(G+su)}^2
 &\le C_{\ref{lem:moments}}m\,(1+a^2/n),\\
 \E_G\norm{h_\theta^{(\ell)}(G+su)-h_{\theta_0}^{(\ell)}(G+su)}^2
 &\le C_{\ref{lem:moments}}(m\,(1+a^2/n)+1+a^2)\norm{\theta-\theta_0}^2,\\
 \E_G\norm{z_\theta^{(\ell)}(G+su)-z_{\theta_0}^{(\ell)}(G+su)}^2
 &\le C_{\ref{lem:moments}}(m\,(1+a^2/n)+1+a^2)\norm{\theta-\theta_0}^2.
 \end{aligned}
 \label{eq:feature-moments}
\end{equation}
where $G\sim N(0,\Sigma)$ and is independent from the weights.
The second moment 
$$
\E_G\norm{h_\theta^{(\ell)}(G+su)}^2
\leq C_{\ref{lem:moments}}(m+a^2),\quad |s|\le a.
$$
\end{lemma}
\begin{proof}
Fix an initialization in the event of Lemma~\ref{lem:norms}.
The bound on $\norm{W_{\theta_0}^{(1)}u}^2$ from Lemma~\ref{lem:norms} gives
\[
 \E_G\norm{W_{\theta_0}^{(1)}(G+su)}^2
 =\tr(W_{\theta_0}^{(1)}\Sigma \bigl(W_{\theta_0}^{(1)}\bigr)^\top)+s^2\norm{W_{\theta_0}^{(1)}u}^2
 \le Cm(1+a^2/n).
\]
Here and in the following moment estimates, only \(G\) is averaged. All initialized biases vanish, so for \(2\le\ell\le L\),
\[
 \E_G\norm{h_{\theta_0}^{(\ell)}(G+su)}^2
 \le \opnorm{W_{\theta_0}^{(\ell)}}^2
        \E_G\norm{h_{\theta_0}^{(\ell-1)}(G+su)}^2
 \le16\,\E_G\norm{h_{\theta_0}^{(\ell-1)}(G+su)}^2.
\]
Iteration proves the first inequality in
\eqref{eq:feature-moments} on that same event. For a given \(\ell\),
this initialized estimate uses only the first \(\ell\) weight matrices.
For a perturbation with \(\norm{\theta-\theta_0}\le1/2\),
the cross term containing \(G\) vanishes since \(\E_GG=0\).
Using \(\Sigma\preceq\Lambda I_n\), \(|s|\le a\), and \(\norm u=1\),
we obtain
\[
 \begin{aligned}
 &\E_G\norm{
 (W_\theta^{(1)}-W_{\theta_0}^{(1)})(G+su)+c_\theta^{(1)}}^2\\
 &=\E_G\norm{(W_\theta^{(1)}-W_{\theta_0}^{(1)})G}^2
   +\norm{s(W_\theta^{(1)}-W_{\theta_0}^{(1)})u+c_\theta^{(1)}}^2\\
 &\le(\Lambda+2a^2)\hsnorm{W_\theta^{(1)}-W_{\theta_0}^{(1)}}^2
       +2\norm{c_\theta^{(1)}}^2\\
 &\le C(1+a^2)\norm{\theta-\theta_0}^2.
 \end{aligned}
\]
The last step uses the definition of the parameter norm and
\(c_{\theta_0}^{(1)}=0\).
At subsequent layers use
\[
\begin{aligned}
 z_\theta^{(\ell)}(x)-z_{\theta_0}^{(\ell)}(x)
 ={}&(W_\theta^{(\ell)}-W_{\theta_0}^{(\ell)})
                      h_{\theta_0}^{(\ell-1)}(x)
 +W_\theta^{(\ell)}\bigl(h_\theta^{(\ell-1)}(x)
                          -h_{\theta_0}^{(\ell-1)}(x)\bigr)
   +c_\theta^{(\ell)}.
\end{aligned}
\]
Each matrix difference in this identity has Hilbert--Schmidt norm
at most \(\norm{\theta-\theta_0}\). The initialized second moments,
the current spectral bounds, and
\(\norm{h_\theta^{(\ell)}(x)-h_{\theta_0}^{(\ell)}(x)}
\le\norm{z_\theta^{(\ell)}(x)-z_{\theta_0}^{(\ell)}(x)}\)
prove the last two inequalities in \eqref{eq:feature-moments} by induction.
Finally,
\[
 \begin{aligned}
 \E_G\norm{h_\theta^{(\ell)}(G+su)}^2
 &\le2\E_G\norm{h_{\theta_0}^{(\ell)}(G+su)}^2
 +2\E_G\norm{h_\theta^{(\ell)}(G+su)
                        -h_{\theta_0}^{(\ell)}(G+su)}^2\\
 &\le C\bigl(m(1+a^2/n)+1+a^2\bigr)
 \le C(m+a^2),
 \end{aligned}
\]
using \(\norm{\theta-\theta_0}\le1/2\), \(m\ge1\), and
\(m\le C_w n\). This proves the last bound.
\end{proof}

\begin{lemma}[Initial population loss]\label{lem:initial-loss}
For \(n\ge3\) and any fixed \(K>0\), there is
\(C_{\ref{lem:initial-loss}}\ge1\), depending only on
\(L,\Lambda,C_w\), such that, on the good event of Lemma~\ref{lem:norms}
and with additional failure probability at most
\(C_{\ref{lem:initial-loss}}n^{-(K+20)}\),
\begin{equation}
 R(\theta_0)\le
 C_{\ref{lem:initial-loss}}\sqrt{(K+1)\log n}\sqrt{1+a^2/n}.
 \label{eq:initial-loss}
\end{equation}
\end{lemma}
\begin{proof}
Condition on the first \(L-1\) weight matrices satisfying their
bounds in Lemma~\ref{lem:norms}. Lemma~\ref{lem:moments} gives
\[
 \E_X\norm{h_{\theta_0}^{(L-1)}(X)}^2\le Cm(1+a^2/n).
\]
In what follows, expectations over \(W_{\theta_0}^{(L)}\) are
conditional on these earlier matrices. For each fixed input \(x\),
the mean of \(f_{\theta_0}(x)\) over \(W_{\theta_0}^{(L)}\) is zero:
the last layer rows are identically distributed and \(\sum_j b_j=0\).
Moreover, as a function of \(W_{\theta_0}^{(L)}\), the score is
\(\norm{h_{\theta_0}^{(L-1)}(x)}\)-Lipschitz in the
Hilbert--Schmidt norm, since \(\norm b=1\) and \(\sigma\) is
\(1\)-Lipschitz. The variance bound in
\eqref{eq:gaussian-concentration}, with entry variance \(1/m\), gives
\[
 \E_{W_{\theta_0}^{(L)}} f_{\theta_0}(x)^2
 \le \frac1m\norm{h_{\theta_0}^{(L-1)}(x)}^2.
\]
Using \(\mathcal L(t)\le\log2+|t|\) and the Fubini theorem,
we obtain
\[
 \begin{aligned}
 \E_{W_{\theta_0}^{(L)}}R(\theta_0)
 \le\log2+
       \Bigl(\E_X\E_{W_{\theta_0}^{(L)}}f_{\theta_0}(X)^2\Bigr)^{1/2}
 \le\log2+C\sqrt{1+a^2/n}.
 \end{aligned}
\]
Since \(\mathcal L\) is also \(1\)-Lipschitz, the population risk,
viewed as a function of \(W_{\theta_0}^{(L)}\), has Lipschitz
constant at most
\[
 \E_X\norm{h_{\theta_0}^{(L-1)}(X)}
 \le C\sqrt{m(1+a^2/n)}.
\]
Gaussian concentration \eqref{eq:gaussian-concentration} therefore
bounds its upward deviation from its conditional mean by
\(C\sqrt{(K+1)\log n}\sqrt{1+a^2/n}\), except with conditional
probability at most \(n^{-(K+20)}\), after increasing \(C\).
Integrating this failure probability over the earlier matrices and
absorbing the mean into the bound proves \eqref{eq:initial-loss}.
\end{proof}

\begin{lemma}[Lipschitz bounds]\label{lem:basic}
On the event of Lemma~\ref{lem:norms}, the following bounds
hold with a constant \(C_{\ref{lem:basic}}>0\), depending only on
\(L,\Lambda,C_w\).
Set
\begin{equation}
 F=\sqrt\Lambda\,(5+4\sqrt{C_w})5^{L-1}.
 \label{eq:F}
\end{equation}
For each fixed \(\theta\) with \(\norm{\theta-\theta_0}\le 1/2\),
the function \(x\mapsto f_\theta(x)\) satisfies
\[
 |f_\theta(x)-f_\theta(x')|
 \le(F/\sqrt\Lambda)\norm{x-x'}\qquad(x,x'\in\R^n).
\]
In particular, the function
\(y\mapsto f_\theta(\mu+\Sigma^{1/2}y)\) is \(F\)-Lipschitz
for every fixed \(\mu\in\R^n\) 
and every covariance matrix $\Lambda^{-1}I_n\preceq\Sigma\preceq\Lambda I_n$.
For each fixed input \(x\), the hidden feature map
\(\theta\mapsto h_\theta^{(\ell)}(x)\), the preactivation map
\(\theta\mapsto z_\theta^{(\ell)}(x)\), and the score map
\(\theta\mapsto f_\theta(x)\) satisfy the parameter bounds
\begin{equation}
 \begin{aligned}
 \norm{h_\theta^{(\ell)}(x)-h_{\widetilde\theta}^{(\ell)}(x)}
 &\le C_{\ref{lem:basic}}(1+\norm x)\norm{\theta-\widetilde\theta},\\
 \norm{z_\theta^{(\ell)}(x)-z_{\widetilde\theta}^{(\ell)}(x)}
 &\le C_{\ref{lem:basic}}(1+\norm x)\norm{\theta-\widetilde\theta},\\
 |f_\theta(x)-f_{\widetilde\theta}(x)|
 &\le C_{\ref{lem:basic}}(1+\norm x)\norm{\theta-\widetilde\theta},
 \end{aligned}
 \label{eq:feature-bounds}
\end{equation}
whenever \(\norm{\theta-\theta_0}\le 1/2\) and
\(\norm{\widetilde\theta-\theta_0}\le 1/2\), $1\le\ell\le L$.

\end{lemma}
\begin{proof}
Fix an initialization in the event of Lemma~\ref{lem:norms}.
Induction in the forward recursion, using
\(\norm{\sigma(v)-\sigma(w)}\le\norm{v-w}\) and the norm bounds from Lemma~\ref{lem:norms}, gives the hidden activation and preactivation inequalities in
\eqref{eq:feature-bounds}: each matrix or bias difference is bounded
by \(\norm{\theta-\widetilde\theta}\).
Since \(\norm b=1\), the score inequality
follows from the last hidden activation inequality. The Lipschitz
constant of \(x\mapsto f_\theta(x)\) is at most
\(\prod_{k=1}^L\opnorm{W_\theta^{(k)}}\), giving \(F/\sqrt\Lambda\).
Composing with \(y\mapsto\mu+\Sigma^{1/2}y\) multiplies that constant
by at most \(\sqrt\Lambda\).
\end{proof}

\section{Anti-concentration of (pre)activations}

In this section, we consider anti-concentration
properties of $h_{\theta_0}^{(\ell)}$ and $z_{\theta_0}^{(\ell)}$
and, as a corollary, will bound from above
probabilities $\Prob_X\!\big\{
 \bigl(D_\theta^{(\ell)}(X)\bigr)_{jj}
 \ne\bigl(D_{\theta_0}^{(\ell)}(X)\bigr)_{jj}\big\}$
for $\theta$ in a sufficiently small neighborhood of $\theta_0$.
At the technical level,
the main forces behind the proofs 
are inductive arguments and the Fubini--Tonelli theorem
which allows to interchange integration with respect to the input and the network 
initialization weights.
The mathematical arguments closely follow ideas already developed in literature.

\medskip

\begin{lemma}[Lower tails of activation norms]\label{lem:activation-lower-tail}
Assume \(n\ge3\), \(2\le m\le C_w n\), and fix \(a>0\).
Let \(G\sim N(0,\Sigma)\) and \(S\sim{\rm Unif}[-a,a]\) be independent
of each other and of the initialization. For \(1\le\ell\le L\), let \(d_{\rm in}=n\)
if \(\ell=1\) and \(d_{\rm in}=m\) otherwise.
With probability at least \(1-Ce^{-cm}\) over the initialization,
for every \(1\le\ell\le L\),
\begin{equation}
 \begin{aligned}
 \Prob_X\!\left\{\norm{h_{\theta_0}^{(\ell-1)}(X)}
       \le c\sqrt{d_{\rm in}(1+a^2/n)}\right\}&\le Ce^{-cm},\\
 \Prob_{G,S}\!\left\{\norm{h_{\theta_0}^{(\ell-1)}(G+Su)}
       \le c\sqrt{d_{\rm in}}\right\}&\le Ce^{-cm}.
 \end{aligned}
 \label{eq:activation-lower-tail}
\end{equation}
The constants \(c,C>0\) depend only on \(\varalpha,L,\Lambda,C_w\).
\end{lemma}
\begin{proof}
The squared norm of the projection of \(G\) onto \(u^\perp\)
stochastically dominates \(\Lambda^{-1}\chi_{n-1}^2\), by the lower
covariance bound. Also, \(u^\top G\) is Gaussian with variance at most
\(\Lambda\). Thus, except with probability \(Ce^{-cn}\), we have
\(\norm{G-(u^\top G)u}\ge c\sqrt n\) and \(|u^\top G|\le\sqrt n/2\).
On this event, \(\norm{G+su}\ge c\sqrt{n+s^2}\) for every real \(s\),
since for \(|s|>\sqrt n\) we also have \(|s+u^\top G|\ge |s|/2\).

For a fixed \(h\ne0\) and an \(m\times d\) matrix \(W\) with independent
\(N(0,1/d)\) entries, \(d\norm{Wh}^2/\norm h^2\sim\chi_m^2\).
Since \(\norm{\sigma(Wh)}\ge\varalpha\norm{Wh}\), we have
\[
 \Prob_W\!\left\{\norm{\sigma(Wh)}
         <\tfrac{\varalpha}{2}\sqrt{m/d}\norm h\right\}\le e^{-cm}.
\]
Conditioning successively on the preceding layers and using the zero
initial biases, we obtain for every fixed \(x\)
\[
 \Prob_{\theta_0}\!\left\{\norm{h_{\theta_0}^{(\ell-1)}(x)}
     <(\varalpha/2)^{\ell-1}\sqrt{d_{\rm in}/n}\norm x\right\}
 \le (\ell-1)e^{-cm}.
\]
This includes \(\ell=1\), since \(h_{\theta_0}^{(0)}(x)=x\).

Apply this bound to \(X=aYu+G\) and \(G+Su\).
By the input estimate and \(m\le C_w n\), the expectation over
initialization of each probability in \eqref{eq:activation-lower-tail}
is at most \(Ce^{-cm}\) for a sufficiently small threshold constant.
Markov's inequality at \(e^{-cm/2}\) and a union bound over the
\(2L\) probabilities give the claim after adjusting \(c,C\).
\end{proof}

The next lemma deals with small ball probability estimates for preactivation functions.
The purpose of the statement is to show that after random initialization, the neural
net preactivations on our Gaussian mixture tend to be relatively well
separated from zero (meaning that after a small weight update the preactivation
values for a given input would mostly stay on the same half-axes).

\begin{lemma}[Average small ball estimates]\label{lem:smallball}
Assume \(n\ge3\) and \(2\le m\le C_w n\), and fix
\(a>0\), \(K>0\), and \(\beta>0\). Let \(G,S,d_{\rm in}\) be as in
Lemma~\ref{lem:activation-lower-tail}. Except with probability
\[
 C_{\ref{lem:smallball}}n^{-(K+20)}
 +C_{\ref{lem:smallball}}e^{-c_{\ref{lem:smallball}}m}
\]
over the initialization \(\theta_0\), for every \(1\le\ell\le L\),
\begin{equation}
 \begin{aligned}
 \frac1m\sum_{j=1}^m\Prob_X\!\left\{
 |z_{\theta_0,j}^{(\ell)}(X)|\le \beta\sqrt{1+a^2/n}\right\}
 &\le C_{\ref{lem:smallball}}\bigg(\beta+\sqrt{\frac{(K+1)\log n}{m}}\bigg),\\
 \frac1m\sum_{j=1}^m\Prob_{G,S}\!\left\{
 |z_{\theta_0,j}^{(\ell)}(G+Su)|\le \beta\right\}
 &\le C_{\ref{lem:smallball}}\bigg(\beta+\sqrt{\frac{(K+1)\log n}{m}}\bigg).
 \end{aligned}
 \label{eq:smallball}
\end{equation}
Both constants depend only on \(\varalpha,L,\Lambda,C_w\).
\end{lemma}
\begin{proof}
Fix \(\ell\) and condition on the first \(\ell-1\) weight matrices
satisfying \eqref{eq:activation-lower-tail} for this \(\ell\).
For a fixed input \(x\), the preactivation
\[
 z_{\theta_0,j}^{(\ell)}(x)
 =W_{\theta_0,j,:}^{(\ell)}h_{\theta_0}^{(\ell-1)}(x)
\]
is a centered Gaussian with standard deviation
\(\norm{h_{\theta_0}^{(\ell-1)}(x)}/\sqrt{d_{\rm in}}\),
when conditioned on $h_{\theta_0}^{(\ell-1)}(x)$.
Outside the two exceptional inputs in
\eqref{eq:activation-lower-tail}, this standard deviation is at least
\(c\sqrt{1+a^2/n}\) for \(X\) and \(c\) for \(G+Su\), respectively.
Thus the Gaussian density bound and Fubini's theorem give a conditional
mean at most \(C\beta+Ce^{-cm}\) for each summand in \eqref{eq:smallball}.

In either average in \eqref{eq:smallball} the summands are independent functions of the new
rows and take values in \([0,1]\). By Hoeffding's inequality, the
conditional probability that either average exceeds its conditional
mean by more than \(\sqrt{(K+20)\log n/(2m)}\) is at most
\(2n^{-(K+20)}\). Adding the failure probability from
Lemma~\ref{lem:activation-lower-tail} and summing over the layers
proves \eqref{eq:smallball}, since \(e^{-cm}\le C/\sqrt m\)
and \(K+20\le20(K+1)\).
\end{proof}

As a corollary of the preceding statement, we estimate the fraction
of activations which change sign when a small update to the network parameters is applied.
We shall use the estimate below to control two changes from initialization:
that of the quantity \(S_\theta(x)\) in Lemma~\ref{lem:stability},
and that of the input directional derivative \(\partial_u f_\theta(x)\)
(proof of Lemma~\ref{lem:local-gap}).
Closely related activation sign stability estimates for deep ReLU networks were
developed, in particular, in~\cite{AZLS} and~\cite{ZCZG}. 
The statement below is a mild variation of 
\cite[Lemma 8.2(b)]{AZLS} and \cite[Theorem 5.3(iii); arXiv version]{ZCZG}.

\begin{corollary}[Stability of activation signs]\label{cor:gates}
Assume \(n\ge3\) and \(2\le m\le C_w n\), and fix deterministic
\(a>0\), \(K>0\), and \(0<r\le1/2\). With probability (with respect to initialization $\theta_0$) at least
\[
 1-C_{\ref{cor:gates}}n^{-(K+20)}
 -C_{\ref{cor:gates}}e^{-c_{\ref{cor:gates}}m}
 -C_{\ref{cor:gates}}m e^{-c_{\ref{cor:gates}}n},
\]
uniformly for \(1\le\ell\le L\) and
\(\norm{\theta-\theta_0}\le r\min\{1,\sqrt{m(1+a^2/n)}/a\}\),
\begin{equation}
 \frac1m\sum_{j=1}^m\Prob_X\!\left\{
 \bigl(D_\theta^{(\ell)}(X)\bigr)_{jj}
 \ne\bigl(D_{\theta_0}^{(\ell)}(X)\bigr)_{jj}\right\}
 \le C_{\ref{cor:gates}}\bigg(r^{2/3}+\sqrt{\frac{(K+1)\log n}{m}}\bigg).
 \label{eq:gate-change}
\end{equation}
Here \(D_\theta^{(\ell)}(x)\) is the diagonal matrix of activation
derivatives defined in \eqref{eq:activation-derivatives}.

Furthermore, if \(a\le\sqrt m\), then for any prescribed deterministic
\(d\in[n^{-1},1/2]\), the same event can also be chosen so that
\[
 \frac1m\sum_{j=1}^m\Prob_{G,S}\!\left\{
 \bigl(D_\theta^{(\ell)}(G+Su)\bigr)_{jj}
 \ne\bigl(D_{\theta_0}^{(\ell)}(G+Su)\bigr)_{jj}\right\}
 \le C_{\ref{cor:gates}}\bigg(d^{2/3}+\sqrt{\frac{(K+1)\log n}{m}}\bigg),
\]
uniformly for \(1\le\ell\le L\) and \(\norm{\theta-\theta_0}\le d\),
where \(G,S\) are as in Lemma~\ref{lem:activation-lower-tail}.
Both constants \(C_{\ref{cor:gates}}\ge1\) and
\(c_{\ref{cor:gates}}>0\) depend only on \(\varalpha,L,\Lambda,C_w\).
\end{corollary}
\begin{proof}
Use the bound proved in Lemma~\ref{lem:smallball} with
\(\beta=r^{2/3}\) and intersect its event with the event of Lemma~\ref{lem:norms}.
At a fixed input \(x\), if the \(j\)-th activation derivative changes,
one of \(z_{\theta_0,j}^{(\ell)}(x)\) and
\(z_{\theta,j}^{(\ell)}(x)\) is positive and the other is non-positive.
Therefore
\[
 |z_{\theta_0,j}^{(\ell)}(x)|
 \le |z_{\theta,j}^{(\ell)}(x)-z_{\theta_0,j}^{(\ell)}(x)|.
\]
Thus either the initial absolute preactivation is at most
\(\beta\sqrt{1+a^2/n}\), or the absolute change in preactivation
exceeds \(\beta\sqrt{1+a^2/n}\). Apply the small ball bound to the
first event and Markov's inequality to the squared change for the
second event, then average over the neurons. The left side of
\eqref{eq:gate-change} is consequently at most
\[
 C\bigg(\beta+\sqrt{\frac{(K+1)\log n}{m}}\bigg)+
 \frac{\E_X\norm{z_\theta^{(\ell)}(X)
                     -z_{\theta_0}^{(\ell)}(X)}^2}
      {m \beta^2(1+a^2/n)}.
\]
For the stated parameter radius, the preactivation bound in
\eqref{eq:feature-moments} gives
\[
 \E_X\norm{z_\theta^{(\ell)}(X)
                     -z_{\theta_0}^{(\ell)}(X)}^2
 \le C m(1+a^2/n)r^2.
\]
The preceding fraction is therefore at most
\(Cr^2/\beta^2=Cr^{2/3}\), giving the first assertion of the corollary.

For the auxiliary assertion, intersect the preceding events with
that of Lemma~\ref{lem:smallball} for \(\beta=d^{2/3}\).
When \(a\le\sqrt m\) and \(\norm{\theta-\theta_0}\le d\), averaging
\eqref{eq:feature-moments} over \(S\) gives
\[
 \E_{G,S}\norm{z_\theta^{(\ell)}(G+Su)
                     -z_{\theta_0}^{(\ell)}(G+Su)}^2
 \le Cmd^2.
\]
The second estimate in \eqref{eq:smallball} and Markov's inequality
now give the auxiliary bound, since \(d^2/\beta^2=d^{2/3}\).
\end{proof}

\section{Regularity of the loss and population risk}
\label{sec:regularity}

We assume throughout this section that \(m\le C_w n\) and that
\(m\) is sufficiently large depending only on \(C_w\), as in
\eqref{eq:width}. Our aim is to bound the error in the first order
approximation of the population risk $R(\widetilde\theta)-R(\theta)
       \approx\ip{\nabla R(\theta)}{\widetilde\theta-\theta}$ near initialization $\theta_0$ by
\(C(m+a^2)\norm{\widetilde\theta-\theta}^2\), with \(C\) depending
only on \(\varalpha,L,\Lambda,C_w\).
The main difficulty here is non-smootheness of the leaky ReLU
and, as a consequence, non-smootheness of the score and (pre)activations 
viewed as functions of the weights.

To study changes of activation slope, we will need to vary one
preactivation while keeping several others fixed. The next lemma
shows that near initialization, at every input \(x\) where all
preactivations are nonzero, sparse linear combinations of their
input gradients satisfy
\[
 \left\|\sum_{j=1}^L\sum_{i=1}^m
       (t_j)_i\,\nabla_x z_{\theta,i}^{(j)}(x)\right\|_2^2
 \ge c\sum_{j=1}^L\norm{t_j}^2
\]
provided the number of nonzero coefficients \((t_j)_i\) is at most
a sufficiently small multiple of \(m\). 

\begin{lemma}[Input gradients of preactivations]\label{lem:nondegeneracy}
Put \(\kappa_{\ref{lem:nondegeneracy}}=1/(8(1+C_w))\).
There are positive constants
\(r_{\ref{lem:nondegeneracy}},
c_{\ref{lem:nondegeneracy}},C_{\ref{lem:nondegeneracy}}\),
depending only on \(\varalpha,L,C_w\), with
\(r_{\ref{lem:nondegeneracy}}\le1/4\), such that, with probability at least
\(1-C_{\ref{lem:nondegeneracy}}e^{-c_{\ref{lem:nondegeneracy}}m}
-C_{\ref{lem:nondegeneracy}}m e^{-c_{\ref{lem:nondegeneracy}}n}\),
the following holds. Fix any \(\theta\) with
\(\norm{\theta-\theta_0}\le r_{\ref{lem:nondegeneracy}}\) and any
\(m\times m\) diagonal matrices \(D^{(1)},\ldots,D^{(L-1)}\) with
diagonal entries in \(\{\varalpha,1\}\). Write
\[
 J_1=W_\theta^{(1)},\qquad
 J_j=W_\theta^{(j)}D^{(j-1)}J_{j-1}\qquad(2\le j\le L).
\]
For every \(t_1,\ldots,t_L\in\R^m\) with at most
\(\kappa_{\ref{lem:nondegeneracy}}m\) nonzero coordinates in total,
\begin{equation}
 \left\|\sum_{j=1}^L J_j^\top t_j\right\|_2^2
 \ge c_{\ref{lem:nondegeneracy}}\sum_{j=1}^L\norm{t_j}^2.
 \label{eq:sparse-normals}
\end{equation}
\end{lemma}

\begin{remark}
At an input \(x\) and parameter value $\theta$ where the preactivations preceding layer \(j\)
are nonzero, take \(D^{(k)}=D_\theta^{(k)}(x)\) for \(k<j\),
where $D_\theta^{(k)}(x)$ is defined in \eqref{eq:activation-derivatives}.
Then \(J_j^\top e_i=\nabla_x z_{\theta,i}^{(j)}(x)\), where
\(e_i\) is the \(i\)-th coordinate vector.
\end{remark}

\begin{proof}[Proof of Lemma~\ref{lem:nondegeneracy}]
We first establish a bound at initialization simultaneously for all
choices of the diagonal matrices in the lemma and all sets
\(S_j\subset\{1,\ldots,m\}\) with
\(\sum_{j=1}^L|S_j|\le\kappa_{\ref{lem:nondegeneracy}}m\), which
control supports of the vectors $t_j$.
There are at most \(2^{2Lm}\) such choices. Since \(m\le C_w n\)
and by the definition of $\kappa_{\ref{lem:nondegeneracy}}$, the total
support size is at most \(\min\{m,n\}/8\).

For each choice of $S_j$'s and $D^{(j)}$'s and all \(t_j\) supported on \(S_j\), define
\[
 \widetilde t_L=t_L,\qquad
 \widetilde t_j=t_j+D^{(j)}\bigl(W_{\theta_0}^{(j+1)}\bigr)^\top
                  \widetilde t_{j+1}
 \qquad(j=L-1,\ldots,1).
\]
We note that at initialization we have
$
 \sum_{k=j}^L J_k(\theta_0)^\top t_k
 =J_j(\theta_0)^\top\widetilde t_j$,
 $1\le j\le L.$
For \(j\ge2\), let \(\Pi_j:\R^m\to\R^m\) set the coordinates in \(S_{j-1}\) to
zero and leave the others unchanged, and put \(\Pi_1=I_n\).
We claim that there is an \(s>0\) depending only on \(L,C_w\) such
that, with the probability stated in the lemma, 
simultaneously for every choice of $S_j$'s and $D^{(j)}$'s, and for every
admissible $\widetilde t_L,\dots,\widetilde t_1$ above\footnote{To see motivation for this claim,
note that in the recursion for \(\widetilde t_{j-1}\), we can choose \(t_{j-1}\)
to cancel the contribution of layers \(j,\ldots,L\) on \(S_{j-1}\),
but this leaves all other coordinates unchanged. Thus for fixed
\(\widetilde t_j\) and \(j\ge2\),
\[
\norm{\widetilde t_{j-1}}\geq 
 \inf_{t_{j-1}:\;\operatorname{supp}(t_{j-1})\subseteq S_{j-1}}
 \norm{t_{j-1}+D^{(j-1)}(W_{\theta_0}^{(j)})^\top\widetilde t_j}
 =\norm{\Pi_j D^{(j-1)}(W_{\theta_0}^{(j)})^\top\widetilde t_j}
=\norm{D^{(j-1)}\Pi_j (W_{\theta_0}^{(j)})^\top\widetilde t_j},
\]
which, together with the claim, gives a recursive control on $\widetilde t_j$'s.},
\begin{equation}
 \norm{\Pi_j(W_{\theta_0}^{(j)})^\top\widetilde t_j}
 \ge s\norm{\widetilde t_j},
 \qquad 1\le j\le L.
 \label{eq:restricted-projection}
\end{equation}

To estimate the failure probability for one choice of the sets,
diagonal matrices and layer \(j\), condition on all weight matrices
in layers strictly above \(j\). As the supports of \(t_k\)'s must be included 
into respective $S_k$'s, \(\widetilde t_j\) ranges over a now fixed subspace of
dimension \(r\le\sum_{k=j}^L |S_k|\). The matrix \(W_{\theta_0}^{(j)}\)
is independent of these higher layers. For a fixed unit vector in
the subspace, its image under \(\Pi_j(W_{\theta_0}^{(j)})^\top\)
has \(d\) retained independent Gaussian coordinates of variance
\(1/m\) if \(j\ge2\), where
\(d=m-|S_{j-1}|\ge7m/8\). For \(j=1\) there are \(d=n\) coordinates
of variance \(1/n\). The (conditional) distribution density within
the corresponding linear range is bounded by \((C\sqrt d)^d\)
in either case. Since the ball of radius \(2s\) in \(\R^d\) has
volume at most \((Cs/\sqrt d)^d\), the probability that the image
has norm at most \(2s\) is bounded by \((Cs)^d\).

On the event of Lemma~\ref{lem:norms} all the initialized matrix
norms are at most \(M=4(1+\sqrt{C_w})\). Take an
\(s/M\)-net of the unit sphere in the range of $\widetilde t_j$, of size at most
\((1+2M/s)^r\). If \eqref{eq:restricted-projection}
fails while the norm bound holds, some net point has image
under \(\Pi_j(W_{\theta_0}^{(j)})^\top\) of norm
at most \(s+M(s/M)=2s\). Since \(r\le d/4\), the conditional
probability of this joint event is at most
\[
 (1+2M/s)^{d/4}(Cs)^d
 =\bigl[Cs(1+2M/s)^{1/4}\bigr]^d.
\]
The bound is independent of the
higher layers, so it holds unconditionally as well.
Since \(d\ge m\min\{7/8,1/C_w\}\), we can choose \(s\) so small
that this bound is at most \(2^{-2Lm}e^{-m}\).
Summing over all choices of sets and diagonal matrices and all \(L\)
layers, we see that the probability that any of the inequalities
in \eqref{eq:restricted-projection} fails while the norm bounds hold
is at most \(Le^{-m}\). Adding the failure probability in
Lemma~\ref{lem:norms} proves the claim.

On this simultaneous event, take any diagonal matrices and vectors
as in the lemma and let \(S_j\) be the support of \(t_j\).
For \(1\leq j<L\), the projection \(\Pi_{j+1}\) annihilates \(t_j\) and
commutes with \(D^{(j)}\). Since all diagonal entries of \(D^{(j)}\)
are at least \(\varalpha\), the recursion and
\eqref{eq:restricted-projection} give
\[
 \norm{\widetilde t_j}\ge\norm{\Pi_{j+1}\widetilde t_j}
 \ge\varalpha\norm{\Pi_{j+1}(W_{\theta_0}^{(j+1)})^\top\widetilde t_{j+1}}
 \ge\varalpha s\norm{\widetilde t_{j+1}}.
\]
Consequently \(\norm{t_j}\le\norm{\widetilde t_j}
+M\norm{\widetilde t_{j+1}}\le C\norm{\widetilde t_1}\) for \(j<L\),
and the same final bound holds for \(t_L=\widetilde t_L\).
Write \(J_j(\theta_0)\) for the products in the lemma at initialization
with the chosen diagonal matrices. Expanding the recursion and applying
\eqref{eq:restricted-projection} at \(j=1\) gives
\[
 \left\|\sum_{j=1}^L J_j(\theta_0)^\top t_j\right\|_2
 =\norm{(W_{\theta_0}^{(1)})^\top\widetilde t_1}
 \ge s\norm{\widetilde t_1}
 \ge c\left(\sum_{j=1}^L\norm{t_j}^2\right)^{1/2}.
\]

Finally, keep the diagonal matrices fixed and replace the weights in
\(J_j(\theta_0)\) by those at \(\theta\) in order from layer \(j\)
down to layer \(1\). Summing the changes gives
\[
 J_j-J_j(\theta_0)
 =\sum_{k=1}^j
 \left(\prod_{p=j}^{k+1}W_\theta^{(p)}D^{(p-1)}\right)
 \bigl(W_\theta^{(k)}-W_{\theta_0}^{(k)}\bigr)
 \left(\prod_{p=k-1}^{1}D^{(p)}W_{\theta_0}^{(p)}\right).
\]
The factors in each product are ordered from left to right in
decreasing \(p\), with empty products equal to the identity.
Both products have spectral norm at most \(C\) by
Lemma~\ref{lem:norms} and \(\opnorm{D^{(p)}}\le1\). Thus
\[
 \opnorm{J_j-J_j(\theta_0)}\le C\sum_{k=1}^j
 \opnorm{W_\theta^{(k)}-W_{\theta_0}^{(k)}}
 \le C\norm{\theta-\theta_0}.
\]
By the triangle and Cauchy--Schwarz inequalities,
\[
 \left\|\sum_{j=1}^L J_j^\top t_j\right\|_2
 \ge\bigl(c-C\norm{\theta-\theta_0}\bigr)
       \left(\sum_{j=1}^L\norm{t_j}^2\right)^{1/2}.
\]
Taking \(r_{\ref{lem:nondegeneracy}}\le c/(2C)\) and squaring
proves \eqref{eq:sparse-normals}.
\end{proof}

Let \(q_1,\ldots,q_N\) be nonconstant affine functions on \(\R^n\)
such that the strict inequalities \(q_j(x)>0\) have a common solution.
We call the closed polyhedron
\[
 \mathcal C=\{x\in\R^n:q_j(x)\ge0,\ 1\le j\le N\}
\]
a \emph{cell}. Its interior is given by the strict inequalities,
and for \(N=0\) we take \(\mathcal C=\R^n\). By a \emph{face} we
mean a set \(\mathcal C\cap\{q_j=0\}\) of dimension \(n-1\).
Let
\[
 \mu\in\R^n,\qquad \Lambda^{-1}I_n\preceq\Sigma\preceq\Lambda I_n.
\]
The mean \(\mu\) is arbitrary. We take
\(m\ge4/\kappa_{\ref{lem:nondegeneracy}}\), as holds under
\eqref{eq:width} for sufficiently large \(n\).

\begin{lemma}[Number of cells]\label{lem:cell-count}
Assume that the initialization \(\theta_0\) lies in the intersection
of the events of Lemmas~\ref{lem:norms} and~\ref{lem:nondegeneracy}.
Fix a parameter \(\theta\) with \(\norm{\theta-\theta_0}\le r_{\ref{lem:nondegeneracy}}\)
and a neuron \(i\) in layer \(\ell\).
The strict signs of the preactivations
\[
 z_{\theta,j}^{(r)}(\mu+\Sigma^{1/2}x),\qquad x\in\R^n,
 \qquad 1\le r<\ell,\quad 1\le j\le m,
\]
determine at most \(2^{m(\ell-1)}\) cells in $\R^n$. Their
interiors are disjoint and cover \(\R^n\) up to a Gaussian null set.
On each cell all preactivations through layer \(\ell\) are affine
functions of \(x\).
\end{lemma}
\begin{proof}
For \(\ell=1\) the sole cell is \(\R^n\). Otherwise fix one of the
\(2^{m(\ell-1)}\) sign patterns. Replacing each earlier activation
in \eqref{eq:forward} by the linear function with the prescribed
slope makes \(z_{\theta,j}^{(r)}(\mu+\Sigma^{1/2}x)\) affine in \(x\)
for every \(r\le\ell\) and \(1\le j\le m\).
The strict sign inequalities for these affine functions describe
exactly the inputs realizing the pattern, by induction over the
layers. If nonempty, this intersection of open half-spaces is the
interior of a single cell, and the affine formulas extend to its
closure by continuity. Different patterns give disjoint interiors.
Point corresponding to a zero preactivation in an earlier layer,
lies on one of
finitely many affine hyperplanes by
\eqref{eq:sparse-normals} and invertibility of \(\Sigma^{1/2}\).
\end{proof}


\begin{definition}[Affine extensions on a cell]\label{def:cell-extensions}
Fix a cell \(\mathcal C\) of Lemma~\ref{lem:cell-count}. Let
\(z_{\mathcal C}:\R^n\to\R\) be the affine extension of
\(x\mapsto z_{\theta,i}^{(\ell)}(\mu+\Sigma^{1/2}x)\) from \(\mathcal C\).
Enumerate the \(m(\ell-1)\) earlier preactivations in any order.
For \(1\le j\le m(\ell-1)\), let \(q_{j,\mathcal C}:\R^n\to\R\) be the affine
extension of the \(j\)-th earlier preactivation from \(\mathcal C\),
{\bf multiplied by its sign in the interior of \(\mathcal C\)}. Thus
\[
 \mathcal C=\{x\in\R^n:q_{j,\mathcal C}(x)\ge0,\ 1\le j\le m(\ell-1)\}.
\]
\end{definition}

\begin{lemma}[Gradients of the affine extensions]\label{lem:cell-directions}
Assume that the initialization \(\theta_0\) lies in the intersection
of the events of Lemmas~\ref{lem:norms} and~\ref{lem:nondegeneracy}.
Fix a parameter \(\theta\) with \(\norm{\theta-\theta_0}\le r_{\ref{lem:nondegeneracy}}\)
and a neuron \(i\) in layer \(\ell\).
For every cell \(\mathcal C\) of Lemma~\ref{lem:cell-count}, the affine
extensions of Definition~\ref{def:cell-extensions} satisfy the following
with constants \(c,C>0\) depending only on \(\varalpha,L,\Lambda,C_w\).
\begin{enumerate}[label=(\roman*)]
\item For every \(x\in\R^n\),
\[
 \norm{\nabla z_{\mathcal C}}\le C,\qquad
 \sum_{j=1}^{m(\ell-1)}\ip{\nabla q_{j,\mathcal C}}x^2\le C\norm x^2.
\]
\item For every \(S\subseteq\{1,\ldots,m(\ell-1)\}\) with
\(|S|\le \lfloor\kappa_{\ref{lem:nondegeneracy}}m/2\rfloor\) and all
real coefficients \(\beta,(\lambda_j)_{j\in S}\),
\begin{equation}
 \left\|\beta\nabla z_{\mathcal C}+
         \sum_{j\in S}\lambda_j\nabla q_{j,\mathcal C}\right\|_2^2
 \ge c\left(\beta^2+\sum_{j\in S}\lambda_j^2\right).
 \label{eq:cell-gradients}
\end{equation}
\item For each \(S\) as in~(ii), let \(P_S\) be the orthogonal projection
onto \(\operatorname{span}\{\nabla q_{j,\mathcal C}:j\in S\}^{\perp}\),
with \(P_\varnothing=I_n\). Then
\[
 \ip{\nabla z_{\mathcal C}}{P_S\nabla z_{\mathcal C}}\geq c.
\]
\end{enumerate}
\end{lemma}

\begin{remark}
By~(i), the gradients \(\nabla z_{\mathcal C}\) and
\(\nabla q_{j,\mathcal C}\), \(1\le j\le m(\ell-1)\), form a Bessel
sequence with a uniform bound. This gives the upper
bound complementary to~\eqref{eq:cell-gradients}. Thus, for every
\(S\) as in~(ii), the family consisting of \(\nabla z_{\mathcal C}\)
and \(\nabla q_{j,\mathcal C}\), \(j\in S\), is a
well-conditioned Riesz basis for its span.
\end{remark}

\begin{proof}[Proof of Lemma~\ref{lem:cell-directions}]
On the interior of \(\mathcal C\), the Jacobian of the map
\(y\mapsto z_\theta^{(r)}(\mu+\Sigma^{1/2}y)\) for \(r\le\ell\)
has spectral norm at most
\(\sqrt\Lambda\prod_{s=1}^r\opnorm{W_\theta^{(s)}}\le C\)
by the chain rule and Lemma~\ref{lem:norms}. Taking the selected
row at \(r=\ell\) gives the bound on \(\norm{\nabla z_{\mathcal C}}\).
Changing row signs preserves the spectral norm, so applying these
Jacobians to \(x\) and summing the squared norms over \(r<\ell\)
gives the second upper bound. This proves~(i).

Further, the gradients of the affine extensions are the input gradients
of preactivations as in Lemma~\ref{lem:nondegeneracy},
up to extra multiplication by
\(\Sigma^{1/2}\) and up to possible sign changes. Thus
\eqref{eq:cell-gradients} follows from \eqref{eq:sparse-normals}
with at most \(\lfloor\kappa_{\ref{lem:nondegeneracy}}m/2\rfloor+1\le\kappa_{\ref{lem:nondegeneracy}}m\) nonzero
coefficients and \(\Sigma\succeq\Lambda^{-1}I_n\). This proves~(ii).

Finally, by orthogonality,
\(\ip{\nabla z_{\mathcal C}}{P_S\nabla z_{\mathcal C}}
=\norm{P_S\nabla z_{\mathcal C}}^2\),
with the latter equal to the squared distance from \(\nabla z_{\mathcal C}\) to the span of the
selected gradients $\operatorname{span}\{\nabla q_{j,\mathcal C}:j\in S\}$. It is
the minimum of the left hand side of \eqref{eq:cell-gradients} over the
\(\lambda_j\)'s with \(\beta=1\), hence is at least \(c\) by the previous point.
This proves~(iii).
\end{proof}

\medskip

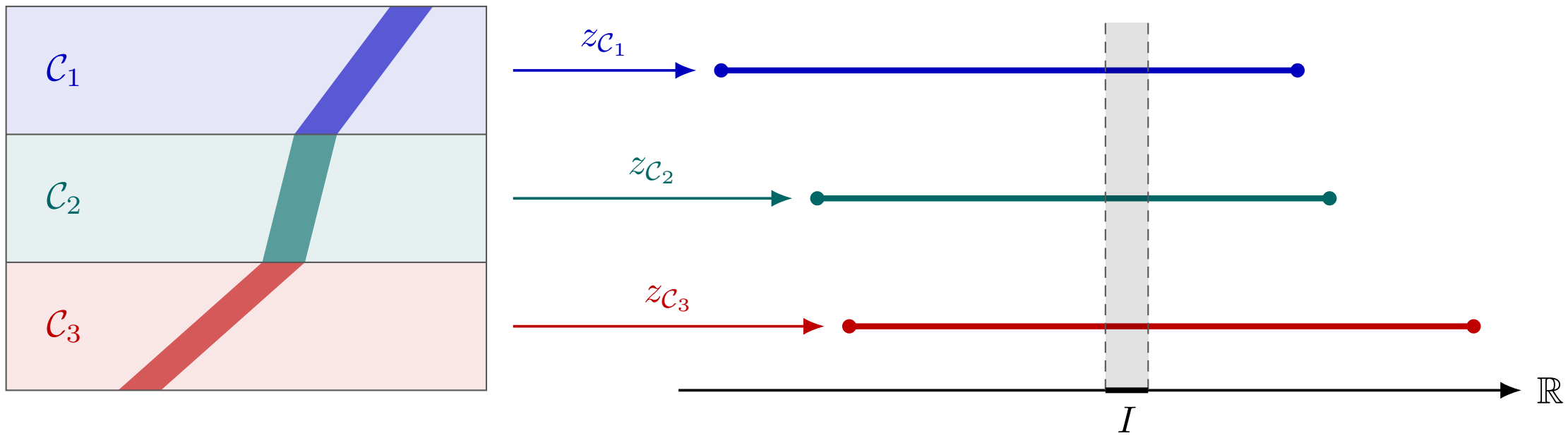
\begin{figure}[!ht]
\centering
\begin{tikzpicture}[x=1cm,y=1cm,font=\small,
  mapping/.style={-{Latex[length=2mm,width=1.6mm]},line width=0.7pt}]
\foreach \j/\colour/\height/\leftend/\rightend/\bottom/\topedge in {
  1/blue!75!black/2.4/6.7/12.1/2.7/3.6,
  2/teal!80!black/1.2/7.6/12.4/2.4/2.7,
  3/red!75!black/0/7.9/13.75/1.05/2.4}{
  \fill[\colour!10] (0,\height) rectangle (4.5,{\height+1.2});
  \fill[\colour!65] (\bottom,\height) -- ({\bottom+0.4},\height)
    -- ({\topedge+0.4},{\height+1.2}) -- (\topedge,{\height+1.2}) -- cycle;
  \node[\colour] at (0.55,{\height+0.6}) {$\mathcal C_{\j}$};
  \draw[mapping,\colour] (4.75,{\height+0.6}) --
    node[above] {$z_{\mathcal C_{\j}}$} ({\leftend-0.23},{\height+0.6});
  \draw[\colour,line width=1.6pt]
    (\leftend,{\height+0.6}) -- (\rightend,{\height+0.6});
  \foreach \endpoint in {\leftend,\rightend}
    \fill[\colour] (\endpoint,{\height+0.6}) circle[radius=1.9pt];
}
\draw[black!65] (0,0) rectangle (4.5,3.6)
  (0,1.2) -- (4.5,1.2) (0,2.4) -- (4.5,2.4);
\draw[mapping] (6.3,0) -- (14.2,0) node[right] {$\R$};
\fill[black,opacity=0.12] (10.3,0) rectangle (10.7,3.45);
\foreach \endpoint in {10.3,10.7}
  \draw[black!65,densely dashed] (\endpoint,0) -- (\endpoint,3.45);
\draw[line width=1.5pt] (10.3,0) -- (10.7,0) node[midway,below] {$I$};
\end{tikzpicture}
\caption{The images of three cells. The darker strips in the cells map to the same interval \(I\).}
\label{fig:cell-images}
\end{figure}

Disregarding various technical details for now, our next major goal is to use
the concepts of cells and affine extensions to prove a dimension-free
bound on the density of scalar preactivations
\(z_{\theta,i}^{(\ell)}(Q)\), with $Q\sim N(\mu,\Sigma)$.
For any cell \(\mathcal C\),
\(z_{\mathcal C}(\mathcal C)\) is an interval on $\R$, possibly unbounded.
Given arbitrary short interval \(I\),
our aim is to verify estimate
\[
 \sum\limits_{\mathcal C}\gamma_n\{x\in\mathcal C:z_{\mathcal C}(x)\in I\}
 \le C|I|,
\]
where \(\gamma_n\) is the standard Gaussian measure in \(\R^n\) with density
\(\rho_n(x)=(2\pi)^{-n/2}e^{-\norm x^2/2}\).
As Figure~\ref{fig:cell-images} illustrates, \(I\)
may lie in the images of many cells. Ideally,
for every cell \(\mathcal C\) and every bounded interval \(I\subset\R\)
we would have
\[
 \gamma_n\{x\in\mathcal C:z_{\mathcal C}(x)\in I\}
 \le C|I|\,\gamma_n(\mathcal C),
\]
so that the above bound would immediately follow.

Consider the parallel hyperplanes
\(H_t=\{x\in\R^n:z_{\mathcal C}(x)=t\}\). For a Borel set \(A\subseteq H_t\)
define the Gaussian surface area
\[
 \sigma_t(A)=\int_A\rho_n(x)\,d\mathcal H^{n-1}(x),
\]
where \(\mathcal H^{n-1}\) is the Lebesgue surface measure on \(H_t\).
The distance between \(H_t\) and \(H_{t+s}\) is
\(|s|/\norm{\nabla z_{\mathcal C}}\), with positive denominator by
Lemma~\ref{lem:cell-directions}(ii). Thus Fubini's theorem gives, for
every Borel set \(B\subseteq\R^n\),
\begin{equation}\label{eq:cell-slicing}
 \gamma_n(B)=\frac{1}{\norm{\nabla z_{\mathcal C}}}
 \int_\R \sigma_t(B\cap H_t)\,dt.
\end{equation}
To control from above the Gaussian measure of $\{x\in\mathcal C:z_{\mathcal C}(x)\in I\}$,
we will compare the Gaussian surface areas of the sections $\mathcal C\cap H_t$.
The next lemma in fact produces a more general estimate for
any Borel subset of a level set of $z_{\mathcal C}$,
which will be important later in Lemma~\ref{lem:summed-crossing}.

\begin{lemma}[Comparison of parallel sections of a cell]\label{lem:cell-translations}
Assume that the initialization \(\theta_0\) lies in the intersection
of the events of Lemmas~\ref{lem:norms} and~\ref{lem:nondegeneracy}.
Fix a parameter \(\theta\) with \(\norm{\theta-\theta_0}\le r_{\ref{lem:nondegeneracy}}\)
and a neuron \(i\) in layer \(\ell\).
For each cell \(\mathcal C\) of Lemma~\ref{lem:cell-count} and
\(0<h\le1\), define the set of ``good'' points by
\[
 G_{h,\mathcal C}=\left\{x\in\operatorname{int}\mathcal C:
 \big|\{1\le j\le m(\ell-1):q_{j,\mathcal C}(x)<h\}\big|
 <\lfloor\kappa_{\ref{lem:nondegeneracy}}m/2\rfloor\right\},
\]
where the \(q_{j,\mathcal C}\) are given by Definition~\ref{def:cell-extensions}.
For every $t\in\R$, define $H_t=\{x\in\R^n:z_{\mathcal C}(x)=t\}$.
Write \(A_r=\{y\in\R^n:\norm{y-x}<r\text{ for some }x\in A\}\) for \(r>0\).
Then for every \(t\in\R\), every Borel set \(A\subseteq H_t\cap G_{h,\mathcal C}\) and
every \(0<s\le ch\),
\begin{equation}\label{eq:cell-section-comparison}
 \sigma_t(A)\le C\sqrt{
 \sigma_{t-s}(H_{t-s}\cap\mathcal C\cap A_{Cs})\,
 \sigma_{t+s}(H_{t+s}\cap\mathcal C\cap A_{Cs})}.
\end{equation}
In particular,
\begin{equation}\label{eq:cell-section-volume}
 \sigma_t(A)\le\frac{C}{h}\,\gamma_n(\mathcal C\cap A_h).
\end{equation}
Here \(c,C>0\) depend only on \(\varalpha,L,\Lambda,C_w\).
\end{lemma}

In the proof below, we compare the subset of the middle section \(H_t\cap\mathcal C\) with
nearby portions of the sections at levels \(t-s\) and \(t+s\)
by translating each relevant point $x$ in $H_t\cap\mathcal C$
to $H_{t-s},H_{t+s}$.
For the translates to stay in the cell, we would like to preserve the constraints for
which \(q_{j,\mathcal C}(x)\) is small. For each \(S\) allowed by
Lemma~\ref{lem:cell-directions}(iii), moving along \(P_S\nabla z_{\mathcal C}\)
keeps \(q_{j,\mathcal C}\) fixed for \(j\in S\);
thus, the translation is accomplished by taking $x\pm \frac{s\,P_S\nabla z_{\mathcal C}}
{\ip{\nabla z_{\mathcal C}}{P_S\nabla z_{\mathcal C}}}$
for an appropriate $x$--dependent choice of subsets $S$.
The main technical issue with this approach is that, since vectors
$P_S\nabla z_{\mathcal C}$
are not all the same for points in the central section, the translated
pieces may overlap, disabling a direct measure comparison.
The overlap problem is resolved by averaging over admissible choices of \(S\).

\begin{figure}[!ht]
\centering
\begin{tikzpicture}[x={(2.4cm,0cm)},y={(0.19cm,0.425cm)},z={(0cm,1.22cm)},
  font=\small,line join=round,line cap=round,
  level label/.style={black!50,thin,shorten <=1pt},
  section/.style={draw=blue!42!black,fill=cyan!10!white,fill opacity=.91,line width=.65pt}]
  \coordinate (A) at (0.973,0.594,-0.93); \coordinate (B) at (-0.021,1.352,1.453);
  \coordinate (C) at (1.148,-0.816,0.933); \coordinate (D) at (0.943,-0.685,1.471);
  \coordinate (E) at (0.097,1.051,1.549); \coordinate (F) at (-0.292,1.346,1.327);
  \coordinate (G) at (-0.83,0.699,-1.24); \coordinate (H) at (0.7,0.463,-1.512);
  \coordinate (I) at (-0.977,-0.318,1.231); \coordinate (J) at (-0.993,0.307,-1.286);
  \coordinate (K) at (-0.837,-0.663,1.343); \coordinate (L) at (-0.28,-1.299,-1.34);
  \coordinate (M) at (-0.489,-0.774,-1.556); \coordinate (N) at (0.137,-1.287,-1.233);
  \coordinate (O) at (0.111,-0.59,1.778); \coordinate (P) at (0.551,0.114,-1.552);
  \fill[black!15] (M)--(L)--(K)--(I)--(J)--cycle;
  \fill[black!4] (K)--(L)--(N)--(C)--(D)--(O)--cycle;
  \fill[black!15] (C)--(N)--(P)--(H)--(A)--cycle;
  \fill[black!8] (I)--(K)--(O)--(E)--(B)--(F)--cycle;
  \fill[black!13] (O)--(D)--(E)--cycle;
  \draw[black!38,densely dashed,thin] (A)--(B) (F)--(G) (G)--(H) (G)--(J) (M)--(P);
  \draw[section] (-0.991,0.236,-1) -- (-0.35,-1.219,-1) -- (0.246,-1.236,-1) --
    (0.94,0.578,-1) -- (-0.78,0.759,-1) -- cycle;
  \draw[level label] (0.94,0.578,-1) -- (3.50cm,-0.974cm) node[right,black] {$H_{t-s}$};
  \draw[section] (-0.985,-0.012,0) -- (-0.558,-0.982,0) -- (0.713,-1.019,0) --
    (1.061,-0.11,0) -- (0.585,0.89,0) -- (-0.57,1.011,0) -- cycle;
  \draw[level label] (1.061,-0.11,0) -- (3.50cm,-0.047cm) node[right,black] {$H_{t}$};
  \filldraw[fill=teal!87!white,draw=teal!75!black,thin] (-0.6,-0.007,0) -- (-0.323,-0.633,0) -- (0.471,-0.656,0) --
    (0.675,-0.125,0) -- (0.35,0.557,0) -- (-0.341,0.63,0) -- cycle;
  \draw[section] (-0.978,-0.261,1) -- (-0.765,-0.745,1) -- (1.123,-0.799,1) --
    (0.168,1.208,1) -- (-0.361,1.263,1) -- cycle;
  \draw[level label] (1.123,-0.799,1) -- (3.50cm,0.88cm) node[right,black] {$H_{t+s}$};
  \draw[black!45,line width=.45pt] (A)--(C) (A)--(H) (B)--(E) (B)--(F) (C)--(D) (C)--(N)
    (D)--(E) (D)--(O) (E)--(O) (F)--(I) (H)--(P) (I)--(J)
    (I)--(K) (J)--(M) (K)--(L) (K)--(O) (L)--(M) (L)--(N)
    (N)--(P);
  \definecolor{translationblue}{RGB}{70,108,154}
  \foreach \mx/\my/\directions in {
    -0.415/-0.075/{-0.175/0.22,0.010/-0.255,0.175/0.155},
     0.010/0.180/{-0.155/-0.14,0.000/0.31,0.165/0.015},
     0.435/-0.135/{-0.160/-0.24,-0.010/0.16,0.170/-0.18}} {
    \foreach \dx/\dy in \directions {
      \draw[translationblue,line width=.65pt,preaction={draw=white,line width=1.2pt}]
        ({\mx-(\dx)},{\my-(\dy)},-1) coordinate (lower)
        -- ({\mx+(\dx)},{\my+(\dy)},1) coordinate (upper);
      \fill[translationblue] (lower) circle[radius=1.1pt] (upper) circle[radius=1.1pt];
    }
    \filldraw[fill=translationblue,draw=white,line width=.55pt]
      (\mx,\my,0) circle[radius=2.1pt];
  }
\end{tikzpicture}
\caption{Three parallel sections of a cell \(\mathcal C\). The dark region represents \(A\subseteq H_t\cap G_{h,\mathcal C}\).}
\label{fig:cell-sections}
\end{figure}
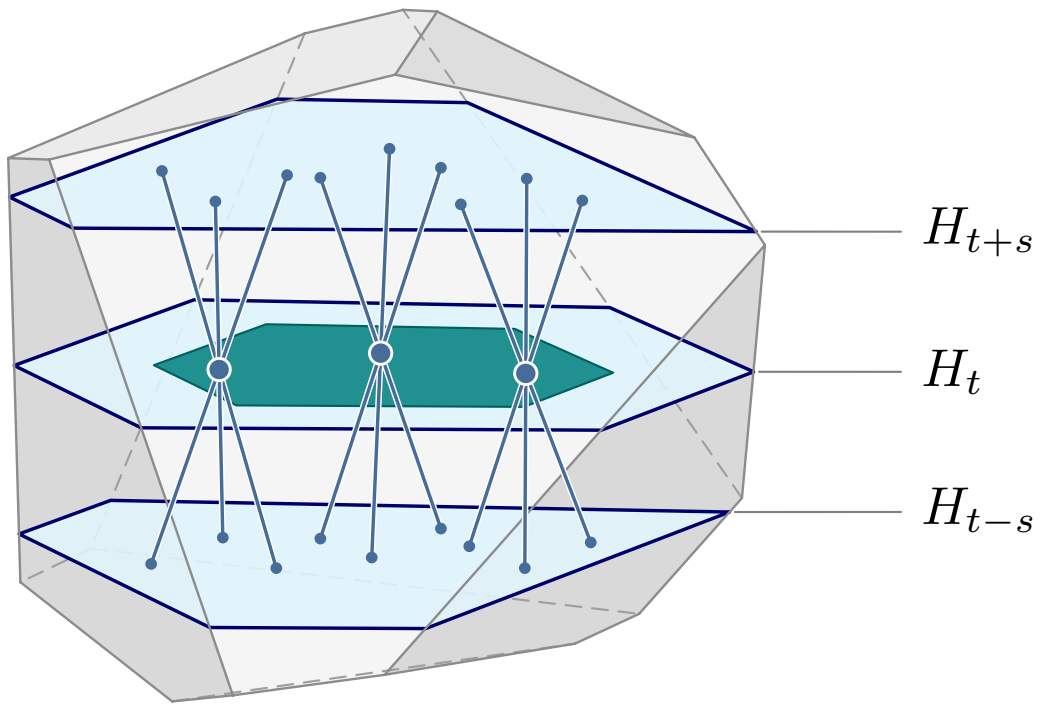

\begin{proof}[Proof of Lemma~\ref{lem:cell-translations}]
\emph{Translations between sections.}
For each \(S\subseteq\{1,\ldots,m(\ell-1)\}\) with
\(|S|\le\lfloor\kappa_{\ref{lem:nondegeneracy}}m/2\rfloor\), set
\[
 v_S=\frac{P_S\nabla z_{\mathcal C}}
 {\ip{\nabla z_{\mathcal C}}{P_S\nabla z_{\mathcal C}}},
\]
where \(P_S\) is the projection in Lemma~\ref{lem:cell-directions}(iii).
By parts~(i) and~(iii) of that lemma, \(\norm{v_S}\le C\) uniformly in \(S\).
The normalization ensures that \(z_{\mathcal C}(x\pm sv_S)=z_{\mathcal C}(x)\pm s\)
for every \(x\in\R^n\) and \(s\in\R\).

We split the Gaussian density on the cell among the different choices of \(S\).
For \(q\ge0\), put
\[
 \psi(q)=\sin^2\left(\frac{\pi}{2}\min\{q/h,1\}\right).
\]
For any subset \(S\subseteq\{1,\ldots,m(\ell-1)\}\), set
\[
 F_S(x)=\rho_n(x)\prod_{j\in S}\bigl(1-\psi(q_{j,\mathcal C}(x))\bigr)
                     \prod_{j\notin S}\psi(q_{j,\mathcal C}(x))
 \qquad(x\in\mathcal C)
\]
and \(F_S(x)=0\) outside the cell. The binomial formula gives
\[
 \sum_{S\subseteq\{1,\ldots,m(\ell-1)\}}F_S(x)=\ind_{\mathcal C}(x)\rho_n(x).
\]

Fix an interior point \(x\) of the cell and a set \(S\) with
\(|S|\le\lfloor\kappa_{\ref{lem:nondegeneracy}}m/2\rfloor\).
We compare \(F_S(x)\) with the geometric mean of \(F_S(x\pm sv_S)\).

We claim that for the factors indexed by $j\notin S$,
the choice of \(\psi\) gives, for \(|\delta|\le\min\{q,h\}\),
\begin{equation}\label{alkjsbflaskjfnslkfjsn}
 \sqrt{\psi(q+\delta)\psi(q-\delta)}
 \ge\psi(q)-\frac{\pi^2\delta^2}{4h^2}.
\end{equation}
Indeed, since \(|\delta|\le \min\{q,h\}\), we have
\(0\le \min\{q,h\}\pm\delta\le 2h\). By monotonicity of \(\psi\),
\[
 \sqrt{\psi(q\pm\delta)}
 \ge \sqrt{\psi(\min\{q,h\}\pm\delta)}
 \ge \sin\left(\frac{\pi(\min\{q,h\}\pm\delta)}{2h}\right).
\]
The second inequality is an equality when \(\min\{q,h\}\pm\delta\le h\),
and otherwise \(\sqrt{\psi(\min\{q,h\}\pm\delta)}=1\).
Since both sines are nonnegative, we may multiply the two inequalities
and use \(\sin(\phi+\omega)\sin(\phi-\omega)=\sin^2\phi-\sin^2\omega\)
to obtain
\[
 \sqrt{\psi(q+\delta)\psi(q-\delta)}
 \ge \sin^2\left(\frac{\pi \min\{q,h\}}{2h}\right)
     -\sin^2\left(\frac{\pi\delta}{2h}\right)
 \ge \psi(q)-\frac{\pi^2\delta^2}{4h^2},
\]
so the claim is verified.

Write \(\delta_j=s\ip{\nabla q_{j,\mathcal C}}{v_S}\), so that
\(q_{j,\mathcal C}(x\pm sv_S)=q_{j,\mathcal C}(x)\pm\delta_j\).
Combining the Gaussian identity
\[
 \sqrt{\rho_n(x+sv_S)\rho_n(x-sv_S)}
 =\rho_n(x)e^{-s^2\norm{v_S}^2/2}
\]
with the sine estimate gives, for every \(s\in\R\),
\begin{equation}\label{eq:cell-geometric-mean}
 \sqrt{F_S(x+sv_S)F_S(x-sv_S)}
 \ge F_S(x)e^{-s^2\norm{v_S}^2/2}
   \left(1-\frac{\pi^2}{4h^2}\sum_{j\notin S}
   \frac{\delta_j^2}{\psi(q_{j,\mathcal C}(x))}\right)_+.
\end{equation}
Indeed, the denominators $\psi(q_{j,\mathcal C}(x))$ are positive in the interior of the cell.
If the positive part vanishes, the inequality is immediate. Otherwise,
for every \(j\notin S\),
$
 |\delta_j|<\frac{2h}{\pi}\sqrt{\psi(q_{j,\mathcal C}(x))}
 \le\min\{q_{j,\mathcal C}(x),h\},
$
and \(\delta_j=0\) for \(j\in S\) by the definition of \(P_S\).
Thus both translates \(x\pm sv_S\) belong to the cell, and the factors
indexed by \(S\) in the product defining \(F_S\) are unchanged.
Applying the sine estimate \eqref{alkjsbflaskjfnslkfjsn}
with \(q=q_{j,\mathcal C}(x)\) and \(\delta=\delta_j\) for \(j\notin S\),
dividing each such estimate by \(\psi(q_{j,\mathcal C}(x))\), and using
\(\prod_j(1-a_j)\ge1-\sum_j a_j\) for \(0\le a_j\le1\) gives the stated bound.

\smallskip

\emph{Averaging over \(\mathcal S\).}
First, for every fixed \(S\subseteq\{1,\ldots,m(\ell-1)\}\) with
\(|S|\le\lfloor\kappa_{\ref{lem:nondegeneracy}}m/2\rfloor\), we claim that
\[
 \sum_{j=1}^{m(\ell-1)}
 \ip{\nabla q_{j,\mathcal C}}{v_{S\setminus\{j\}}}^2
 \le C_0.
\]
By Lemma~\ref{lem:cell-directions}(iii), the denominators in the
definition of \(v_{S\setminus\{j\}}\) are bounded below by \(c\).
It therefore suffices to bound the sum with \(v_{S\setminus\{j\}}\)
replaced by \(P_{S\setminus\{j\}}\nabla z_{\mathcal C}\).
For \(j\notin S\) the projection is the same for all summands,
namely \(P_S\). Thus the sum over these indices is at most
\(C\norm{P_S\nabla z_{\mathcal C}}^2\le C\norm{\nabla z_{\mathcal C}}^2\le C\)
by Lemma~\ref{lem:cell-directions}(i).
To handle \(j\in S\), write
\[
 \nabla z_{\mathcal C}=P_S\nabla z_{\mathcal C}+\sum_{r\in S}\lambda_r\nabla q_{r,\mathcal C}.
\]
By orthogonality and \eqref{eq:cell-gradients} with \(\beta=0\),
\(\sum_{r\in S}\lambda_r^2\le C\norm{\nabla z_{\mathcal C}}^2\le C\).
Applying \(P_{S\setminus\{j\}}\) preserves the first term and annihilates
all terms in the sum except the one with \(r=j\). Taking the inner
product with \(\nabla q_{j,\mathcal C}\) therefore gives
$
 \ip{\nabla q_{j,\mathcal C}}{P_{S\setminus\{j\}}\nabla z_{\mathcal C}}
 =\lambda_j\norm{P_{S\setminus\{j\}}\nabla q_{j,\mathcal C}}^2.
$
Since \(\norm{\nabla q_{j,\mathcal C}}\le C\) by
Lemma~\ref{lem:cell-directions}(i), summing the squares proves the claim.

\smallskip

Fix \(x\in G_{h,\mathcal C}\).
Construct a random subset of indices \(\mathcal S\) by
including each \(j\) in \(\mathcal S\) independently
with probability \(1-\psi(q_{j,\mathcal C}(x))\). Thus
\(\Prob\{\mathcal S=S\}=F_S(x)/\rho_n(x)\) for every fixed subset \(S\).
Since \(\psi(q)=1\) for \(q\ge h\), only indices with
\(q_{j,\mathcal C}(x)<h\) can be selected, so
\(|\mathcal S|\le\lfloor\kappa_{\ref{lem:nondegeneracy}}m/2\rfloor\) almost surely.

When \(j\notin\mathcal S\), we have \(v_{\mathcal S}=v_{\mathcal S\setminus\{j\}}\).
The latter vector, including its normalization, is independent of
\(\ind_{\{j\notin\mathcal S\}}\), whose expectation \(\psi(q_{j,\mathcal C}(x))\)
cancels the denominator. Thus
\[
 \begin{aligned}
 \E_{\mathcal S}\sum_{j\notin\mathcal S}
   \frac{\ip{\nabla q_{j,\mathcal C}}{v_{\mathcal S}}^2}
        {\psi(q_{j,\mathcal C}(x))}
 =\sum_{j=1}^{m(\ell-1)}\frac{\E_{\mathcal S}\bigl[
   \ind_{\{j\notin\mathcal S\}}\ip{\nabla q_{j,\mathcal C}}{v_{\mathcal S\setminus\{j\}}}^2\bigr]}
   {\psi(q_{j,\mathcal C}(x))}
 =\E_{\mathcal S}\sum_{j=1}^{m(\ell-1)}
   \ip{\nabla q_{j,\mathcal C}}{v_{\mathcal S\setminus\{j\}}}^2
 \le C_0
 \end{aligned}
\]
by the bound just proved for fixed \(S\).
In the remainder of the proof the sums over \(S\) are restricted to
\(|S|\le\lfloor\kappa_{\ref{lem:nondegeneracy}}m/2\rfloor\).
For \(0<s\le h\le1\), we have \(e^{-s^2\norm{v_S}^2/2}\ge c\).
Summing \eqref{eq:cell-geometric-mean} and using
\(F_S(x)=\rho_n(x)\Prob\{\mathcal S=S\}\), we obtain
\[
 \begin{aligned}
 \sum_{|S|\le\lfloor\kappa_{\ref{lem:nondegeneracy}}m/2\rfloor}\sqrt{F_S(x+sv_S)F_S(x-sv_S)}
 &\ge c\rho_n(x)\E_{\mathcal S}\left(1-\frac{\pi^2s^2}{4h^2}
   \sum_{j\notin\mathcal S}\frac{\ip{\nabla q_{j,\mathcal C}}{v_{\mathcal S}}^2}
   {\psi(q_{j,\mathcal C}(x))}\right)_+\\
 &\ge c\rho_n(x)\left(1-\frac{\pi^2 C_0s^2}{4h^2}\right).
 \end{aligned}
\]
The last inequality follows by dropping the positive part and using
the expectation bound above.

\smallskip

\emph{Comparison of Gaussian areas.}
Choose \(c>0\) sufficiently small that the last parenthesis is at least
\(1/2\) for \(0<s\le ch\). Integrating the preceding inequality over
\(A\subseteq H_t\cap G_{h,\mathcal C}\) and applying Cauchy--Schwarz with respect to
the product of surface measure on \(A\) and counting measure on the sets
\(S\), we obtain
\[
 \begin{aligned}
 \sigma_t(A)
 &\le C\sum_{|S|\le\lfloor\kappa_{\ref{lem:nondegeneracy}}m/2\rfloor}\int_A\sqrt{F_S(x-sv_S)F_S(x+sv_S)}\,d\mathcal H^{n-1}(x)\\
 &\le C
 \left(\!\sum_{|S|\le\lfloor\kappa_{\ref{lem:nondegeneracy}}m/2\rfloor}\!\int_A F_S(x-sv_S)\,d\mathcal H^{n-1}(x)\right)^{1/2}
 \left(\!\sum_{|S|\le\lfloor\kappa_{\ref{lem:nondegeneracy}}m/2\rfloor}\!\int_A F_S(x+sv_S)\,d\mathcal H^{n-1}(x)\right)^{1/2}.
 \end{aligned}
\]
For either sign, the translation \(y=x\pm sv_S\) preserves surface
measure and maps \(A\) into \(H_{t\pm s}\cap A_{Cs}\), since
\(z_{\mathcal C}(x\pm sv_S)=t\pm s\) for \(x\in A\) and \(\norm{v_S}<C\).
Enlarging each translated set to this common domain gives
\[
 \begin{aligned}
 \sum_{|S|\le\lfloor\kappa_{\ref{lem:nondegeneracy}}m/2\rfloor}\int_A F_S(x\pm sv_S)\,d\mathcal H^{n-1}(x)
 &=\sum_{|S|\le\lfloor\kappa_{\ref{lem:nondegeneracy}}m/2\rfloor}\int_{A\pm sv_S}F_S(y)\,d\mathcal H^{n-1}(y)\\
 &\le\int_{H_{t\pm s}\cap A_{Cs}}\sum_{|S|\le\lfloor\kappa_{\ref{lem:nondegeneracy}}m/2\rfloor} F_S(y)\,d\mathcal H^{n-1}(y)\\
 &\le \sigma_{t\pm s}(H_{t\pm s}\cap\mathcal C\cap A_{Cs}).
 \end{aligned}
\]
The last inequality holds even when the translated sets overlap, since
\(\sum_{|S|\le\lfloor\kappa_{\ref{lem:nondegeneracy}}m/2\rfloor} F_S(y)\le\ind_{\mathcal C}(y)\rho_n(y)\) at every \(y\).
Substituting the two bounds above proves \eqref{eq:cell-section-comparison}.

Decrease \(c\) if necessary so that \(Cs\le h\) for \(0<s\le ch\).
Bound the geometric mean in \eqref{eq:cell-section-comparison} by the
arithmetic mean and integrate in \(s\) over this interval. By
\eqref{eq:cell-slicing} and Lemma~\ref{lem:cell-directions}(i),
\[
 ch\,\sigma_t(A)
 \le C\int_{t-ch}^{t+ch}\sigma_r(H_r\cap\mathcal C\cap A_h)\,dr
 \le C\norm{\nabla z_{\mathcal C}}\,\gamma_n(\mathcal C\cap A_h)
 \le C\gamma_n(\mathcal C\cap A_h).
\]
This proves \eqref{eq:cell-section-volume}.
\end{proof}

\begin{remark}
Since \(\ind_{\mathcal C}\rho_n\) is log-concave, Pr\'ekopa's
theorem~\cite{Prekopa} gives log-concavity of
\(t\to\sigma_t(H_t\cap\mathcal C)\),
implying $\sigma_t(H_t\cap\mathcal C)\geq \sqrt{
 \sigma_{t-s}(H_{t-s}\cap \mathcal C)\,
 \sigma_{t+s}(H_{t+s}\cap \mathcal C)}.$
Thus,
Lemma~\ref{lem:cell-translations} gives a localized
\emph{reverse Pr\'ekopa inequality for Gaussian sections}.
It must be emphasized, however, that Lemma~\ref{lem:cell-translations}
is a specific property of the activation cells, which
does not hold true for arbitrary polyhedra in $\R^n$.
\end{remark}

\begin{lemma}[Density upper bound for \(z_{\theta,i}^{(\ell)}\)]
\label{lem:density}
On the events of Lemmas~\ref{lem:norms} and~\ref{lem:nondegeneracy},
for every \(\norm{\theta-\theta_0}\le r_{\ref{lem:nondegeneracy}}\),
every neuron, every mean \(\mu\in\R^n\), and every
\(\Lambda^{-1}I_n\preceq\Sigma\preceq\Lambda I_n\), the random
variable \(z_{\theta,i}^{(\ell)}(Q)\), \(Q\sim N(\mu,\Sigma)\),
has density bounded almost everywhere by \(C_{\ref{lem:density}}\)
depending only on \(\varalpha,L,\Lambda,C_w\).
\end{lemma}
\begin{proof}
Write \(Q=\mu+\Sigma^{1/2}g\) with \(g\sim N(0,I_n)\).
Fix \(t\in\R\) and \(s>0\). We estimate the probability that
\(\bigl|z_{\theta,i}^{(\ell)}(Q)-t\bigr|\le s\) on each cell
\(\mathcal C\) of Lemma~\ref{lem:cell-count}, using the affine
extensions of Definition~\ref{def:cell-extensions}.

Let \(0<h\le1\) be chosen below and let \(G_{h,\mathcal C}\) be as in
Lemma~\ref{lem:cell-translations}. Applying \eqref{eq:cell-section-volume}
to \(A=H_r\cap G_{h,\mathcal C}\) gives
\[
 \sigma_r(H_r\cap G_{h,\mathcal C})\le\frac{C}{h}\gamma_n(\mathcal C)
 \qquad(r\in\R).
\]
Hence by \eqref{eq:cell-slicing} and Lemma~\ref{lem:cell-directions}(ii),
\[
 \gamma_n\{x\in G_{h,\mathcal C}:|z_{\mathcal C}(x)-t|\le s\}
 =\frac{1}{\norm{\nabla z_{\mathcal C}}}
   \int_{t-s}^{t+s}\sigma_r(H_r\cap G_{h,\mathcal C})\,dr
 \le\frac{Cs}{h}\gamma_n(\mathcal C).
\]
Summing over the cells gives \(Cs/h\) by Lemma~\ref{lem:cell-count}.

At any remaining (``bad'') interior point \(x\) there is a set \(S\) of
\(\lfloor\kappa_{\ref{lem:nondegeneracy}}m/2\rfloor\) earlier neurons
with \(0\le q_{j,\mathcal C}(x)\le h\) for all \(j\in S\).
Under the full Gaussian law of \(g\), the covariance matrix of
\[
 \bigl(z_{\mathcal C}(g),(q_{j,\mathcal C}(g))_{j\in S}\bigr)
\]
is the Gram matrix of the corresponding gradients. Its smallest
eigenvalue is at least \(c\) by \eqref{eq:cell-gradients}. Bounding
the joint density by \((2\pi c)^{-(|S|+1)/2}\) gives
\[
 \gamma_n\bigl\{x\in\R^n:\ |z_{\mathcal C}(x)-t|\le s,\quad
        0\le q_{j,\mathcal C}(x)\le h\ \text{for all }j\in S\bigr\}
 \le Cs(C_1h)^{|S|}.
\]
There are at most \(2^{2m(\ell-1)}\) pairs \((\mathcal C,S)\) by
Lemma~\ref{lem:cell-count} and the number of subsets of the earlier
neurons. Since \(|S|\ge\kappa_{\ref{lem:nondegeneracy}}m/4\),
we can fix \(h>0\) sufficiently small that the sum of these probabilities
is at most \(Cs\). For \(\ell=1\) there are no exceptional points.
Thus \(\Prob_Q\{|z_{\theta,i}^{(\ell)}(Q)-t|\le s\}\le Cs\) uniformly
in \(t,s\), proving
the density bound.
\end{proof}

For a parameter increment \(\Delta\), denote the derivative of
\(z_{\theta,i}^{(\ell)}(x)\) in direction \(\Delta\) by
\begin{equation}\label{pfopgknkjnlfkjnasflksj}
 \dot z_i^{(\ell)}(x)=
 \left.\frac{d}{ds}z_{\theta+s\Delta,i}^{(\ell)}(x)\right|_{s=0}.
\end{equation}
This derivative exists whenever the preceding preactivations are
nonzero, hence almost surely for \(x=X\) by Lemma~\ref{lem:density}.

To control the first order remainder for the population risk, we track
the corresponding error in each activation. Write
\(z=z_{\theta,i}^{(\ell)}(X)\), \(\widetilde z=z_{\theta+\Delta,i}^{(\ell)}(X)\)
and \(\dot z=\dot z_i^{(\ell)}(X)\). We have
\[
 \sigma(\widetilde z)-\sigma(z)-\sigma'(z)\dot z
 =\bigl[\sigma(\widetilde z)-\sigma(z+\dot z)\bigr]
  +\bigl[\sigma(z+\dot z)-\sigma(z)-\sigma'(z)\dot z\bigr].
\]
By the \(1\)-Lipschitz property of \(\sigma\), the first bracket is bounded
in absolute value by \(|\widetilde z-z-\dot z|\), which we control by induction
over the layers. The second bracket vanishes unless the segment from \(z\)
to \(z+\dot z\) meets zero, and its absolute value is at most
\(|\dot z|\ind_{\{|z|\le |\dot z|\}}\).
For deterministic \(\dot z\), Lemma~\ref{lem:density}
would give the quadratic estimate
\(|\dot z|\Prob_X\{|z|\le |\dot z|\}\le 2C_{\ref{lem:density}}\dot z^2\).
However, in our setting 
\(\dot z\) depends on the input. 
The next lemma gives a quadratic bound after
averaging over \(X\) and summing over the neurons of the layer.

\begin{lemma}[A quadratic bound for a whole layer]\label{lem:summed-crossing}
On the events of Lemmas~\ref{lem:norms} and~\ref{lem:nondegeneracy},
for every $\theta$ with \(\norm{\theta-\theta_0}\le r_{\ref{lem:nondegeneracy}}\),
every direction \(\Delta\) in the parameter space, and
\(1\le\ell\le L\),
\begin{equation}
 \sum_{i=1}^m\E_X\left[
 |\dot z_i^{(\ell)}(X)|\ind_{\{|z_{\theta,i}^{(\ell)}(X)|
                         \le |\dot z_i^{(\ell)}(X)|\}}\right]
 \le C_{\ref{lem:summed-crossing}}(m+a^2)\norm\Delta^2 .
 \label{eq:summed-crossing}
\end{equation}
\end{lemma}
\begin{proof}
Assume \(\Delta\ne0\). Given \(Y=y\), \(X\) has the law of
\(Q=\mu+\Sigma^{1/2}g\) with \(\mu=ayu\) and \(g\sim N(0,I_n)\).

\emph{The derivative on a cell.}
Recall that a cell \(\mathcal C\) of Lemma~\ref{lem:cell-count} is the closure of a
nonempty region where the preactivations
\(z_{\theta,i}^{(j)}(\mu+\Sigma^{1/2}x)\), \(j<\ell\), \(1\le i\le m\),
have prescribed strict signs. Fix the corresponding slope matrices
\(D_{\mathcal C}^{(j)}=D_\theta^{(j)}(\mu+\Sigma^{1/2}x)\),
\(x\in\operatorname{int}\mathcal C\).
Write \(\Delta W^{(j)},\Delta c^{(j)}\) for the blocks of \(\Delta\)
(differences of weight matrices and biases at $\theta+\Delta$ and $\theta$),
with \(\Delta c^{(j)}=0\) for fixed biases.

For \(1\le j\le\ell\), denote by \(Z_{\mathcal C}^{(j)}\) and
\(\dot Z_{\mathcal C}^{(j)}\) the affine extensions from
\(\operatorname{int}\mathcal C\) to \(\R^n\) of the respective maps
\[
 x\longmapsto z_\theta^{(j)}(\mu+\Sigma^{1/2}x),\qquad
 x\longmapsto \dot z^{(j)}(\mu+\Sigma^{1/2}x),
 \qquad \dot z^{(j)}=(\dot z_i^{(j)})_{i=1}^m.
\]
In particular, for neuron \(i\) in layer \(\ell\), the scalar extension
in Definition~\ref{def:cell-extensions} is
\(z_{\mathcal C}(x)=(Z_{\mathcal C}^{(\ell)}(x))_i\) for all \(x\in\R^n\).

For each \(x\in\operatorname{int}\mathcal C\), the earlier signs
persist along \(\theta+s\Delta\) for sufficiently small \(|s|\) depending
on \(x\). Thus we can differentiate \eqref{eq:forward} at \(s=0\) with
the slopes fixed. Starting with \(D_{\mathcal C}^{(0)}=I_n\),
\(Z_{\mathcal C}^{(0)}(x)=\mu+\Sigma^{1/2}x\) and
\(\dot Z_{\mathcal C}^{(0)}(x)=0\), we obtain the extensions recursively
\[
 \begin{aligned}
 Z_{\mathcal C}^{(j)}(x)
 &=W_\theta^{(j)}D_{\mathcal C}^{(j-1)}Z_{\mathcal C}^{(j-1)}(x)+c_\theta^{(j)},\\
 \dot Z_{\mathcal C}^{(j)}(x)
 &=W_\theta^{(j)}D_{\mathcal C}^{(j-1)}\dot Z_{\mathcal C}^{(j-1)}(x)
   +\Delta W^{(j)}D_{\mathcal C}^{(j-1)}Z_{\mathcal C}^{(j-1)}(x)+\Delta c^{(j)}.
 \end{aligned}
\]
Both recursions define affine functions of \(x\) on all of \(\R^n\).
Let \(E\) be the span of the rows of \(W_\theta^{(1)}\) and \(\Delta W^{(1)}\),
and let \(P_E\) be the orthogonal projection onto \(E\). Since
\[
 W_\theta^{(1)}=W_\theta^{(1)}P_E,\qquad
 \Delta W^{(1)}=\Delta W^{(1)}P_E,
\]
we may start both recursions with \(Z_{\mathcal C}^{(0)}(x)=P_E(\mu+\Sigma^{1/2}x)\)
without changing either extension in layers \(1,\ldots,\ell\).
By Lemma~\ref{lem:norms},
\(\opnorm{W_\theta^{(j)}}\le C\), while
\(\opnorm{D_{\mathcal C}^{(j-1)}}\le1\) and
\(\norm{c_\theta^{(j)}}\le\norm{\theta-\theta_0}\le1/4\).
Since \(\opnorm{\Delta W^{(j)}},\norm{\Delta c^{(j)}}\le\norm\Delta\),
induction on \(j\) in the two recursions gives, for \(1\le j\le\ell\),
\[
 \begin{aligned}
 \norm{Z_{\mathcal C}^{(j)}(x)}
 &\le C\bigl(1+\norm{P_E(\mu+\Sigma^{1/2}x)}\bigr),\\
 \norm{\dot Z_{\mathcal C}^{(j)}(x)}
 &\le C\bigl(1+\norm{P_E(\mu+\Sigma^{1/2}x)}\bigr)\norm\Delta.
 \end{aligned}
\]
By Lemma~\ref{lem:cell-count}, almost surely \(g\) lies in the interior
of some cell \(\mathcal C\), where \(\dot z^{(\ell)}(Q)=\dot Z_{\mathcal C}^{(\ell)}(g)\).
Applying the resulting bound and using \(\dim E\le2m\), we obtain
\begin{equation}
 \E_g\norm{\dot z^{(\ell)}(Q)}^2
 \le C\bigl(1+\norm{P_E\mu}^2+\tr(P_E\Sigma)\bigr)\norm\Delta^2
 \le C(m+a^2)\norm\Delta^2.
 \label{eq:preactivation-derivative-moment}
\end{equation}
Furthermore, the above
estimates imply that for each \(i\) and \(\mathcal C\), there are \(\xi_{\mathcal C,i}\in\R^n\) and
\(\beta_{\mathcal C,i}\in\R\) such that, for all \(x\in\R^n\),
\begin{equation}
 (\dot Z_{\mathcal C}^{(\ell)}(x))_i=\ip{\xi_{\mathcal C,i}}x+\beta_{\mathcal C,i},
 \qquad \norm{\xi_{\mathcal C,i}}\le C\norm\Delta,\qquad
 |\beta_{\mathcal C,i}|\le C(1+|a|)\norm\Delta.
 \label{eq:cell-derivative-coefficients}
\end{equation}
Indeed, for a bound on \(\beta_{\mathcal C,i}\), apply the bound on \(\dot Z_{\mathcal C}^{(\ell)}\) at \(x=0\).
For \(\xi_{\mathcal C,i}\), apply it at \(tx\) with \(\norm x=1\), divide by \(t\) and let
\(t\to\infty\), using \(\opnorm{\Sigma^{1/2}}\le\sqrt\Lambda\).

\emph{Reduction to $\gamma_n(A_i(r))$.}
For any two non-negative numbers \(U,V\ge0\),
\[
 U\ind_{\{V\le U\}}\le 2\int_0^\infty\ind_{\{V\le2r,\ U\ge r\}}\,dr,
\]
since the integrand equals one on \([U/2,U]\) when \(V\le U\).
Let \(A_i(r)\) consist of the points \(x\) in the cell interiors satisfying
\[
 |z_{\theta,i}^{(\ell)}(\mu+\Sigma^{1/2}x)|\le2r,\qquad
 |\dot z_i^{(\ell)}(\mu+\Sigma^{1/2}x)|\ge r.
\]
By Tonelli's theorem and the above observation, the left hand side of
\eqref{eq:summed-crossing} with \(X\) replaced by \(Q\) is at most
\(2\sum_{i=1}^m\int_0^\infty\gamma_n(A_i(r))\,dr\).
Thus, the proof of the lemma reduces to estimating $\gamma_n(A_i(r))$.

\emph{Good points.}
Fix \(i,\mathcal C\) and use \(G_{h,\mathcal C},H_t\) from Lemma~\ref{lem:cell-translations},
with \(0<h\le1\) chosen below (recall that both $G_{h,\mathcal C}$ and $H_t$
implicitly depend on $i$ and $\ell$). Apply \eqref{eq:cell-section-volume} to the set
\(A_i(r)\cap G_{h,\mathcal C}\cap H_t\). At every point \(x\) of its \(h\)-neighborhood
in \(\operatorname{int}\mathcal C\), the bound on \(\norm{\xi_{\mathcal C,i}}\)
in \eqref{eq:cell-derivative-coefficients} gives
\(|\dot z_i^{(\ell)}(\mu+\Sigma^{1/2}x)|\ge r-Ch\norm\Delta\).
Thus \eqref{eq:cell-slicing} and
Lemma~\ref{lem:cell-directions}(ii) give
\[
 \begin{aligned}
 \gamma_n(A_i(r)\cap G_{h,\mathcal C})
 &=\frac{1}{\norm{\nabla z_{\mathcal C}}}
   \int_{-2r}^{2r}\sigma_t(A_i(r)\cap G_{h,\mathcal C}\cap H_t)\,dt\\
 &\le\frac{Cr}{h}\gamma_n\{x\in\operatorname{int}\mathcal C:
       |\dot z_i^{(\ell)}(\mu+\Sigma^{1/2}x)|\ge r-Ch\norm\Delta\}.
 \end{aligned}
\]
Summing over the disjoint cell interiors and applying Tonelli's theorem,
we bound the total contribution of good points by
\[
 \begin{aligned}
 2\sum_{i=1}^m\sum_{\mathcal C}\int_0^\infty
    \gamma_n(A_i(r)\cap G_{h,\mathcal C})\,dr
 &\le\frac Ch\sum_{i=1}^m\E_g
    \int_0^{|\dot z_i^{(\ell)}(Q)|+Ch\norm\Delta}2r\,dr\\
 &=\frac Ch\sum_{i=1}^m\E_g\bigl(|\dot z_i^{(\ell)}(Q)|+Ch\norm\Delta\bigr)^2
 \le\frac Ch(m+a^2)\norm\Delta^2,
 \end{aligned}
\]
where \(G_{h,\mathcal C}\) is taken in each cell \(\mathcal C\) and the last inequality
follows from \eqref{eq:preactivation-derivative-moment} and \(h\le1\).

\emph{Bad points.} It remains to show that for a sufficiently small fixed \(h>0\),
\[
 2\sum_{i=1}^m\sum_{\mathcal C}\int_0^\infty
 \gamma_n\bigl(A_i(r)\cap(\operatorname{int}\mathcal C\setminus G_{h,\mathcal C})\bigr)\,dr
 \le C(m+a^2)\norm\Delta^2.
\]
For \(\ell=1\) there are no bad points, so we assume $\ell>1$. Each point of \(A_i(r)\cap(\operatorname{int}\mathcal C\setminus G_{h,\mathcal C})\)
belongs, for some \(S\) of size
\(\lfloor\kappa_{\ref{lem:nondegeneracy}}m/2\rfloor\), to the set
\[
 B_S(r)=\{x\in\R^n:|z_{\mathcal C}(x)|\le2r,\quad
 0\le q_{j,\mathcal C}(x)\le h\ \text{for all }j\in S\}
\]
defined using the affine extensions of Definition~\ref{def:cell-extensions}.
As in the proof of Lemma~\ref{lem:density}, \eqref{eq:cell-gradients}
bounds the covariance matrix of
\((z_{\mathcal C}(g),(q_{j,\mathcal C}(g))_{j\in S})\) below by \(cI_{|S|+1}\).
Translating \(g\) changes only the mean, so the joint density bound gives
\[
 \Prob_g\{g+x_0\in B_S(r)\}\le Cr(C_1h)^{|S|}\qquad(x_0\in\R^n).
\]
Put \(d=(1+|a|)\norm\Delta\). On \(A_i(r)\cap\operatorname{int}\mathcal C\),
\eqref{eq:cell-derivative-coefficients} gives
\(|\ip{\xi_{\mathcal C,i}}x+\beta_{\mathcal C,i}|\ge r\).
Retaining this inequality and dropping
the cell restriction, we obtain by completing the square
\[
 \begin{aligned}
 \gamma_n(A_i(r)\cap\operatorname{int}\mathcal C\cap B_S(r))
 &\le e^{-r/d}\sum_{\pm}
   \E_g\bigl[\ind_{\{g\in B_S(r)\}}e^{\pm(\ip{\xi_{\mathcal C,i}}g+\beta_{\mathcal C,i})/d}\bigr]\\
 &=e^{-r/d}\sum_{\pm}
   e^{\pm\beta_{\mathcal C,i}/d+\norm{\xi_{\mathcal C,i}}^2/(2d^2)}
   \Prob_g\{g\pm\xi_{\mathcal C,i}/d\in B_S(r)\}\\
 &\le Cr e^{-r/d}(C_1h)^{|S|},
 \end{aligned}
\]
since \(|\beta_{\mathcal C,i}|+\norm{\xi_{\mathcal C,i}}\le Cd\)
by \eqref{eq:cell-derivative-coefficients}.
By Lemma~\ref{lem:cell-count} there are at most \(m2^{2m(\ell-1)}\)
triples \((i,\mathcal C,S)\). Since \(|S|\ge\kappa_{\ref{lem:nondegeneracy}}m/4\),
we can fix \(h>0\) depending only on \(\varalpha,L,\Lambda,C_w\) so that
\(m2^{2m(\ell-1)}(C_1h)^{|S|}\le1\). The total contribution of bad points
is therefore at most
\[
 C\int_0^\infty r e^{-r/d}\,dr=Cd^2\le C(m+a^2)\norm\Delta^2.
\]
Combining the two bounds and averaging over \(y=\pm1\) proves
\eqref{eq:summed-crossing}.
\end{proof}

\begin{lemma}[Sample loss gradient bounds]
\label{lem:loss-gradient}
On the events of Lemmas~\ref{lem:norms} and~\ref{lem:nondegeneracy},
uniformly for
\(\norm{\theta-\theta_0}\le r_{\ref{lem:nondegeneracy}}\),
\begin{equation}
 \begin{aligned}
 \norm{\nabla_\theta\mathcal{L}\bigl(Yf_\theta(X)\bigr)}
    &\le C_{\ref{lem:loss-gradient}}\bigl(1+\norm X\bigr),\\
 \E_{X,Y}\norm{\nabla_\theta\mathcal{L}\bigl(Yf_\theta(X)\bigr)}^2
    &\le C_{\ref{lem:loss-gradient}}(n+a^2).
 \end{aligned}
 \label{eq:gradient-moments}
\end{equation}
\end{lemma}
\begin{proof}
Fix an initialization in the two stated events.
The backward recursion \eqref{eq: vvectors} and the matrix norm bounds
in Lemma~\ref{lem:norms} give \(\norm{v_\theta^{(j)}(x)}\le C\).
Combining this with
\(\norm{h_\theta^{(j)}(x)}\le C(1+\norm x)\) from the same lemma,
\(h_\theta^{(0)}(x)=x\), and \(0\le\rho_\theta(x,y)\le1\)
in Lemma~\ref{lem:sample-gradients} bounds the norm of every weight
and bias gradient block by \(C(1+\norm x)\).
There are at most \(2L\) such blocks, which proves the pointwise bound.
Its second moment satisfies
\[
 \E_{X,Y}\norm{\nabla_\theta\mathcal L(Yf_\theta(X))}^2
 \le2C^2\bigl(1+\E_X\norm X^2\bigr)
 =2C^2(1+\tr\Sigma+a^2)\le C(n+a^2).
\]
This proves both inequalities in \eqref{eq:gradient-moments}.
\end{proof}

\begin{lemma}[Regularity and gradient bound for $R$]
\label{lem:risk-gradient}
On the events of Lemmas~\ref{lem:norms} and~\ref{lem:nondegeneracy},
\(R\) is continuously differentiable for
\(\norm{\theta-\theta_0}\le r_{\ref{lem:nondegeneracy}}\), with
\(\nabla R(\theta)=\E_{X,Y}[\nabla_\theta\mathcal L(Yf_\theta(X))]\).
Explicitly, for every \(1\le\ell\le L\),
\[
 \begin{aligned}
 \nabla_{W^{(\ell)}}R(\theta)
   &=-\E_{X,Y}\Bigl[Y\rho_\theta(X,Y)v_\theta^{(\ell)}(X)
                    \bigl(h_\theta^{(\ell-1)}(X)\bigr)^\top\Bigr],\\
 \nabla_{c^{(\ell)}}R(\theta)
   &=-\E_{X,Y}\Bigl[Y\rho_\theta(X,Y)v_\theta^{(\ell)}(X)\Bigr],
 \end{aligned}
\]
where the second identity applies when biases are trained, and
the expectations are over a fresh observation \((X,Y)\) with
\(\theta\) fixed.
Moreover, uniformly for
\(\norm{\theta-\theta_0}\le r_{\ref{lem:nondegeneracy}}\),
\begin{equation}
 \norm{\nabla R(\theta)}\le C_{\ref{lem:risk-gradient}}\sqrt{m+a^2}.
 \label{eq:population-gradient-bound}
\end{equation}
\end{lemma}
\begin{proof}
Fix an initialization in the two stated events. The score bound in
\eqref{eq:feature-bounds} of Lemma~\ref{lem:basic}, together with
\(|\mathcal L'|\le1\), gives the sample loss Lipschitz bound
with constant \(C(1+\norm x)\). Lemma~\ref{lem:loss-gradient}
gives the same bound for the sample gradient norm.
We next prove differentiability of \(R\). Fix
\(\norm{\theta-\theta_0}\le r_{\ref{lem:nondegeneracy}}\).
Lemma~\ref{lem:density} and the finiteness of the collection of
neurons imply that, for almost every \(x\), all preactivations at
\(\theta\) are nonzero. For each such \(x\), their signs remain
unchanged in some parameter neighborhood of \(\theta\), by
continuity. In that neighborhood the score is polynomial in the
parameters and the sample loss is smooth. Hence, as
\(\Delta\to0\) the bounds above give
\[
 \frac{\left|\mathcal L(yf_{\theta+\Delta}(x))-\mathcal L(yf_\theta(x))
       -\ip{\nabla_\theta\mathcal L(yf_\theta(x))}\Delta\right|}{\norm\Delta}
 \le2C(1+\norm x).
\]
This holds for sufficiently small \(\Delta\ne0\), and the right side has finite
expectation under the Gaussian mixture.
Dominated convergence, applied to this remainder, therefore yields
\[
 R(\theta+\Delta)=R(\theta)
       +\ip{\E_{X,Y}\nabla_\theta\mathcal L(Yf_\theta(X))}\Delta
       +o(\norm\Delta).
\]
This in turn proves
\(\nabla R(\theta)=\E_{X,Y}\nabla_\theta\mathcal L(Yf_\theta(X))\).
Substitution of \eqref{eq:sample-gradients} gives the first two display
identities in the statement.

We next prove continuity of this gradient. Suppose
\(\theta_k\to\theta\) within the stated parameter range.
For almost every \(x\), continuity of the preactivations and their
nonzero values at \(\theta\) imply
\(D_{\theta_k}^{(j)}(x)=D_\theta^{(j)}(x)\) for all layers and all
sufficiently large \(k\), with the threshold allowed to depend on
\(x\). Thus, for almost every \(x\),
\[
 \left.\nabla_\vartheta\mathcal L(yf_\vartheta(x))\right|_{\vartheta=\theta_k}
 \longrightarrow\nabla_\theta\mathcal L(yf_\theta(x)).
\]
The difference between these sample gradients has norm at most
\(2C(1+\norm x)\). Dominated convergence therefore gives convergence
of their expectations, which are the population gradients. Hence
\(\norm{\nabla R(\theta_k)-\nabla R(\theta)}\to0\).
This proves the continuous differentiability asserted in the lemma.

For \eqref{eq:population-gradient-bound}, take any \(U\in\R^{m\times n}\) with \(\hsnorm U=1\). Since \(\norm{v_\theta^{(1)}(X)}\le C\),
\(|Y|\rho_\theta(X,Y)\le1\), and
\(\E_X XX^\top=\Sigma+a^2uu^\top\), Cauchy--Schwarz gives
\[
 \Bigl|\ip{\nabla_{W^{(1)}}R(\theta)}{U}\Bigr|
 \le C\E_X\norm{UX}
 \le C\sqrt{\tr(U\Sigma U^\top)+a^2\norm{Uu}^2}
 \le C\sqrt{\Lambda+a^2}\le C\sqrt{m+a^2}.
\]
Here \(\tr(U\Sigma U^\top)\le\Lambda\hsnorm U^2=\Lambda\)
and \(\norm{Uu}\le\hsnorm U\norm u=1\).
Taking the supremum over these \(U\) bounds the Hilbert--Schmidt
norm of the first weight matrix block. For \(\ell\ge2\), the outer product
formula for the sample gradient and Lemma~\ref{lem:moments} give
\[
 \hsnorm{\nabla_{W^{(\ell)}}R(\theta)}
 \le C\E_X\norm{h_\theta^{(\ell-1)}(X)}
 \le C\sqrt{\E_X\norm{h_\theta^{(\ell-1)}(X)}^2}
 \le C\sqrt{m+a^2}.
\]
Every trained bias gradient block has Euclidean norm at most
\(\E_X\norm{v_\theta^{(\ell)}(X)}\le C\).
The full gradient concatenates these \(L\) matrix blocks and,
when biases are trained, \(L\) bias blocks. Their squared norms
sum to at most \(C(m+a^2)\), proving \eqref{eq:population-gradient-bound}.
\end{proof}

Before stating the main result of the section, we mention some related works.
\cite[Theorem~4]{AZLS} proves a semi-smoothness
bound for the empirical squared loss of deep ReLU networks, with an
additional error term linear in the size of the perturbation.
For a ReLU network with one hidden layer and standard Gaussian 
inputs~\cite[Lemma~5.2]{ZYWG} proves that the gradient
of the population squared loss is Lipschitz near the parameters of
the teacher network.

\begin{proposition}[Quality of first order approximation for $R(\theta)$]
\label{prop:taylor}
On the events of Lemmas~\ref{lem:norms} and~\ref{lem:nondegeneracy},
if both \(\norm{\theta-\theta_0}\le r_{\ref{lem:nondegeneracy}}\) and
\(\norm{\widetilde\theta-\theta_0}\le r_{\ref{lem:nondegeneracy}}\), then
\begin{equation}
 \begin{aligned}
 \Bigl|R(\widetilde\theta)-R(\theta)
       -\ip{\nabla R(\theta)}{\widetilde\theta-\theta}\Bigr|
 \le C_{\ref{prop:taylor}}(m+a^2)
                 \norm{\widetilde\theta-\theta}^2.
 \end{aligned}
 \label{eq:taylor}
\end{equation}
\end{proposition}
\begin{proof}
Fix an initialization in the two stated events and set
\(\Delta=\widetilde\theta-\theta\). Use the directional derivatives
\(\dot z^{(\ell)}\) from \eqref{pfopgknkjnlfkjnasflksj} and denote by
\(\Delta W^{(\ell)}\) and \(\Delta c^{(\ell)}\) the corresponding
weight and bias increments, with \(\Delta c^{(\ell)}=0\) when the
biases are fixed. For almost every input \(x\) all preactivations at
\(\theta\) are nonzero by Lemma~\ref{lem:density}. At such an input put
\[
 \begin{aligned}
 \dot h^{(\ell)}(x)
 &=\left.\frac{d}{ds}h_{\theta+s\Delta}^{(\ell)}(x)\right|_{s=0}
   =D_\theta^{(\ell)}(x)\dot z^{(\ell)}(x),\\
 e_\ell(x)&=h_{\widetilde\theta}^{(\ell)}(x)
             -h_\theta^{(\ell)}(x)-\dot h^{(\ell)}(x)
 \qquad(1\le\ell\le L),
 \end{aligned}
\]
and \(\dot h^{(0)}(x)=e_0(x)=0\).

Adding and subtracting \(\sigma(z_\theta^{(\ell)}(x)+\dot z^{(\ell)}(x))\)
in the definition of \(e_\ell(x)\), we obtain
\begin{equation}
 \begin{aligned}
 e_\ell(x)
 &=\Bigl[\sigma(z_{\widetilde\theta}^{(\ell)}(x))
       -\sigma(z_\theta^{(\ell)}(x)+\dot z^{(\ell)}(x))\Bigr]\\
 &\quad+\Bigl[\sigma(z_\theta^{(\ell)}(x)+\dot z^{(\ell)}(x))
       -\sigma(z_\theta^{(\ell)}(x))-D_\theta^{(\ell)}(x)\dot z^{(\ell)}(x)\Bigr].
 \end{aligned}
 \label{eq:layer-error-decomposition}
\end{equation}
For the first bracket in \eqref{eq:layer-error-decomposition},
we apply the \(1\)-Lipschitz bound for \(\sigma\)
coordinatewise
to obtain
\[
 \norm{\sigma(z_{\widetilde\theta}^{(\ell)}(x))
       -\sigma(z_\theta^{(\ell)}(x)+\dot z^{(\ell)}(x))}
 \le \norm{z_{\widetilde\theta}^{(\ell)}(x)-z_\theta^{(\ell)}(x)-\dot z^{(\ell)}(x)}.
\]
To estimate the right hand side, we differentiate the preactivation
in \eqref{eq:forward} to get
\[
 \dot z^{(\ell)}(x)=W_\theta^{(\ell)}\dot h^{(\ell-1)}(x)
     +\Delta W^{(\ell)}h_\theta^{(\ell-1)}(x)+\Delta c^{(\ell)}.
\]
Subtract this expression from the difference of the formulas for
\(z_{\widetilde\theta}^{(\ell)}(x)\) and \(z_\theta^{(\ell)}(x)\)
in \eqref{eq:forward}. The bias increments cancel and we obtain
\[
 \begin{aligned}
 z_{\widetilde\theta}^{(\ell)}(x)-z_\theta^{(\ell)}(x)-\dot z^{(\ell)}(x)
 =W_\theta^{(\ell)}e_{\ell-1}(x)
      +\Delta W^{(\ell)}
         \bigl(h_{\widetilde\theta}^{(\ell-1)}(x)
                    -h_\theta^{(\ell-1)}(x)\bigr).
 \end{aligned}
\]
Thus, by the triangle inequality, the Euclidean norm of the first
bracket in \eqref{eq:layer-error-decomposition} is at most
\[
 \opnorm{W_\theta^{(\ell)}}\norm{e_{\ell-1}(x)}
       +\opnorm{\Delta W^{(\ell)}}\norm{h_{\widetilde\theta}^{(\ell-1)}(x)
                                      -h_\theta^{(\ell-1)}(x)}.
\]
For the second bracket in \eqref{eq:layer-error-decomposition}
we use, coordinate by coordinate,
\[
 |\sigma(z+\dot z)-\sigma(z)-\sigma'(z)\dot z|
 \le |\dot z|\ind_{\{|z|\le|\dot z|\}}.
\]
Thus its expected Euclidean norm is at most the left hand side
of \eqref{eq:summed-crossing}. Combining the estimates and applying Lemma~\ref{lem:summed-crossing} gives
\[
 \begin{aligned}
 \E_X\norm{e_\ell(X)}
 &\le \opnorm{W_\theta^{(\ell)}}\E_X\norm{e_{\ell-1}(X)}
 +\opnorm{\Delta W^{(\ell)}}\E_X
       \norm{h_{\widetilde\theta}^{(\ell-1)}(X)-h_\theta^{(\ell-1)}(X)}\\
 &\quad+C_{\ref{lem:summed-crossing}}(m+a^2)\norm\Delta^2.
 \end{aligned}
\]

To estimate the second term on the right hand side, let \(E\)
be the span of the rows of the first weight matrices at
\(\theta,\widetilde\theta\). As in Lemma~\ref{lem:summed-crossing},
both networks depend only on \(P_E x\), and
\(\E_X\norm{P_E X}^2\le2\Lambda m+a^2\).
Thus Lemma~\ref{lem:basic} gives
\[
 \E_X\norm{h_{\widetilde\theta}^{(\ell-1)}(X)-h_\theta^{(\ell-1)}(X)}^2
     \le C(m+a^2)\norm\Delta^2,
\]
where we include the case $\ell=1$.
Using the Cauchy--Schwarz inequality and Lemma~\ref{lem:norms}, we obtain
\[
 \begin{aligned}
 \E_X\norm{e_\ell(X)}
 &\le C\E_X\norm{e_{\ell-1}(X)}
       +C\hsnorm{\Delta W^{(\ell)}}\sqrt{m+a^2}\norm\Delta
       +C(m+a^2)\norm\Delta^2\\
 &\le C\E_X\norm{e_{\ell-1}(X)}+C(m+a^2)\norm\Delta^2.
 \end{aligned}
\]
Iteration bounds \(\E_X\norm{e_L(X)}\) by \(C(m+a^2)\norm\Delta^2\).

Since \(f_\theta(X)=b^\top h_\theta^{(L)}(X)\) with \(b\) fixed,
the error in the first order approximation of the score is
\[
 f_{\widetilde\theta}(X)-f_\theta(X)-b^\top\dot h^{(L)}(X)=b^\top e_L(X).
\]
By Lemma~\ref{lem:risk-gradient} and the chain rule,
\[
 \ip{\nabla R(\theta)}{\Delta}
 =\E_{X,Y}\bigl[\mathcal L'(Yf_\theta(X))\,Yb^\top\dot h^{(L)}(X)\bigr].
\]
Since \(\norm b=1\), the second moment bound for the activations at
\(\ell=L\) gives
\[
 \E_X|f_{\widetilde\theta}(X)-f_\theta(X)|^2
     \le C(m+a^2)\norm\Delta^2.
\]
Applying Taylor's formula to \(\mathcal L\) at \(Yf_\theta(X)\) with
increment \(Y(f_{\widetilde\theta}(X)-f_\theta(X))\), using
\(|\mathcal L''|\le1/4\) and taking expectations, we obtain
\[
 \begin{aligned}
 \left|R(\widetilde\theta)-R(\theta)-\ip{\nabla R(\theta)}{\Delta}\right|
 &\le \left|\E_{X,Y}\bigl[\mathcal L'(Yf_\theta(X))\,Yb^\top e_L(X)\bigr]\right|
        +\tfrac18\E_X|f_{\widetilde\theta}(X)-f_\theta(X)|^2\\
 &\le \E_X\norm{e_L(X)}
        +\tfrac18\E_X|f_{\widetilde\theta}(X)-f_\theta(X)|^2
 \le C(m+a^2)\norm\Delta^2.
 \end{aligned}
\]
Here we used \(|\mathcal L'|\le1\), \(\norm b=1\), and the bounds above
on \(\E_X\norm{e_L(X)}\) and the second moment of the score difference.
This proves \eqref{eq:taylor}.
\end{proof}

\section{Vectors $\mathfrak w,P_\ell,V_\ell$ and their delocalization}
\label{sec:delocalization}

Define
\begin{equation}
 \mathfrak{w}=\bigl(W_{\theta_0}^{(2)}\bigr)^\top\cdots
       \bigl(W_{\theta_0}^{(L)}\bigr)^\top b,
 \label{eq:w-choice}
\end{equation}
and keep \(\mathfrak{w}\) fixed after initialization.
The vector $\mathfrak{w}$ will play a key role in the analysis.
To illustrate its relevance,
suppose first that every activation in our network is replaced by the identity,
all biases are zero, and the matrices in layers \(2,\ldots,L\)
are kept at initialization. The score of this linear network is
\[
 x\longmapsto b^\top W_{\theta_0}^{(L)}\cdots
                 W_{\theta_0}^{(2)}W^{(1)}x
             =\mathfrak{w}^\top W^{(1)}x.
\]
For any \(v\in\R^m\), applying rank one update
\(W^{(1)} \to W^{(1)}+tvu^\top\) therefore changes the score by
\[
 \mathfrak{w}^\top(W^{(1)}+tvu^\top)x-\mathfrak{w}^\top W^{(1)}x
       =t\ip{\mathfrak{w}}{v}\,(u^\top x).
\]
Clearly,
\(v=\mathfrak{w}/\norm{\mathfrak{w}}\) maximizes the coefficient \(\ip{\mathfrak{w}}{v}\) among
\(\norm v\le1\).
The choice \(v=\mathfrak{w}\) gives the positive coefficient
\(\norm{\mathfrak{w}}^2\), and hence amplifies the separation.
For the actual leaky ReLU network, it is 
shown in Lemma~\ref{lem:initial-witness}
that \(\mathfrak{w}\) tends to have a positive correlation
with the backward vector $v_\theta^{(1)}(x)$ defined by \eqref{eq: vvectors}.
That, together with the classical gradient formulas from
Lemma~\ref{lem:sample-gradients},
will imply that during the training process the averaged minibatch gradients
do not vanish and the learning progresses.
``Activation-free'' backward vectors have
been used in literature to analyze learning in deep networks;
see, in particular, \cite{CGDeep}, \cite{GLC}.

\medskip

Define
\[
 V_1(x)=\mathfrak{w},\qquad
 V_\ell(x)=W_{\theta_0}^{(\ell)} D_{\theta_0}^{(\ell-1)}(x)\cdots W_{\theta_0}^{(2)}D_{\theta_0}^{(1)}(x)\mathfrak{w}
       \quad(2\le\ell<L),
\]
\[
 P_1(x)=W_{\theta_0}^{(1)}u,\qquad
 P_\ell(x)=W_{\theta_0}^{(\ell)} D_{\theta_0}^{(\ell-1)}(x)\cdots W_{\theta_0}^{(2)}D_{\theta_0}^{(1)}(x)W_{\theta_0}^{(1)}u
       \quad(2\le\ell<L).
\]
The vector \(P_\ell(x)\) measures the first order change in the
layer \(\ell\) preactivation when the input moves in the mixture
direction \(u\). The chain rule gives
\[
 P_\ell(x)=\left.\frac{d}{dt}
             z_{\theta_0}^{(\ell)}(x+tu)\right|_{t=0}.
\]
The vector \(V_\ell(x)\) measures the first order change in the
same preactivation if we instead add \(t\mathfrak{w}\) to the first
preactivation, keep the input and weights fixed, and recompute the
subsequent layers. 
Let \(\Delta\) be the parameter direction
whose first weight block is \(\mathfrak{w}u^\top\) and whose other
weight and bias blocks are zero.
Then
\[
 \left.\frac{d}{ds}z_{\theta_0+s\Delta}^{(\ell)}(x)\right|_{s=0}
       =(u^\top x)V_\ell(x).
\]
These derivative identities hold whenever all scalar preactivations in
layers preceding \(\ell\) are nonzero. The algebraic products above
define \(V_\ell,P_\ell\) at every input, using our convention $\sigma'(0)=\varalpha$. 

\medskip

The goal of this section is to bound the average squared magnitude
of the largest coordinates of \(V_\ell,P_\ell\).
For related arguments in literature we refer, in particular, to~\cite[Lemma~7.4(a); arXiv version]{AZLS}
proving delocalization bounds for backward vectors in randomly initialized
deep ReLU networks,
and to~\cite[Lemma~B.2; arXiv version]{ZCZG}.

\smallskip

For a measurable
\(Z:\R^n\to\R^m\), write
\[
 |Z(x)|_{(1)}\ge\cdots\ge|Z(x)|_{(m)}
\]
for its coordinate magnitudes in non-increasing order. 

\begin{lemma}[Delocalization of $V_\ell,P_\ell$]\label{lem:gate-energy}
Fix any deterministic Borel probability measure \(\nu\) on \(\R^n\) and
a deterministic integer \(k\in\{1,\ldots,m\}\), both chosen before
initialization. Recall the event that the initialized spectral norm
bounds in Lemma~\ref{lem:norms} hold. Except with probability
\(C_{\ref{lem:gate-energy}}n^{-(K+20)}\), that event implies,
simultaneously for every \(1\le\ell<L\) and both \(Z=V_\ell,P_\ell\),
\begin{equation}
 \left(\int\sum_{j=1}^k|Z(x)|_{(j)}^2\,d\nu(x)\right)^{1/2}
 \le C_{\ref{lem:gate-energy}}\Biggl[
       \left(\frac{k}{m}\right)^{1/4}
       +\sqrt{\frac{(K+1)\log n}{m}}\Biggr].
 \label{eq:gate-energy}
\end{equation}
The constant \(C_{\ref{lem:gate-energy}}\) depends only on \(L,C_w\).
\end{lemma}

\begin{remark}[Applications]
For \(V_\ell\), we shall use the above lemma with the Gaussian mixture measure
\[
 \nu=\tfrac12N(au,\Sigma)+\tfrac12N(-au,\Sigma)
\]
and with
\[
 k=\left\lceil m\min\Biggl\{1,C_{\ref{cor:gates}}\Biggl(r^{2/3}
       +\sqrt{\frac{(K+1)\log n}{m}}\Biggr)\Biggr\}\right\rceil.
\]
Here \(r\) is as in Corollary~\ref{cor:gates}.
For \(P_\ell\), we shall use the law \(\nu\) of \(G+Su\),
where \(G\sim N(0,\Sigma)\) and \(S\) is independent and uniform
on \([-a,a]\), and take
\[
 k=\left\lceil m\min\Biggl\{1,C_{\ref{cor:gates}}\Biggl(\delta_{n,m}^{2/3}
       +\sqrt{\frac{(K+1)\log n}{m}}\Biggr)\Biggr\}\right\rceil,
\]
with parameter \(\delta_{n,m}\) to be defined later in \eqref{eq:delta}.
\end{remark}

\begin{proof}[Proof of Lemma~\ref{lem:gate-energy}]
First consider \(Z(x)=B(x)v\), where \(v\sim N(0,I_m/m)\)
and \(B:\R^n\to\R^{m\times m}\) is fixed and measurable with
\(\sup_x\opnorm{B(x)}\le M_0\). Set
\[
 \Psi(v)=\left(\int\sum_{j=1}^k|B(x)v|_{(j)}^2\,d\nu(x)\right)^{1/2}.
\]
At each input, Cauchy--Schwarz gives
\[
 \sum_{j=1}^k|B(x)v|_{(j)}^2
 \le\sqrt k\left(\sum_{j=1}^k|B(x)v|_{(j)}^4\right)^{1/2}
 \le\sqrt k\left(\sum_{j=1}^m|(B(x)v)_j|^4\right)^{1/2}.
\]
Integrate this inequality and apply Cauchy--Schwarz once more,
using \(\int1\,d\nu=1\). This gives
\(\Psi(v)^2\le\sqrt k\bigl(\int\sum_j|(B(x)v)_j|^4\,d\nu(x)\bigr)^{1/2}\);
taking square roots yields
\[
 \Psi(v)\le k^{1/4}
       \left(\int\sum_{j=1}^m|(B(x)v)_j|^4\,d\nu(x)\right)^{1/4}.
\]
The Gaussian fourth moment identity in \eqref{eq:gaussian-row-facts}
and the bound on each row norm of \(B(x)\) yield
\[
 \E_v\int\sum_{j=1}^m|(B(x)v)_j|^4\,d\nu(x)
 \le 3M_0^4/m.
\]
Combining the last relations with Jensen's inequality then gives
\(\E_v\Psi(v)\le C M_0(k/m)^{1/4}\).
For \(y\in\R^m\), the square root of the sum of its largest \(k\)
squared coordinates is the maximum of \(\norm{y_I}\) over all
coordinate sets \(I\) of size \(k\), and hence is \(1\)-Lipschitz
in \(y\). Therefore
\[
 |\Psi(v)-\Psi(\widetilde v)|
 \le\left(\int\norm{B(x)(v-\widetilde v)}^2\,d\nu(x)\right)^{1/2}
 \le M_0\norm{v-\widetilde v}.
\]
Gaussian concentration in \eqref{eq:gaussian-concentration} now implies
\[
 \Prob_v\left\{\Psi(v)>C M_0(k/m)^{1/4}+M_0t\right\}
 \le 2e^{-cmt^2},\qquad t>0.
\]

\medskip

Since \(\norm b=1\), the vector
\(\bigl(W_{\theta_0}^{(L)}\bigr)^\top b\) has law \(N(0,I_m/m)\).
Each \(V_\ell(x)\) is \(B_\ell(x)\bigl(W_{\theta_0}^{(L)}\bigr)^\top b\),
where \(B_\ell\) depends only on earlier matrices. Their initialized
spectral norm bounds and
\(\opnorm{D_{\theta_0}^{(j)}(x)}\le1\) give
\(\sup_x\opnorm{B_\ell(x)}\le C\).
For each fixed choice of these earlier matrices satisfying the norm
bound, the preceding Gaussian estimate gives
\[
 \Prob_{W_{\theta_0}^{(L)}}\Biggl\{
 \left(\int\sum_{j=1}^k|V_\ell(x)|_{(j)}^2\,d\nu(x)\right)^{1/2}
 >C(k/m)^{1/4}+Ct\Biggr\}\le2e^{-cmt^2},\qquad t>0.
\]
The last matrix is still unconditioned here; intersect with its
spectral norm event only after applying this estimate.

For \(P_\ell\), condition on the matrices preceding layer \(\ell\)
and write \(P_\ell(x)=W_{\theta_0}^{(\ell)}d(x)\), where
\(d(x)=u\) for \(\ell=1\) and
\(d(x)=D_{\theta_0}^{(\ell-1)}(x)P_{\ell-1}(x)\) otherwise.
On the earlier spectral norm event, \(\sup_x\norm{d(x)}\le C\).
The same Lipschitz argument shows that
\[
 W\longmapsto
 \left(\int\sum_{j=1}^k|Wd(x)|_{(j)}^2\,d\nu(x)\right)^{1/2}
\]
is \(C\)-Lipschitz in the Hilbert--Schmidt norm: its change between
\(W\) and \(\widetilde W\) is at most
\[
 \left(\int\norm{(W-\widetilde W)d(x)}^2\,d\nu(x)\right)^{1/2}
 \le C\hsnorm{W-\widetilde W}.
\]
With \(W=W_{\theta_0}^{(\ell)}\) and the earlier matrices fixed,
the independent Gaussian rows give
\[
 \E_W\int\sum_{j=1}^m|(Wd(x))_j|^4\,d\nu(x)
 \le
 \begin{cases}
  3m/n^2,&\ell=1,\\
  C/m,&2\le\ell<L.
 \end{cases}
\]
Here a row contributes \(3/n^2\) for \(d=u\), and
\(3\norm{d(x)}^4/m^2\) otherwise.
Since \(m\le C_w n\), both bounds are at most \(C/m\).
The same coordinate estimate and Jensen's inequality thus bound
the mean of the displayed functional by \(C(k/m)^{1/4}\).
Its Lipschitz constant in the underlying standard Gaussian entries
is at most \(C/\sqrt n\) in the first layer and \(C/\sqrt m\)
thereafter. Gaussian concentration therefore bounds a deviation
\(t\) above its mean with failure probability at most \(2e^{-cnt^2}\)
and \(2e^{-cmt^2}\), respectively. Since \(n\ge m/C_w\), both
are at most \(2e^{-c'mt^2}\), with \(c'\) depending only on \(L,C_w\).
Intersect with the current matrix's norm event after this estimate.

Finally take \(t=C\sqrt{(K+1)\log n/m}\), with sufficiently large
coefficient, and take a union bound over the \(2(L-1)\) choices of
layer and vector type. This proves \eqref{eq:gate-energy}.
\end{proof}

\section{On correlation of $v_\theta^{(1)}(x)$ and $\mathfrak{w}$}
\label{sec:witness}

Recall the definition of $\mathfrak{w}$ in \eqref{eq:w-choice}.
Define
\begin{equation}
 S_\theta(x)=\ip{v_\theta^{(1)}(x)}{\mathfrak{w}},
 \label{eq:witness-definition}
\end{equation}
where the vector $v_\theta^{(1)}(x)$ appears in the gradient formulas \eqref{eq:sample-gradients}
for the first hidden layer.
Thus, $S_\theta(x)$ measures correlation between $\mathfrak{w}$ and $v_\theta^{(1)}(x)$.
The coefficient \(S_\theta(x)\) has an explicit product representation
\begin{equation}
 S_\theta(x)=b^\top D_\theta^{(L)}(x)W^{(L)}D_\theta^{(L-1)}(x)W^{(L-1)}
       \cdots D_\theta^{(2)}(x)W^{(2)}D_\theta^{(1)}(x)\mathfrak{w}.
 \label{eq:witness}
\end{equation}

The goal of this section is to show that, with certain qualifications for $\theta$ and $x$,
\(S_\theta(x)\) tends to stay positive. Proposition~\ref{prop:gradient} below
converts this correlation into a lower bound for the population gradient
norm, which will force the risk to decrease during training.

\medskip

Recall that under the ``good event'' from Lemma~\ref{lem:norms}, we have
\begin{equation}
 \opnorm{W_{\theta_0}^{(j)}}\le4\qquad(2\le j\le L).
 \label{eq:witness-spectral-bounds}
\end{equation}

\begin{lemma}[Positive $S_{\theta}(x)$ at initialization]
\label{lem:initial-witness}
There are constants \(\kappa_{\ref{lem:initial-witness}},C_{\ref{lem:initial-witness}},
c_{\ref{lem:initial-witness}}>0\), depending only on \(\varalpha,L,C_w\),
such that for every fixed \(x\ne0\),
\begin{equation}
 \Prob\bigl\{S_{\theta_0}(x)<\kappa_{\ref{lem:initial-witness}},\
     \text{\eqref{eq:witness-spectral-bounds} holds}\bigr\}
       \le C_{\ref{lem:initial-witness}}e^{-c_{\ref{lem:initial-witness}}m}.
 \label{eq:pointwise-witness}
\end{equation}
Furthermore, for every fixed \(d>0\), outside an $\theta_0$--measurable event of probability
\(\tilde C_{\ref{lem:initial-witness}}(d)\,e^{-c_{\ref{lem:initial-witness}}m}\),
we have
\begin{equation}
 \E_X\pos{\kappa_{\ref{lem:initial-witness}}-S_{\theta_0}(X)}\le d,
 \label{eq:initial-defect}
\end{equation}
where the multiple \(\tilde C_{\ref{lem:initial-witness}}(d)\) may depend on \(d\).
\end{lemma}
\begin{proof}
Let \(c_\sigma=(1+\varalpha)/2\).
For fixed \(x\ne0\), define
\[
 M_1(x)=D_{\theta_0}^{(1)}(x),\qquad
 M_j(x)=D_{\theta_0}^{(j)}(x)W_{\theta_0}^{(j)}M_{j-1}(x)\bigl(W_{\theta_0}^{(j)}\bigr)^\top\quad(2\le j\le L-1).
\]
Then \(\tr M_1(x)\ge\varalpha m\) and, under
\eqref{eq:witness-spectral-bounds} for indices \(2,\ldots,j\),
\(\opnorm{M_j(x)}\le16^{j-1}\).
Taking the diagonal entries of
\(D_{\theta_0}^{(j)}(x)W_{\theta_0}^{(j)}M_{j-1}(x)
 (W_{\theta_0}^{(j)})^\top\) gives
\begin{equation}\label{eq: tracerecursion}
 \tr M_j(x)=\sum_{i=1}^m
 \sigma'\bigl(W_{\theta_0,i,:}^{(j)}h_{\theta_0}^{(j-1)}(x)\bigr)
 W_{\theta_0,i,:}^{(j)}M_{j-1}(x)
 \bigl(W_{\theta_0,i,:}^{(j)}\bigr)^\top.
\end{equation}
Conditionally on the first \(j-1\) matrices, both the incoming
activation vector and \(M_{j-1}(x)\) are fixed. The transposed rows
\(\bigl(W_{\theta_0,i,:}^{(j)}\bigr)^\top\) remain independent
\(N(0,I_m/m)\) vectors by the initialization rule, so the displayed
summands are conditionally independent. For a generic transposed row
\(v\sim N(0,I_m/m)\), the quadratic form is even in \(v\), whereas
the two slopes paired by \(v\mapsto-v\) sum to \(2c_\sigma\).
For each fixed nonzero input, the first activations are nonzero almost
surely. Since the later square matrices are invertible almost surely
and \(\varalpha>0\), all subsequent incoming representations are nonzero.
Thus the conditional mean of a summand is \(c_\sigma\tr M_{j-1}(x)/m\).
Gaussian symmetry also gives \(\E_{\theta_0}\tr M_1(x)=c_\sigma m\),
so induction yields 
$$\E_{\theta_0}\tr M_j(x)=c_\sigma^j m,\quad 1\le j\le L-1.$$

We next verify the identity
\begin{equation}
 \E_{\theta_0}S_{\theta_0}(x)
 =c_\sigma^L=\Bigl(\frac{1+\varalpha}{2}\Bigr)^L.
 \label{eq:witness-mean}
\end{equation}
Note that the correlation can be explicitly defined as
\begin{equation}\label{eq: Slnrpkjfnslkfjn}
S_{\theta_0}(x)
=b^\top D_{\theta_0}^{(L)}(x)W_{\theta_0}^{(L)}
M_{L-1}(x)\bigl(W_{\theta_0}^{(L)}\bigr)^\top b.    
\end{equation}
Condition on the first \(L-1\) weight matrices. Expanding the above
quadratic form, we get
\[
 S_{\theta_0}(x)=\sum_{i,k=1}^m b_i b_k
   \sigma'\bigl(W_{\theta_0,i,:}^{(L)}h_{\theta_0}^{(L-1)}(x)\bigr)
   W_{\theta_0,i,:}^{(L)}M_{L-1}(x)
   \bigl(W_{\theta_0,k,:}^{(L)}\bigr)^\top.
\]
For \(i\ne k\), the conditional expectation of this summand is
zero, since \(W_{\theta_0,k,:}^{(L)}\) is centered and independent of
\(W_{\theta_0,i,:}^{(L)}\).
For \(i=k\), repeating the sign symmetry trick gives expectation
\(b_i^2c_\sigma\tr M_{L-1}(x)/m\). Summing and using
\(\sum_i b_i^2=1\), the conditional mean of \(S_{\theta_0}(x)\) is
\(c_\sigma\tr M_{L-1}(x)/m\). Applying our expression for $\E_{\theta_0}\tr M_{L-1}(x)$ 
proves \eqref{eq:witness-mean}.

We now prove the concentration assertion. For the trace recursion in \eqref{eq: tracerecursion},
the absolute value of a summand is at most
\(\opnorm{M_{j-1}(x)}\norm v^2\). Under
\eqref{eq:witness-spectral-bounds} for indices \(2,\ldots,j-1\), this
is bounded by \(C\norm v^2\), and
$
 \E_v e^{c\norm v^2}\le C
$
for a fixed sufficiently small \(c>0\). Thus the summands
have uniformly bounded exponential moments of their absolute values.
Next, we show how that implies a lower bound on the trace of $M_j(x)$.
It is sufficient to control the conditional expectation of the trace from below.
Let \(\mathcal F_{j-1}\) be the
sigma-algebra generated by the first \(j-1\) weight matrices.
By the above computations, the conditional mean of the trace is
\[
 \E\bigl[\tr M_j(x)\mid\mathcal F_{j-1}\bigr]
 =c_\sigma\tr M_{j-1}(x).
\]
The induction starts with the deterministic bound
\[
 \tr M_1(x)=\tr D_{\theta_0}^{(1)}(x)\ge\varalpha m.
\]
Suppose that the earlier weight matrices satisfy their spectral norm bounds
and that the induction hypothesis holds:
\[
 \tr M_{j-1}(x)\ge
 \varalpha(c_\sigma/2)^{j-2}m.
\]
Then
\[
 \begin{aligned}
 \E\bigl[\tr M_j(x)\mid\mathcal F_{j-1}\bigr]
 \ge c_\sigma\varalpha(c_\sigma/2)^{j-2}m
 =2\varalpha(c_\sigma/2)^{j-1}m.
 \end{aligned}
\]
Since \(\varalpha>0\) and \(L\) are fixed, this is a fixed positive
multiple of \(m\). Bernstein's inequality therefore gives
\[
 \Prob\left\{
 \tr M_j(x)
 <\frac12\E\bigl[\tr M_j(x)\mid\mathcal F_{j-1}\bigr]
 \,\middle|\,\mathcal F_{j-1}\right\}
 \le Ce^{-cm}.
\]
Consequently, except with this conditional failure probability,
\begin{equation}
 \tr M_j(x)\ge\varalpha(c_\sigma/2)^{j-1}m,
 \label{eq:trace-induction}
\end{equation}
completing the induction step.

Set \(M=M_{L-1}(x)\) and \(q=\varalpha(c_\sigma/2)^{L-2}\).
Condition on the weight matrices $W_{\theta_0}^{(1)},\dots,W_{\theta_0}^{(L-1)}$ 
satisfying \(\tr M\ge q\,m\)
and \(\opnorm M\le C\). Note that 
\(\bigl(W_{\theta_0}^{(L)}\bigr)^\top b\sim N(0,I_m/m)\). Let \(\lambda_1,\ldots,\lambda_m\) be the
eigenvalues of \((M+M^\top)/2\). Orthogonal invariance gives
\[
 \big(\bigl(W_{\theta_0}^{(L)}\bigr)^\top b\big)^\top M\;\bigl(W_{\theta_0}^{(L)}\bigr)^\top b-\frac{\tr M}{m}
 \ \stackrel{\mathrm{law}}=\ 
 \frac1m\sum_{i=1}^m\lambda_i(g_i^2-1),
 \qquad g_i\stackrel{\mathrm{iid}}\sim N(0,1).
\]
Here \(\max_i|\lambda_i|\le C\) controls largest subexponential moment of the summands, and
\(\sum_i\lambda_i^2\le Cm\).
Hence,
\begin{equation}\label{eq:alkjbksjfhbskjfh}
 \E_{W_{\theta_0}^{(L)}}\exp\!\Bigl[t\Bigl(\big(\bigl(W_{\theta_0}^{(L)}\bigr)^\top b\big)^\top
 M\;\bigl(W_{\theta_0}^{(L)}\bigr)^\top b-\frac{\tr M}{m}\Bigr)\Bigr]
 \le\exp(Ct^2/m)\qquad(|t|\le cm).    
\end{equation}

Orient the rows in the $L$--th layer toward \(h_{\theta_0}^{(L-1)}(x)\) i.e represent
\(W_{\theta_0}^{(L)}=\diag(\xi)\widetilde W_{\theta_0}^{(L)}\), where, 
each row of $\widetilde W_{\theta_0}^{(L)}$ has positive scalar product with
\(h_{\theta_0}^{(L-1)}(x)\), and,
conditional on the oriented rows,
the \(\xi_j\)'s are independent uniform signs.
The identity \(\sigma'(s)=c_\sigma+\frac{1-\varalpha}{2}\operatorname{sgn}(s)\)
away from zero together with \eqref{eq: Slnrpkjfnslkfjn} yields
\begin{equation}
 S_{\theta_0}(x)=c_\sigma \big(\bigl(W_{\theta_0}^{(L)}\bigr)^\top b\big)^\top
 M\;\bigl(W_{\theta_0}^{(L)}\bigr)^\top b
 +\frac{1-\varalpha}{2}b^\top \widetilde W_{\theta_0}^{(L)}M\;\bigl(W_{\theta_0}^{(L)}\bigr)^\top b.
 \label{eq:last-orientation}
\end{equation}
Condition now on the earlier matrices, so that the required spectral norm events hold.
Note that our probabilistic lower bound on $\tr M$ together with the
exponential moment bound in \eqref{eq:alkjbksjfhbskjfh} imply
that the first summand in \eqref{eq:last-orientation}
is bounded below by a dimension independent positive constant with a probability exponentially close to one.
Next, condition on the oriented last rows, $\widetilde W_{\theta_0}^{(L)}$,
with \(\opnorm{\widetilde W_{\theta_0}^{(L)}}\le4\),
leaving only randomness of signs for the rows of $ W_{\theta_0}^{(L)}$.
The second form in
\eqref{eq:last-orientation} is a centered Rademacher sum
with the sum of squares of the coefficients bounded by $C/m$.
Hoeffding's inequality bounds its absolute value after multiplication
by \((1-\varalpha)/2\) by \(c_\sigma q/8\), with conditional
probability exponentially close to one.
The preceding argument show that one can take 
\(\kappa_{\ref{lem:initial-witness}}=c_\sigma q/8\) for the first assertion of the lemma.

Finally, under \eqref{eq:witness-spectral-bounds},
\(\norm{\mathfrak w}\le4^{L-1}\) by its product definition, and
\eqref{eq:witness} gives
\(|S_{\theta_0}(x)|\le4^{L-1}\norm{\mathfrak w}
\le16^{L-1}\le20^{L-1}\).
Thus, on our spectral norm event from Lemma~\ref{lem:norms}, the expression $\pos{\kappa_{\ref{lem:initial-witness}}-S_{\theta_0}(x)}$ is bounded by \(\kappa_{\ref{lem:initial-witness}}+20^{L-1}\) and vanishes
whenever \(S_{\theta_0}(x)\ge\kappa_{\ref{lem:initial-witness}}\). 
On the other hand, the above computation shows that for any given $x$,
$S_{\theta_0}(x)\ge\kappa_{\ref{lem:initial-witness}}$ with probability exponentially close to one.
By considering the product space for $(\theta_0,X)$, we get the second assertion.
\end{proof}

\begin{remark}[On initialized tangent feature space]
\label{rem:tangent-classifier}
Fix either training convention for biases. The initialized tangent feature is
\[
 \phi_0(x)=\nabla_\theta f_{\theta_0}(x).
\]
For a unit vector \(q\in\R^n\), let \(\Delta_q\) be the parameter
direction whose first weight block is \(\mathfrak wq^\top\) and whose
remaining blocks are zero. The first layer gradient formula gives
\begin{equation}
 g_q(x):=\ip{\phi_0(x)}{\Delta_q}
       =(q^\top x)\ip{v_{\theta_0}^{(1)}(x)}{\mathfrak w}
       =(q^\top x)S_{\theta_0}(x).
 \label{eq:ntk-feature}
\end{equation}
The above arguments show that, with
initialization probability at least \(1-C\delta^{-1}e^{-cm}\),
\[
 \Prob_X\{S_{\theta_0}(X)\le0\}\le\delta.
\]
On this event, simultaneously for every unit \(q\), the classifier
\(\operatorname{sgn}g_q(x)\) agrees with
\(\operatorname{sgn}(q^\top x)\) outside this same exceptional set.
In particular, choosing
\[
 q=\frac{\Sigma^{-1}u}{\norm{\Sigma^{-1}u}}
\]
gives the Bayes direction and hence
\begin{equation}
 \begin{aligned}
 \Prob_{X,Y}\{Yg_q(X)\le0\}
 \le\Prob_{X,Y}\{Yq^\top X\le0\}+\delta
 =\Phi\!\left(-a\sqrt{u^\top\Sigma^{-1}u}\right)+\delta.
 \end{aligned}
 \label{eq:ntk-bayes-error}
\end{equation}
Taking \(\delta=\varepsilon/2\), for sufficiently large \(n\),
the conditions
\[
 m\ge C\bigl((K+1)\log n+\log(2/\varepsilon)\bigr),\qquad
 a\ge C_\Lambda\sqrt{\log(2/\varepsilon)}
\]
suffice for a tangent feature classifier with error at most
\(\varepsilon\), with initialization probability at least \(1-n^{-K}\).
Thus, the initialized tangent feature space
comprises a classifier achieving near optimal accuracy.
This observation does not by itself establish a comparison of the nonlinear SGD
trajectory with training the linearized network.
\end{remark}

The next lemma shows that $S_\theta(X)$ tends to stay in close proximity to
$S_{\theta_0}(X)$, whenever $\theta$ is close to initialization.
The difference $S_\theta(X)-S_{\theta_0}(X)$
is represented via a telescopic sum, with subsequence control of individual terms.
A key technical element of the proof is an upper bound on
$\norm{\bigl(D_\theta^{(\ell)}(X)
-D_{\theta_0}^{(\ell)}(X)\bigr)V_\ell(X)}$
which is obtained by combining the delocalization estimates for $V_\ell$
with the upper bound on the number of changed activation slopes
from Corollary~\ref{cor:gates}.

\begin{lemma}[Uniform stability of $S_\theta(X)$]\label{lem:stability}
Fix \(0<r\le1/2\) and assume \((K+1)\log n\le m\).
Except on an additional initialization event of probability at most
\(C_{\ref{lem:gate-energy}}n^{-(K+20)}\), the initialized
spectral norm event of Lemma~\ref{lem:norms} and the event of
the ``activation signs stability'' Corollary~\ref{cor:gates} imply
\begin{equation}
 \sup_{\norm{\theta-\theta_0}\le r\min\{1,\sqrt{m(1+a^2/n)}/a\}}\E_X\bigl|S_\theta(X)-S_{\theta_0}(X)\bigr|
 \le C_{\ref{lem:stability}}\,r^{1/6}+C_{\ref{lem:stability}}\,\Bigl(\frac{(K+1)\log n}{m}\Bigr)^{1/8}.
 \label{eq:witness-stability}
\end{equation}
\end{lemma}
\begin{proof}
Set
\[
 p=\min\Biggl\{1,C_{\ref{cor:gates}}\Biggl(r^{2/3}
       +\sqrt{\frac{(K+1)\log n}{m}}\Biggr)\Biggr\},
 \qquad k=\lceil pm\rceil.
\]
Apply delocalization Lemma~\ref{lem:gate-energy}
with this \(k\) and the population input law \(\nu\) of \(X\).
This gives the additional failure probability in the statement.
From now on, we condition on the ``good'' $\theta_0$--measurable event obtained by intersecting
the events of Lemma~\ref{lem:norms} and Corollary~\ref{cor:gates}
as well as the event of Lemma~\ref{lem:gate-energy}.

Fix any parameter \(\theta\) in the stated range. The restriction
\(r\le1/2\) allows us to use the norm bounds of
Lemma~\ref{lem:norms}. For a fixed input \(x\), replace the factors in
\eqref{eq:witness} successively from left to right, starting with
the initialized product. Each difference has current factors on
its left and initialized factors on its right. More explicitly,
with products ordered in decreasing indices from left to right
and empty products equal to the identity,
\begin{equation}
 \begin{aligned}
 S_\theta(x)-S_{\theta_0}(x)
 ={}&b^\top\bigl(D_\theta^{(L)}(x)-D_{\theta_0}^{(L)}(x)\bigr)
       W_{\theta_0}^{(L)}D_{\theta_0}^{(L-1)}(x)V_{L-1}(x)\\
 &+\sum_{\ell=1}^{L-1}b^\top
       \left(\prod_{j=L}^{\ell+1}D_\theta^{(j)}(x)W_\theta^{(j)}\right)
       \bigl(D_\theta^{(\ell)}(x)-D_{\theta_0}^{(\ell)}(x)\bigr)V_\ell(x)\\
 &+\sum_{\ell=2}^{L}b^\top
       \left(\prod_{j=L}^{\ell+1}D_\theta^{(j)}(x)W_\theta^{(j)}\right)
       D_\theta^{(\ell)}(x)\;
       \bigl(W_\theta^{(\ell)}-W_{\theta_0}^{(\ell)}\bigr)
       D_{\theta_0}^{(\ell-1)}(x)V_{\ell-1}(x).
 \end{aligned}
 \label{eq:witness-telescoping}
\end{equation}
The first line isolates the slope change in the last layer. The first sum
contains all remaining slope changes, with the initialized
vectors \(V_\ell(x)\) on their right. The second sum contains the
changes of \(W^{(2)},\ldots,W^{(L)}\). The first weight matrix and
all biases affect \(S_\theta(x)\) through the slope matrices
\(D_\theta^{(\ell)}(x)\).

The weight norms in this identity are at most five, the slope norms
at most one, and \(\norm{\mathfrak w}\le4^{L-1}\).
The sum of weight changes is therefore bounded in absolute value by
\(C\sum_{\ell=2}^L\hsnorm{W_\theta^{(\ell)}-W_{\theta_0}^{(\ell)}}
\le Cr\), since \(L\) is fixed.
Thus, to prove the required result we have to analyze the first term and the first sum.
At a layer \(\ell<L\), the
vector to the right in the first sum is \(V_\ell(x)\) and the
row vector on the left of $D_\theta^{(\ell)}(x)-D_{\theta_0}^{(\ell)}(x)$
has norm at most
\(C\). Let \(I(x)\) be the set of changed slopes at this layer.
Corollary~\ref{cor:gates} gives \(\E_X|I(X)|\le pm\le k\).
Consider for a moment any measurable vector-valued function \(Z:\R^n\to\R^m\).
The Cauchy--Schwarz inequality and \(\E_X\max\{1,|I(X)|/k\}\le2\) give
\begin{equation}
 \E_X\left(\sum_{j\in I(X)}|Z_j(X)|^2\right)^{1/2}
 \le\sqrt2\left(\E_X\sum_{j=1}^k|Z(X)|_{(j)}^2\right)^{1/2}.
 \label{eq:averaged-coordinate-selection}
\end{equation}
Since each slope changes by at most one, the assertion of delocalization
Lemma~\ref{lem:gate-energy} gives
\[
 \begin{aligned}
 \E_X\norm{\bigl(D_\theta^{(\ell)}(X)
                 -D_{\theta_0}^{(\ell)}(X)\bigr)V_\ell(X)}
 \le\sqrt2\left(\E_X\sum_{j=1}^k|V_\ell(X)|_{(j)}^2\right)^{1/2}
 \le C\Biggl(p^{1/4}+\sqrt{\frac{(K+1)\log n}{m}}\Biggr).
 \end{aligned}
\]
Multiplying by the bounded left row vector gives the
same bound (by the order of magnitude) for this term of the telescopic sum.
Thus, we have treated the first sum, and it only remains to consider the standalone
first term in \eqref{eq:witness-telescoping}.
At the last layer, \(|b_j|=m^{-1/2}\) gives
\[
 \E_X\norm{\bigl(D_\theta^{(L)}(X)-D_{\theta_0}^{(L)}(X)\bigr)b}
 \le\E_X\sqrt{|I(X)|/m}\le\sqrt p.
\]
The remaining product has bounded norm, so this term contributes
at most \(C\sqrt p\).
Since \(p\le C\Bigl(r^{2/3}+\sqrt{\frac{(K+1)\log n}{m}}\Bigr)\), these bounds
sum to \eqref{eq:witness-stability}. 
\end{proof}

\section{A lower bound on the gradient of the population risk}

The purpose of this section is to turn the positive correlation
estimate for the vectors $\mathfrak w$ and $v_\theta^{(1)}(x)$
obtained in the preceding section, into a bound on the gradient
of the population risk $R(\theta)$.

\begin{lemma}[A few bounds involving logistic moments]\label{lem:relative}
Let \(F\) be as in \eqref{eq:F}.
On the event of Lemma~\ref{lem:norms}, for every \(\theta\) with
\(\norm{\theta-\theta_0}\le 1/2\),
\begin{equation}
 \begin{aligned}
 \bigl(\E_{X,Y}\rho_\theta(X,Y)^2\bigr)^{1/2}&\le e^{2F^2} \E_{X,Y}\rho_\theta(X,Y),\\
 \E_{X,Y}\bigl[\rho_\theta(X,Y)|Z(X,Y)|\bigr]
     &\le e^{2F^2}\bigl(\E_{X,Y}\rho_\theta(X,Y)\bigr)\bigl(\E_{X,Y}Z(X,Y)^2\bigr)^{1/2}
 \end{aligned}
 \label{eq:relative}
\end{equation}
for every square integrable \(Z(X,Y)\). Furthermore,
\begin{equation}
 \begin{aligned}
 R(\theta)&\le\bigl(2+4R(\theta)+2F e^{2F^2}\bigr)\E_{X,Y}\rho_\theta(X,Y),\\
 \E_{X,Y}\rho_\theta(X,Y)&\ge\frac{\min\{R(\theta),1\}}{6+2F e^{2F^2}}.
 \end{aligned}
 \label{eq:risk-proxy}
\end{equation}
Here, $\rho_\theta(X,Y)$ is defined as in Subsection~\ref{sec:training oskfjns}.
\end{lemma}
\begin{proof}
Recall that \(\rho(s)=(1+e^s)^{-1}\).
Fix an initialization in the stated event. By Lemma~\ref{lem:basic}
and \(|(\log\rho)'|\le1\), for each \(y\in\{-1,1\}\) the map
\(g\mapsto\log\rho(yf_\theta(ya u+\Sigma^{1/2}g))\)
is \(F\)-Lipschitz. Applying the Gaussian exponential moment bound
\eqref{eq:gaussian-concentration} with exponent two, and then
Jensen's inequality, gives
\[
 \begin{aligned}
 \E_{X,Y}[\rho_\theta(X,Y)^2\mid Y=y]
 &\le e^{2F^2}
       \exp\!\bigl(2\E_{X,Y}[\log\rho_\theta(X,Y)\mid Y=y]\bigr)\\
 &\le e^{2F^2}
       \bigl(\E_{X,Y}[\rho_\theta(X,Y)\mid Y=y]\bigr)^2.
 \end{aligned}
\]
Averaging the two classes and using the nonnegativity of their
conditional means yields
\[
 \bigl(\E_{X,Y}\rho_\theta(X,Y)^2\bigr)^{1/2}
 \le\sqrt2e^{F^2}\E_{X,Y}\rho_\theta(X,Y)
 \le e^{2F^2}\E_{X,Y}\rho_\theta(X,Y),
\]
since \(F\ge1\). This proves the first assertion in \eqref{eq:relative}; the second is an immediate application
of the Cauchy--Schwarz inequality.

\medskip

Set \(\mu_y=\E_{X,Y}[Yf_\theta(X)\mid Y=y]\) for \(y\in\{-1,1\}\).
For \(s\ge0\), \(\mathcal L(s)\le e^{-s}\le2\rho(s)\).
For \(s<0\), \(\mathcal L(s)\le1+(-s)\) and \(\rho(s)\ge1/2\).
Together these prove
\begin{equation}\label{lahjkblakjblakj}
\mathcal{L}(s)\le2\rho(s)(1+(-s)_+)\quad\mbox{ for all }s.
\end{equation}
For each \(y\in\{-1,1\}\),
\[
 (-\mu_y)_+\le\mathcal L(\mu_y)
 \le\E_{X,Y}\bigl[\mathcal L(Yf_\theta(X))\mid Y=y\bigr]
 \le2R(\theta),
\]
where we used \(\mathcal L(s)=\log(1+e^{-s})\ge(-s)_+\) and convexity of $\mathcal L$.
Further, the variance bound in \eqref{eq:gaussian-concentration}
gives
\[
 \E_{X,Y}|Yf_\theta(X)-\mu_Y|^2
 =\frac12\sum_{y=\pm1}\Var_{X\mid Y=y}\bigl(yf_\theta(X)\bigr)
 \le F^2.
\]
Using
\(( -Yf_\theta(X))_+\le(-\mu_Y)_++|Yf_\theta(X)-\mu_Y|\),
and since \((-\mu_y)_+\le2R(\theta)\) for both classes,
\[
\begin{aligned}
(-Yf_\theta(X))_+
\le2R(\theta)+|Yf_\theta(X)-\mu_Y|.
\end{aligned}
\]
Now, use \eqref{lahjkblakjblakj} to obtain
\[
\mathcal L(Yf_\theta(X))
\le
2\rho_\theta(X,Y)
\bigl(1+2R(\theta)+|Yf_\theta(X)-\mu_Y|\bigr).
\]
Taking expectations yields
\[
\begin{aligned}
R(\theta)
\le2(1+2R(\theta))\,\mathbb E_{X,Y}\rho_\theta(X,Y)
\quad+2\mathbb E_{X,Y}
 \bigl[\rho_\theta(X,Y)|Yf_\theta(X)-\mu_Y|\bigr].
\end{aligned}
\]
The Cauchy--Schwarz inequality and the two moment bounds already proved imply
\[
\begin{aligned}
\mathbb E_{X,Y}
 \bigl[\rho_\theta(X,Y)|Yf_\theta(X)-\mu_Y|\bigr]
&\le
\bigl(\mathbb E_{X,Y}\rho_\theta(X,Y)^2\bigr)^{1/2}
\bigl(\mathbb E_{X,Y}|Yf_\theta(X)-\mu_Y|^2\bigr)^{1/2}\\
&\le F e^{2F^2}\,\mathbb E_{X,Y}\rho_\theta(X,Y).
\end{aligned}
\]
Combining these gives
\[
R(\theta)\le
\bigl(2+4R(\theta)+2F e^{2F^2}\bigr)
\,\mathbb E_{X,Y}\rho_\theta(X,Y).
\]
Dividing by the coefficient of \(\E_{X,Y}\rho_\theta(X,Y)\),
and considering \(R(\theta)\le1\) and \(R(\theta)\ge1\) separately,
gives the second inequality in \eqref{eq:risk-proxy}.
\end{proof}

The next proposition converts the positive correlation with
\(\mathfrak{w}\) into a lower bound for the actual population gradient
norm. Thus, within the stated neighborhood, the gradient cannot be
small while the risk remains bounded away from zero. This bound will control the time and parameter movement needed to reach
the successive risk levels in Section~\ref{sec:stopping}.

\begin{proposition}[A useful gradient in a neighborhood of $\theta_0$]
\label{prop:gradient}
There are \(0<r_{\ref{prop:gradient}}\leq r_{\ref{lem:nondegeneracy}}/2\) and
\(a_{\ref{prop:gradient}}>0\),
depending only on \(\varalpha,L,\Lambda,C_w\), with the following property.
Fix \(K\) and a deterministic \(a\ge a_{\ref{prop:gradient}}\).
For all sufficiently large \(n\), if
\(\frac{(K+1)\log n}{m}\) is below a sufficiently small constant
depending only on \(\varalpha,L,\Lambda,C_w\), then, on a $\theta_0$--measurable event
of probability at least
\[
 1-C_{\ref{prop:gradient}}n^{-(K+20)}
 -C_{\ref{prop:gradient}}e^{-c_{\ref{prop:gradient}}m}
 -C_{\ref{prop:gradient}}m e^{-c_{\ref{prop:gradient}}n},
\]
every \(\theta\) satisfying
\[
 \norm{\theta-\theta_0}\le r_{\ref{prop:gradient}}\,
              \min\{1,\sqrt{m(1+a^2/n)}/a\}
\]
obeys
\begin{equation}
 \norm{\nabla R(\theta)}\ge\frac{\kappa_{\ref{lem:initial-witness}} a}{2\cdot4^{L-1}}\E_{X,Y}\rho_\theta(X,Y).
 \label{eq:gradient-Q}
\end{equation}
Consequently, on the same event and under the same assumptions,
every such \(\theta\) also satisfies
\begin{equation}
 \norm{\nabla R(\theta)}
 \ge\frac{\kappa_{\ref{lem:initial-witness}} a}{2\cdot4^{L-1}(6+2F e^{2F^2})}
                         \min\{R(\theta),1\}.
 \label{eq:gradient-R}
\end{equation}
Here \(F\) is from \eqref{eq:F}.
\end{proposition}
\begin{proof}
Choose \(d_* =\kappa_{\ref{lem:initial-witness}}^2/[64e^{4F^2}(20^{L-1}+1)]\). Take the radius
\(r_{\ref{prop:gradient}}\le\min\{r_{\ref{lem:nondegeneracy}}/2,1/100\}\)
small enough that the first term
on the right of \eqref{eq:witness-stability} is at most \(d_*/4\).
Require \(\frac{(K+1)\log n}{m}\) small enough that the other
term is at most \(d_*/4\).
This produces a fixed lower bound on the width multiple \(C_w'\) from the main theorem, independent
of \(a,\varepsilon,K\).

With these deterministic choices, apply Corollary~\ref{cor:gates}
and Lemma~\ref{lem:stability} with radius \(r_{\ref{prop:gradient}}\).
Intersect their good initialization events with those of
Lemmas~\ref{lem:norms}, \ref{lem:nondegeneracy}, and~\ref{lem:initial-witness},
the last applied with \(d=d_*/4\).
By the union bound, the probability of the complement is at most
the bound in the proposition, after enlarging \(C_{\ref{prop:gradient}}\)
and decreasing \(c_{\ref{prop:gradient}}\) if necessary.
Fix any initialization in this intersection for the rest of the proof.
All expectations below are over fresh population inputs and labels,
with this initialization fixed.

For these parameters, \eqref{eq:witness} and the initialized
product defining \(\mathfrak w\) give
\[
 \norm{\mathfrak w}\le4^{L-1},\qquad
 |S_\theta(x)|\le5^{L-1}4^{L-1}=20^{L-1}.
\]
Uniformly on the ball in the parameter space, the scalar $S_\theta(X)$ satisfies
\[
 \begin{gathered}
 \E_X \pos{\kappa_{\ref{lem:initial-witness}}-S_\theta(X)}\le d_*,\qquad 0\le \pos{\kappa_{\ref{lem:initial-witness}}-S_\theta(x)}\le 20^{L-1}+1,\\
 \E_{X,Y}\bigl[\rho_\theta(X,Y)\pos{\kappa_{\ref{lem:initial-witness}}-S_\theta(X)}\bigr]\le\kappa_{\ref{lem:initial-witness}} \E_{X,Y}\rho_\theta(X,Y)/8.
 \end{gathered}
\]
Indeed, for the first identity, the
bound on $S_{\theta_0}$ 
and the stability estimate from Lemma~\ref{lem:stability} add to at most \(d_*\).
The second identity follows from the earlier observation.
Finally, combining the first two bounds, we get that
the second moment of $\pos{\kappa_{\ref{lem:initial-witness}}-S_\theta(X)}$ 
has magnitude at most
\((20^{L-1}+1)d_*=\kappa_{\ref{lem:initial-witness}}^2/(64e^{4F^2})\).
Applying Lemma~\ref{lem:relative} therefore proves the last assertion.
By \eqref{eq:sample-gradients} and \eqref{eq:witness-definition},
the exact gradient identity is
\[
 \ip{-\nabla_{W^{(1)}}R(\theta)}{\mathfrak{w}u^\top}
 =\E_{X,Y}\bigl[\rho_\theta(X,Y)Y(u^\top X)S_\theta(X)\bigr],
\]
where the interchanging of integration and differentiation
is justified in
Lemma~\ref{lem:risk-gradient}. Since \(Yu^\top X=a+Yu^\top G\) and
\(\E_G(u^\top G)^2=u^\top\Sigma u\le\Lambda\), the signal term is
at least \(7\kappa_{\ref{lem:initial-witness}} a\,\E_{X,Y}\rho_\theta(X,Y)/8\).
For the remaining term, Cauchy--Schwarz and Lemma~\ref{lem:relative}
give
\[
 \bigl|\E_{Y,G}[\rho_\theta(X,Y)Y(u^\top G)S_\theta(X)]\bigr|
 \le20^{L-1}e^{2F^2}\sqrt\Lambda\,\E_{X,Y}\rho_\theta(X,Y).
\]
Thus the right side of the gradient identity is at least
\[
 (7\kappa_{\ref{lem:initial-witness}} a/8-20^{L-1}e^{2F^2}\sqrt\Lambda)\E_{X,Y}\rho_\theta(X,Y)\ge\kappa_{\ref{lem:initial-witness}} a\E_{X,Y}\rho_\theta(X,Y)/2
\]
when, for example,
\(a\ge a_{\ref{prop:gradient}}=8\cdot20^{L-1}e^{2F^2}\sqrt\Lambda/\kappa_{\ref{lem:initial-witness}}\).
Since \(\hsnorm{\mathfrak{w}u^\top}=\norm{\mathfrak{w}}\le4^{L-1}\), this proves
\eqref{eq:gradient-Q}. Combining this bound with the second inequality
in \eqref{eq:risk-proxy} proves \eqref{eq:gradient-R} on the same event.
\end{proof}

\section{Removing the offset}
\label{sec:offset}

We define the {\it offset regime} as a realization of the 
parameter value $\theta$ corresponding to a large risk
(the precise threshold is given in Lemma~\ref{lem:offset-gradient} below).
The goal of the section is to show that in this regime
the risk gradient length scales as $\sqrt{m}$, leading to a rapid 
descent to a {\it moderate} risk value.
As is shown in the proof of the main result of the section---Lemma~\ref{lem:offset-gradient}---the offset regime for the risk implies high value of the score mean $\E_X f_\theta(X)$,
whereas the absolute difference of conditional means
$$
\big|\E_{X,Y}\bigl[f_\theta(X)\mid Y=1\bigr]-\E_{X,Y}\bigl[f_\theta(X)\mid Y=-1\bigr]\big|
$$
is controlled from above by a small multiple of $a$ in Lemma~\ref{lem:local-gap}.
Those features lead to the non-cancellation 
(class-wise asymmetry) of $Y\rho_\theta(X,Y)$ as was already mentioned in
the proof overview, and ultimately guarantees the desired lower bound on the gradient.

\begin{lemma}[Class-wise score difference at initialization]
\label{lem:initial-score}
There is \(C_{\ref{lem:initial-score}}\ge1\), depending only on
\(\varalpha,L,\Lambda,C_w\), such that, under the initialized spectral
bounds and the bound on \(\norm{W_{\theta_0}^{(1)}u}\) in
Lemma~\ref{lem:norms}, and with additional $\theta_0$--measurable failure at most
\(C_{\ref{lem:initial-score}}n^{-(K+20)}\),
\begin{equation}
 \Bigl|\E_{X,Y}\bigl[f_{\theta_0}(X)\mid Y=1\bigr]-\E_{X,Y}\bigl[f_{\theta_0}(X)\mid Y=-1\bigr]\Bigr|
 \le C_{\ref{lem:initial-score}}a\sqrt{\frac{(K+1)\log n}{n}}.
 \label{eq:initial-score}
\end{equation}
\end{lemma}
\begin{proof}
Condition on \(W_{\theta_0}^{(1)},\ldots,W_{\theta_0}^{(L-1)}\), and write
\(h_\pm(x)=h_{\theta_0}^{(L-1)}(x\pm au)\). Pointwise,
\[
 \norm{h_+(G)-h_-(G)}\le2a4^{L-2}\norm{W_{\theta_0}^{(1)}u}
 \le Ca\sqrt{m/n}.
\]
For a last layer row \(v\sim N(0,I_m/m)\), set
\(J(v)=\E_G[\sigma(v^\top h_+(G))-\sigma(v^\top h_-(G))]\).
For \(p\ge1\), the \(1\)-Lipschitz property
of \(\sigma\) and the triangle inequality in $L_p(v)$ give
\[
 \begin{aligned}
 \bigl(\E_v|J(v)|^p\bigr)^{1/p}
 &\le \E_G\Bigl(\E_v\bigl|\sigma(v^\top h_+(G))
                   -\sigma(v^\top h_-(G))\bigr|^p\Bigr)^{1/p}\\
 &\le \E_G\Bigl(\E_v\bigl|v^\top(h_+(G)-h_-(G))\bigr|^p\Bigr)^{1/p}\\
 &\le C\sqrt{p/m}\,\E_G\norm{h_+(G)-h_-(G)}
 \le Ca\sqrt{p/n}.
 \end{aligned}
\]
For the last line, with \(G\) fixed, the scalar product $v^\top(h_+(G)-h_-(G))$ is a centered
Gaussian with variance \(\norm{h_+(G)-h_-(G)}^2/m\), so
\eqref{eq:gaussian-row-facts} applies.
Thus the centered \(J(v)\) is subgaussian with parameter
\(Ca/\sqrt n\). Since \(\sum_i b_i=0\), the class-wise score
difference equals
\[
 \sum_i b_i\left[J\!\left(\bigl(W_{\theta_0,i,:}^{(L)}\bigr)^\top\right)
                         -\E_vJ(v)\right].
\]
Conditional independence of these rows and
\(\sum_i b_i^2=1\) give the tail bound
\(2\exp(-cnt^2/a^2)\) at threshold \(t\).
Taking \(t=Ca\sqrt{(K+1)\log n/n}\) proves the claimed bound.
\end{proof}

\begin{remark}[Absolute scores and class-wise differences]
It is not difficult to check that in case $m=n$
and in the simplified setting where the input vector is isotropic Gaussian,
the absolute value of $\E_G\,f_{\theta_0}(G)$ is bounded away from zero
with a constant probability. More generally, considering the class differences
allows for extra cancellations which are unavailable
when estimating $|\E_X\,f_{\theta_0}(X)|$.
\end{remark}

The next lemma strengthens the earlier statement to parameters in a small neighborhood of $\theta_0$:

\begin{lemma}[Class-wise score difference in a small ball]
\label{lem:local-gap}
Assume \(a\le\sqrt m\), and fix a deterministic radius
\(d\in[n^{-1},1/2]\).
Intersect the events of Lemmas~\ref{lem:norms} and~\ref{lem:initial-score}
with the auxiliary event of Corollary~\ref{cor:gates} for this radius \(d\).
Except for additional $\theta_0$--measurable failure event of probability at most
\(C_{\ref{lem:local-gap}}n^{-(K+20)}\), these events imply
\begin{equation}
 \begin{gathered}
 \sup_{\norm{\theta-\theta_0}\le d}
 \Bigl|\E_{X,Y}\bigl[f_\theta(X)\mid Y=1\bigr]-\E_{X,Y}\bigl[f_\theta(X)\mid Y=-1\bigr]\Bigr|\\
 \le C_{\ref{lem:local-gap}}a\Biggl[\sqrt{\frac{(K+1)\log n}{n}}
                  +d^{1/6}+\Bigl(\frac{(K+1)\log n}{m}\Bigr)^{1/8}\Biggr].
 \end{gathered}
 \label{eq:local-gap}
\end{equation}
The constant \(C_{\ref{lem:local-gap}}>0\) depends only on
\(\varalpha,L,\Lambda,C_w\).
\end{lemma}
\begin{proof}
Here \(\partial_u f_\theta(x)
=\left.\frac{d}{dt}f_\theta(x+tu)\right|_{t=0}\) denotes the scalar
derivative of the score in the input direction \(u\); at points of
differentiability it equals \(\ip{\nabla_x f_\theta(x)}u\).
For each fixed admissible \(\theta\), the chain rule gives,
for almost every \((G,s)\) with respect to Gaussian measure times
Lebesgue measure on $\R$,
\[
 \frac{d}{ds}f_\theta(G+su)=\partial_u f_\theta(G+su)
 =b^\top D_\theta^{(L)}(G+su)W^{(L)}\cdots
          D_\theta^{(1)}(G+su)W^{(1)}u.
\]
We use Lemma~\ref{lem:gate-energy} with the law \(\nu\) of
\(G+Su\), where \(S\) is independent and uniform on \([-a,a]\), and set
\[
 p=\min\Biggl\{1,C_{\ref{cor:gates}}\Biggl(d^{2/3}
       +\sqrt{\frac{(K+1)\log n}{m}}\Biggr)\Biggr\},
 \qquad k=\lceil pm\rceil.
\]
Both \(\nu\) and \(k\) are deterministic.

At a fixed input \(x\) where both chain rules hold, we telescope the
matrix product defining \(\partial_u f_\theta(x)\), to obtain
\begin{equation}
 \begin{aligned}
 \partial_u f_\theta(x)-\partial_u f_{\theta_0}(x)
 ={}&b^\top\bigl(D_\theta^{(L)}(x)-D_{\theta_0}^{(L)}(x)\bigr)
       W_{\theta_0}^{(L)}D_{\theta_0}^{(L-1)}(x)P_{L-1}(x)\\
 &+\sum_{\ell=1}^{L-1}b^\top
       \left(\prod_{j=L}^{\ell+1}D_\theta^{(j)}(x)W_\theta^{(j)}\right)
       \bigl(D_\theta^{(\ell)}(x)-D_{\theta_0}^{(\ell)}(x)\bigr)P_\ell(x)\\
 &+\sum_{\ell=2}^{L}b^\top
       \left(\prod_{j=L}^{\ell+1}D_\theta^{(j)}(x)W_\theta^{(j)}\right)
       D_\theta^{(\ell)}(x)
       \bigl(W_\theta^{(\ell)}-W_{\theta_0}^{(\ell)}\bigr)
       D_{\theta_0}^{(\ell-1)}(x)P_{\ell-1}(x)\\
 &+b^\top\left(\prod_{j=L}^{2}D_\theta^{(j)}(x)W_\theta^{(j)}\right)
       D_\theta^{(1)}(x)
       \bigl(W_\theta^{(1)}-W_{\theta_0}^{(1)}\bigr)u.
 \end{aligned}
 \label{eq:input-derivative-telescoping}
\end{equation}
All products are ordered by decreasing \(j\), and an empty product
is the identity. In each summand, the factors to the left of the
changed factor have already been replaced, whereas those to its right
remain at initialization.
The argument at this step is similar to the proof of Lemma~\ref{lem:stability}
where delocalization property of $V_\ell$'s was used.

The first sum above has \(P_\ell(x)\)
on the right of each changed gate, as required for delocalization.
The first line isolates the last layer's activation derivatives, which will be controlled using
flatness of \(b\). The remaining sum and the last line account for
all weight changes.
The spectral norm bounds imply that the row vector to the left of each
difference $D_\theta^{(\ell)}(x)-D_{\theta_0}^{(\ell)}$
has bounded norm and that the weight matrix differences have
total absolute value at most
\(C\sum_{\ell=1}^L\hsnorm{W_\theta^{(\ell)}-W_{\theta_0}^{(\ell)}}
\le Cd\).
The auxiliary assertion in Corollary~\ref{cor:gates} gives, for each layer,
\[
 \sum_{j=1}^m\Prob_{G,S}\!\left\{
 \bigl(D_\theta^{(\ell)}(G+Su)\bigr)_{jj}
 \ne\bigl(D_{\theta_0}^{(\ell)}(G+Su)\bigr)_{jj}\right\}
 \le pm\le k.
\]
Lemma~\ref{lem:gate-energy}, applied to \(P_\ell\), therefore gives
\[
 \begin{aligned}
 &\int\norm{\bigl(D_\theta^{(\ell)}(x)
                    -D_{\theta_0}^{(\ell)}(x)\bigr)P_\ell(x)}\,d\nu(x)\\
 &\qquad\le\sqrt2
       \left(\int\sum_{j=1}^k|P_\ell(x)|_{(j)}^2\,d\nu(x)\right)^{1/2}
 \le C\Biggl(p^{1/4}+\sqrt{\frac{(K+1)\log n}{m}}\Biggr).
 \end{aligned}
\]
For the last gate, flatness of \(b\) gives
\(\E_{G,S}\norm{\bigl(D_\theta^{(L)}(G+Su)-D_{\theta_0}^{(L)}(G+Su)\bigr)b}
\le\sqrt p\), as in the proof of Lemma~\ref{lem:stability}.
Consequently,
\[
 \E_{G,S}\bigl|\partial_u f_\theta(G+Su)-\partial_u f_{\theta_0}(G+Su)\bigr|
 \le C\Biggl[d^{1/6}+\Bigl(\frac{(K+1)\log n}{m}\Bigr)^{1/8}\Biggr].
\]
The input Lipschitz bounds make both scores absolutely continuous on
each line \(G+su\). The fundamental theorem of calculus and Fubini give
\[
 \begin{aligned}
 &\left|\E_G\bigl[(f_\theta-f_{\theta_0})(G+au)
                         -(f_\theta-f_{\theta_0})(G-au)\bigr]\right|\\
 &\qquad\le2a\,\E_{G,S}
       |\partial_u f_\theta(G+Su)-\partial_u f_{\theta_0}(G+Su)|.
 \end{aligned}
\]
Combining this with \eqref{eq:initial-score} proves \eqref{eq:local-gap}.
\end{proof}

The last weight matrix can change the common score efficiently.
Write \(\mathbf1_m=(1,\ldots,1)^\top\in\R^m\).
The unit direction \(m^{-1/2}b\mathbf1_m^\top\) in the matrix space
has score derivative
\[
 \ip{\nabla_{W^{(L)}}f_\theta(x)}{m^{-1/2}b\mathbf1_m^\top}
 =\bigl(b^\top D_\theta^{(L)}(x)b\bigr)\;
                  m^{-1/2}\mathbf1_m^\top h_\theta^{(L-1)}(x),
\]
whenever the preactivations are nonzero. The first factor $b^\top D_\theta^{(L)}(x)b$ lies in
\([\varalpha,1]\); the next lemma shows that the second has mean
of order \(\sqrt m\). Together with the preceding bound on the
class-wise score difference, these facts show that excessive risk in
the initial neighborhood produces
a gradient of order \(\sqrt m\) in the $L$--th layer.

\begin{lemma}[A magnitude of the hidden representation in the $(L-1)$-st layer]
\label{lem:hidden-mean}
Assume \(a\le\sqrt m\). There are constants
\(0<c_{\ref{lem:hidden-mean}}\le1\) and
\(0<r_{\ref{lem:hidden-mean}}\le1/2\), depending only on
\(\varalpha,L,\Lambda,C_w\), such that
on the event of Lemma~\ref{lem:norms} and the event of the first
bound in \eqref{eq:activation-lower-tail} for \(\ell=L-1\),
with additional failure
\(C_{\ref{lem:hidden-mean}}e^{-c_{\ref{lem:hidden-mean}}m}\),
\begin{equation}
 \E_X\, \big(m^{-1/2}\mathbf1_m^\top h_{\theta_0}^{(L-1)}(X)\big)\ge2c_{\ref{lem:hidden-mean}}\sqrt m,
 \label{eq:hidden-mean-initial}
\end{equation}
and, moreover,
for all \(\theta\) with \(\norm{\theta-\theta_0}\le r_{\ref{lem:hidden-mean}}\),
\begin{equation}
 \E_X\, \big(m^{-1/2}\mathbf1_m^\top h_\theta^{(L-1)}(X)\big)\ge c_{\ref{lem:hidden-mean}}\sqrt m.
 \label{eq:hidden-mean}
\end{equation}
Finally, the mean absolute deviation of \(m^{-1/2}\mathbf1_m^\top h_\theta^{(L-1)}(X)\)
from its expectation is at most \(F(1+a)\),
where $F$ is defined by \eqref{eq:F}.
\end{lemma}
\begin{proof}
Condition on the first \(L-2\) matrices; for \(L=2\) there are none.
Put \(d_{\rm in}=n\) if \(L=2\), and \(d_{\rm in}=m\) otherwise.
By Lemma~\ref{lem:activation-lower-tail} with \(\ell=L-1\),
\[
 \E_X\norm{h_{\theta_0}^{(L-2)}(X)}
 \ge c\sqrt{d_{\rm in}(1+a^2/n)}\,(1-Ce^{-cm})
 \ge \tfrac c2\sqrt{d_{\rm in}}
\]
for sufficiently large \(m\). For smaller \(m\) the stated failure
bound is trivial after increasing \(C_{\ref{lem:hidden-mean}}\).
For the upper bound, \eqref{eq:feature-moments}
gives 
\begin{equation}\label{akjefnalskfjnslafkjsn}
\E_X\norm{h_{\theta_0}^{(L-2)}(X)}\le C\sqrt{d_{\rm in}},
\end{equation}
using \(a^2\le m\le C_w n\); when \(L=2\), use
\(\E_X\norm X^2\le\Lambda n+a^2\) instead.
For an independent row
\(v\sim N(0,I_{d_{\rm in}}/d_{\rm in})\), the Gaussian absolute
first moment gives
\[
 \begin{aligned}
 \E_v\E_X\sigma\bigl(v^\top h_{\theta_0}^{(L-2)}(X)\bigr)
 &=\frac{1-\varalpha}{\sqrt{2\pi d_{\rm in}}}
             \E_X\norm{h_{\theta_0}^{(L-2)}(X)}
 \ge c>0.
 \end{aligned}
\]
As a function of \(v\), the inner expectation on the
left hand side has Lipschitz constant
\(C\sqrt{d_{\rm in}}\) in view of \eqref{akjefnalskfjnslafkjsn}; Gaussian concentration with entry variance
\(1/d_{\rm in}\) makes its centered version subgaussian with
constant parameter. The independent sum of its
\(m\) row copies, divided by \(\sqrt m\), has mean at least
\(c\sqrt m\) and constant subgaussian parameter.
This proves \eqref{eq:hidden-mean-initial} with a 
sufficiently small \(c_{\ref{lem:hidden-mean}}\).

By \eqref{eq:feature-moments}, for a new parameter $\theta$ with
\(\norm{\theta-\theta_0}\le1/2\), this inner expectation changes by at most
\(C\sqrt m\,\norm{\theta-\theta_0}\).
Choose \(r_{\ref{lem:hidden-mean}}\le1/2\) so \(Cr_{\ref{lem:hidden-mean}}\le c_{\ref{lem:hidden-mean}}\),
implying \eqref{eq:hidden-mean}.

Finally, the function \(m^{-1/2}\mathbf1_m^\top h_\theta^{(L-1)}(x)\) has input Lipschitz
constant at most \(F/\sqrt\Lambda\). Thus its conditional first absolute
fluctuations are at most \(F\), and its
two class means differ by at most \(2aF/\sqrt\Lambda\le2aF\).
Each class mean therefore differs from the mixture mean by at most
\(aF\). The triangle inequality gives the asserted mean absolute
deviation \(F(1+a)\), uniformly on the ball \(\norm{\theta-\theta_0}\le r_{\ref{lem:hidden-mean}}\).
\end{proof}

The offset phase for the risk will be treated based on the estimates from this section
only when
\begin{equation}
 a\le\frac{\varalpha c_{\ref{lem:hidden-mean}}}{32F}\sqrt m.
 \label{eq:offset-regime}
\end{equation}
In what follows, we will use the term {\it the main regime} for the separation $a$
satisfying the above inequality.
In particular, in this regime \(a\le\sqrt m\), so Lemma~\ref{lem:initial-loss}
and \(m\le C_w n\) give the consequence
\[
 R(\theta_0)\le
 C_{\ref{lem:initial-loss}}\sqrt{(1+C_w)(K+1)\log n}.
\]
Define
\begin{equation}
 \delta_{n,m}=
 \frac{80C_{\ref{lem:initial-loss}}}{\varalpha c_{\ref{lem:hidden-mean}}}
 \sqrt{\frac{(1+C_w)(K+1)\log n}{m}}.
 \label{eq:delta}
\end{equation}
It is used as a parameter radius only in the main regime for $a$.
The width coefficient $C_w'$ chosen sufficiently large will ensure
\(n^{-1}\le\delta_{n,m}\le\min\{r_{\ref{prop:gradient}}/16,r_{\ref{lem:hidden-mean}}\}\).


The next statement is the main element of the current section.
It shows that, as long as the risk $R(\theta)$
is sufficiently large, the gradient $\nabla R(\theta)$
is of order at least $\sqrt{m}$.
This will imply that, in the setting where the risk at initialization is superconstant,
during a short period at the beginning of training
we are able to guarantee a fast decay to a ($a$--dependent) constant value.
Once that $a$--dependent constant risk level is achieved,
we shall guarantee successful learning and generalization
by utilizing a moderate gradient lower bound from Proposition~\ref{prop:gradient}.

\begin{lemma}[Offset gradient]\label{lem:offset-gradient}
Assume that
$
 n^{-1}\le\delta_{n,m}\le\min\{r_{\ref{lem:nondegeneracy}},r_{\ref{lem:hidden-mean}}\}.
$
On the events of Lemmas~\ref{lem:initial-score},
\ref{lem:local-gap} (with \(d=\delta_{n,m}\)),
\ref{lem:hidden-mean}, and~\ref{lem:nondegeneracy},
and in the regime \eqref{eq:offset-regime},
for all sufficiently large \(n\),
\begin{equation}
 \begin{gathered}
 \norm{\theta-\theta_0}\le\delta_{n,m},\quad
 R(\theta)>\frac{40F}{\sqrt\varalpha}-1+a\gamma_{n,m}
 \quad\Longrightarrow\quad
 \norm{\nabla R(\theta)}\ge
 \frac{\varalpha c_{\ref{lem:hidden-mean}}}{8}\sqrt m,
 \end{gathered}
 \label{eq:offset-gradient}
\end{equation}
where we define
\begin{equation}
 \gamma_{n,m}=C_{\ref{lem:local-gap}}\Biggl[\sqrt{\frac{(K+1)\log n}{n}}
                  +\delta_{n,m}^{1/6}+\Bigl(\frac{(K+1)\log n}{m}\Bigr)^{1/8}\Biggr].
 \label{eq:local-gap-bound}
\end{equation}
Here \(F\) is from \eqref{eq:F} and \(\delta_{n,m}\) from \eqref{eq:delta}.
\end{lemma}
\begin{proof}
Fix an initialization in the stated events and an admissible
\(\theta\) satisfying the risk condition. 
We will ensure that \(\gamma_{n,m}\) is very small, by increasing $C_w'$.
We first show that the large risk forces both class means to be
large and have the same sign. The class with the label opposite to the mean sign then
dominates the logistic gradient.

Write
\[
 \mu_y=\E_G f_\theta(G+ya u)\quad(y\in\{-1,1\}),\qquad
 \mu=\E_X f_\theta(X)=\tfrac12(\mu_1+\mu_{-1}).
\]
Lemma~\ref{lem:local-gap} applied with $d:=\delta_{n,m}$ gives
\(\lvert\mu_y-\mu\rvert\le a\gamma_{n,m}/2\).
By Lemma~\ref{lem:basic} and the Gaussian Poincare inequality,
\[
 \Var_G\bigl(f_\theta(G+ya u)\bigr)\le F^2,
 \qquad
 \E_G\lvert f_\theta(G+ya u)-\mu_y\rvert\le F.
\]
Using \(\mathcal L(t)\le\log2+|t|\), we therefore obtain
\[
 \begin{aligned}
 R(\theta)&\le\log2+\E_X|f_\theta(X)|\\
 &\le\log2+\tfrac12\sum_{y\in\{-1,1\}}
       \bigl(|\mu_y|+\E_G|f_\theta(G+ya u)-\mu_y|\bigr)\\
 &\le\log2+|\mu|+a\gamma_{n,m}/2+F.
 \end{aligned}
\]
The risk condition in the lemma and the last bound thus imply
\[
 |\mu|>32F/\sqrt\varalpha+a\gamma_{n,m}/2,
 \qquad \operatorname{sgn}(\mu)\mu_y>32F/\sqrt\varalpha
       \quad(y\in\{-1,1\}).
\]
Thus, the score mean $\mu$ must be large under our assumptions.

Put \(H_0=32F/\sqrt\varalpha\).
Suppose first that \(\mu>0\). Chebyshev's inequality
and the above bound for $\Var_G\bigl(f_\theta(G+ya u)\bigr)$ give
\[
 \Prob_{X,Y}\{f_\theta(X)<H_0/2\mid Y=y\}
 \le\frac{F^2}{(\mu_y-H_0/2)^2}
 \le\frac{4F^2}{H_0^2},\qquad y\in\{-1,1\}.
\]
At every input with \(f_\theta(x)\ge H_0/2\),
\[
 \rho_\theta(x,1)=1-\rho_\theta(x,-1)
       =\frac1{1+e^{f_\theta(x)}}\le e^{-H_0/2}.
\]
On the remaining inputs both quantities $\rho_\theta(x,1)$ and $1-\rho_\theta(x,-1)$ 
are at most one. Since
\(H_0\ge2\log(32/\varalpha)\), it follows that
\[
 \begin{aligned}
 \E_{X,Y}[\rho_\theta(X,Y)\mid Y=1]
     &\le4F^2/H_0^2+e^{-H_0/2}\le\varalpha/8,\\
 \E_{X,Y}[1-\rho_\theta(X,Y)\mid Y=-1]
     &\le4F^2/H_0^2+e^{-H_0/2}\le\varalpha/8.
 \end{aligned}
\]
The positive class therefore has small average logistic weight,
whereas the negative class has average weight close to one.
The slope bounds and \(\norm b=1\) give
\(\varalpha\le b^\top D_\theta^{(L)}(x)b\le1\). Consequently,
\[
 \begin{aligned}
 &\E_{X,Y}[Y\rho_\theta(X,Y)\,b^\top D_\theta^{(L)}(X)b]\\
 &\quad=\tfrac12\E_{X,Y}[\rho_\theta(X,Y)\,b^\top D_\theta^{(L)}(X)b\,\mid Y=1]
       -\tfrac12\E_{X,Y}[\rho_\theta(X,Y)\,b^\top D_\theta^{(L)}(X)b\,\mid Y=-1]\\
 &\quad\le\tfrac12\bigl[\varalpha/8-\varalpha(1-\varalpha/8)\bigr]
       \le-\varalpha/4.
 \end{aligned}
\]
If \(\mu<0\), apply Chebyshev's inequality to the event
\(f_\theta(X)>-H_0/2\) in each class. The same computation gives
\[
 \E_{X,Y}[Y\rho_\theta(X,Y)\,b^\top D_\theta^{(L)}(X)b]
 \ge\tfrac12\bigl[\varalpha(1-\varalpha/8)-\varalpha/8\bigr]
 \ge\varalpha/4.
\]
In either case this signed coefficient has magnitude at least
\(\varalpha/4\) and sign opposite to \(\mu\).

To turn this imbalance into a large gradient, note that
Lemma~\ref{lem:risk-gradient} yields
\[
 \ip{-\nabla_{W^{(L)}}R(\theta)}{m^{-1/2}b\mathbf1_m^\top}
 =\E_{X,Y}[Y\rho_\theta(X,Y)\,(b^\top D_\theta^{(L)}(X)b)\,\,
 (m^{-1/2}\mathbf1_m^\top h_\theta^{(L-1)}(X))].
\]
By Lemma~\ref{lem:hidden-mean},
\begin{align*}
 &\E_X (m^{-1/2}\mathbf1_m^\top h_\theta^{(L-1)}(X))\ge c_{\ref{lem:hidden-mean}}\sqrt m,\\
 &\E_X|m^{-1/2}\mathbf1_m^\top h_\theta^{(L-1)}(X)-\E_X (m^{-1/2}\mathbf1_m^\top h_\theta^{(L-1)}(X))|
 \le F(1+a).
\end{align*}
Combining all of the above,
\[
 \begin{aligned}
 \norm{\nabla R(\theta)}
 \ge\hsnorm{\nabla_{W^{(L)}}R(\theta)}
 \ge\left|\ip{-\nabla_{W^{(L)}}R(\theta)}{m^{-1/2}b\mathbf1_m^\top}\right|
 \ge\varalpha c_{\ref{lem:hidden-mean}}\sqrt m/4-F(1+a).
 \end{aligned}
\]
By \eqref{eq:offset-regime}, \(Fa\le\varalpha c_{\ref{lem:hidden-mean}}\sqrt m/32\).
For sufficiently large \(m\), also \(F\le\varalpha c_{\ref{lem:hidden-mean}}\sqrt m/32\).
Thus the fluctuation term is at most
\(\varalpha c_{\ref{lem:hidden-mean}}\sqrt m/8\), proving the
claimed lower bound.
\end{proof}

\section{Completion of the main result}
\label{sec:stochastic}
\label{sec:stopping}

We use a standard martingale concentration bound from
\cite[Lemma~6.1(b)]{Lan}.

\begin{lemma}[Subgaussian concentration for vector martingales]
\label{lem:martingale}
Consider a vector-valued martingale with martingale differences
\(D_1,\ldots,D_N\),
with respect to a filtration \((\mathcal F_j)\). Suppose that
deterministic numbers \(v_j\ge0\) satisfy
\[
 \E\bigl[e^{\norm{D_j}^2/v_j}\mid\mathcal F_{j-1}\bigr]\le2,\qquad 1\leq j\leq N,
\]
with \(D_j=0\) when \(v_j=0\), and put \(V=\sum_{j=1}^Nv_j\).
There is an absolute constant \(C\)
such that, for \(x\ge1\),
\begin{equation}
 \Prob\left\{\max_{k\le N}\left\|\sum_{j=1}^kD_j\right\|_2
              >C\sqrt{Vx}\right\}\le2e^{-x}.
 \label{eq:vector-martingale}
\end{equation}
\end{lemma}
The cited result bounds the sum at a fixed time. To obtain
\eqref{eq:vector-martingale}, stop the increments immediately after
the first crossing of \(C\sqrt{Vx}\), and apply that result at time
\(N\). The stopped increments remain martingale differences with
the same deterministic bounds \(v_j\).

\begin{remark}[Averaging a batch]
\label{rem:batch-bounds}
Let \(Z_1,\ldots,Z_B\) be independent centered random
vectors in a Euclidean space. Assume that a common deterministic number \(v>0\)
satisfies
\[
 \E e^{\norm{Z_i}^2/v}\le2\qquad(1\le i\le B).
\]
Then, for \(\xi=B^{-1}\sum_{i=1}^BZ_i\), there are
absolute constants \(c,C>0\) such that, for every deterministic
vector \(q\) and \(\beta\in\R\),
\begin{equation}
 \E e^{\beta\ip q\xi}\le e^{C\beta^2v\norm q^2/B},
 \qquad
 \E e^{cB\norm\xi^2/v}\le C.
 \label{eq:batch-bounds}
\end{equation}
Indeed, \(|\ip q{Z_i}|\le\norm q\norm{Z_i}\) and the above give
\(\E e^{\beta\ip q{Z_i}}\le e^{C\beta^2v\norm q^2}\)
\cite[Chapter~2]{Vershynin}. Multiplying these bounds yields the first inequality.
For the second inequality, it is sufficient apply Lemma~\ref{lem:martingale} to \(D_i=Z_i/B\),
with \(v_i=v/B^2\), to obtain
\[
 \Prob\{B\norm\xi^2/v>Ct\}\le2e^{-t}\qquad(t\ge1).
\]
Integration of this tail gives the desired inequality for sufficiently small \(c>0\).
\end{remark}

\medskip

Recall that \(\theta_k\) is the parameter vector after \(k\) SGD updates
from initialization \(\theta_0\). As in \eqref{eq:sgd},
\[
 \theta_{k+1}=\theta_k-\eta\widehat g_k,\qquad
 \widehat g_k=\frac1B\sum_{i=1}^B
 \left.\nabla_\theta\mathcal L(Y_{k,i}f_\theta(X_{k,i}))
 \right|_{\theta=\theta_k},
\]
where each batch consists of \(B\) independent observations from the
mixture, independent of all previous batches and the initialization.
The vector \(\theta_k\) contains the hidden weights and, when trained,
the hidden biases; the output vector remains fixed.

For the target error \(0<\varepsilon<1\), define
\begin{equation}
 s_*=\tfrac12\log\!\left(1+e^{-F\sqrt{2\log(2/\varepsilon)}}\right),
 \label{eq:risk-target}
\end{equation}
where \(F\) is defined in \eqref{eq:F}. In particular, \(0<s_*<1/2\).

\begin{lemma}[Auxiliary bounds for the risk gradient]
\label{lem:energy}
Fix \(H\ge1\), \(K>0\), \(1\le B\le n\).
Assume $m$, $n$ satisfy assumptions of the main theorem,
and let \(a>0\).
Fix an initialization in the good events of Lemmas~\ref{lem:norms}
and~\ref{lem:nondegeneracy}.
There is \(c_*>0\), depending only on
\(\varalpha,L,\Lambda,C_w\), such that, whenever
\begin{equation}
 0<\eta\le
 \frac{c_*\min\{s_*^2,s_* /(1+H)\}}
 {(m+a^2)(1+(n+a^2)/B)},
 \label{eq:small-constant}
\end{equation}
the following holds for every deterministic integer \(T\ge0\) with
\(T\eta\le H\). Define
\[
 \tau=\inf\{k\ge0:\norm{\theta_k-\theta_0}>r_{\ref{prop:gradient}}\},
 \qquad\inf\varnothing=\infty.
\]
With conditional probability at least
\(1-C_{\ref{lem:energy}}n^{-(K+20)}\) over the training samples,
the following conclusions hold simultaneously.
\begin{enumerate}[label=(\roman*)]
\item For all integers
\(0\le s\le t\le T\wedge\tau\), the accumulated error in parameter space satisfies
\begin{equation}
 \left\|\theta_t-\theta_s+
       \eta\sum_{k=s}^{t-1}\nabla R(\theta_k)\right\|_2
       \le d_{n,m,a},
 \label{eq:noise-displacement}
\end{equation}
where
\begin{equation}
 d_{n,m,a}=C_{\ref{lem:energy}}
 \sqrt{\frac{Hc_*\min\{s_*^2,s_* /(1+H)\}(K+1)\log n}{m+a^2}}.
 \label{eq:noise-size}
\end{equation}
\item For all integers
\(0\le s\le t\le T\wedge\tau\),
the risk difference controls the accumulated squared population gradients:
\begin{equation}
 \frac34\eta\sum_{k=s}^{t-1}\norm{\nabla R(\theta_k)}^2
 \le R(\theta_s)-R(\theta_t)+s_*/400.
 \label{eq:energy}
\end{equation}
\end{enumerate}
The constant \(C_{\ref{lem:energy}}\) depends only on
\(\varalpha,L,\Lambda,C_w\). The bound
\(n\ge\lceil C_0\log(2/\varepsilon)\rceil\) from Theorem~\ref{thm:main}
suffices uniformly in \(H,a,m,B,\eta\).
\end{lemma}

\begin{remark}
\label{rem:energy-displacement}
The inequality
$
 (m+a^2)\min\{1,m(1+a^2/n)/a^2\}\ge m
$
and \eqref{eq:width}, together with
\(H\min\{s_*^2,s_* /(1+H)\}\le s_*\), give
\[
 \begin{aligned}
 \frac{d_{n,m,a}}
 {r_{\ref{prop:gradient}}\min\{1,\sqrt{m(1+a^2/n)}/a\}}
 &\le \frac{C_{\ref{lem:energy}}}{r_{\ref{prop:gradient}}}\sqrt{\frac{c_*s_*(K+1)\log n}{m}}
 \le \frac{C_{\ref{lem:energy}}}{r_{\ref{prop:gradient}}}\sqrt{\frac{c_*s_*}{C_w'}},\\
 \frac{d_{n,m,a}}{\sqrt{(K+1)\log n/m}}
 &\le C_{\ref{lem:energy}}\sqrt{c_*s_*}.
 \end{aligned}
\]
Since \(s_*<1/2\),
we can take \(c_*\) sufficiently small, with \(C_w'\ge1\), so that
\[
 d_{n,m,a}\le\tfrac18r_{\ref{prop:gradient}}
                     \min\{1,\sqrt{m(1+a^2/n)}/a\}.
\]
The second comparison and the definition \eqref{eq:delta} also give
\(d_{n,m,a}\le\delta_{n,m}/20\) in the main regime
\eqref{eq:offset-regime}, with the same choice of \(c_*\).
\end{remark}
\begin{proof}[Proof of Lemma~\ref{lem:energy}]
Fix the initialization as in the statement; all probability bounds in
this proof are conditional on this initialization. Let
\[
 \mathcal F_k=\sigma\bigl(\theta_0,(X_{j,i},Y_{j,i}):
                    0\le j<k,\ 1\le i\le B\bigr).
\]
Thus \(\theta_k\) and \(\{k<\tau\}\) are \(\mathcal F_k\)-measurable,
and batch \(k\) is independent of \(\mathcal F_k\). Define the {\it stopped}
population gradients and sample errors by
\[
 \begin{aligned}
 g_k&=\begin{cases}\nabla R(\theta_k),&k<\tau,\\0,&k\ge\tau;\end{cases}\qquad
 \xi_{k,i}&=\begin{cases}
 \left.\nabla_\theta\mathcal L(Y_{k,i}f_\theta(X_{k,i}))
                  \right|_{\theta=\theta_k}-g_k,&k<\tau,\\
 0,&k\ge\tau;
 \end{cases}
 \qquad \xi_k=\frac1B\sum_{i=1}^B\xi_{k,i}.
 \end{aligned}
\]
For \(k<\tau\), we have
\(\norm{\theta_k-\theta_0}\le r_{\ref{prop:gradient}}
\le r_{\ref{lem:nondegeneracy}}\). The identity for \(\nabla R\)
in Lemma~\ref{lem:risk-gradient} and independence of the fresh batch give
that, conditionally on \(\mathcal F_k\), the vectors \(\xi_{k,1},\ldots,\xi_{k,B}\)
are independent of mean zeros.
Setting both \(g_k\) and \(\xi_k\) to zero for \(k\ge\tau\)
is only a convention for the sums below; it preserves the update
with index \(\tau-1\), which produces the first ``neighborhood exit'' iterate.

We first establish the conditional bounds needed for concentration.
The pointwise inequality in \eqref{eq:gradient-moments} of
Lemma~\ref{lem:loss-gradient}, applied to
\(X=aYu+\Sigma^{1/2}Z\), with \(Z\sim N(0,I_n)\) independent of
\(Y\), gives
\[
 \norm{\nabla_\theta\mathcal L(Yf_\theta(X))}^2
 \le C(1+a^2+\norm Z^2).
\]
The identity \(\E_Z e^{t\norm Z^2}=(1-2t)^{-n/2}\), \(t<1/2\), implies
\[
 \begin{aligned}
 \E_{X,Y}\exp\!\left\{
 \frac{\norm{\nabla_\theta\mathcal L(Yf_\theta(X))}^2}{C(n+a^2)}
 \right\}
 < 2
 \end{aligned}
\]
for a sufficiently large constant $C$.
Since the last bound is uniform over $\theta$,
conditioning on
\(\mathcal F_k\) gives
\[
 \E\!\left[e^{\norm{\xi_{k,i}+g_k}^2/[C(n+a^2)]}
                 \mid\mathcal F_k\right]\le2,
 \qquad \norm{g_k}^2\le C(n+a^2)\log2.
\]
The second inequality follows from Jensen's inequality and
\(\E[\xi_{k,i}+g_k\mid\mathcal F_k]=g_k\).
Centering preserves the exponential bound after changing its constant:
\[
 \begin{aligned}
 \E\!\left[e^{\norm{\xi_{k,i}}^2/[4C(n+a^2)]}
                 \mid\mathcal F_k\right]
 \le2.
 \end{aligned}
\]
Here we used \(\norm{v-w}^2\le2\norm v^2+2\norm w^2\)
and the conditional Cauchy--Schwarz inequality. These bounds also
hold when \(k\ge\tau\), since the stopped vectors then vanish.

Apply Remark~\ref{rem:batch-bounds} under the conditional law given
\(\mathcal F_k\), substituting \(\xi_{k,i}\) for its \(Z_i\) and
\(C(n+a^2)\) for its \(v\). For every \(\mathcal F_k\)-measurable
vector \(q\) and every real \(\beta\), this yields
\begin{equation}
 \begin{aligned}
 \E\!\left[e^{\beta\ip q{\xi_k}}\mid\mathcal F_k\right]
 \le\exp\!\left\{\frac{C\beta^2(n+a^2)\norm q^2}{B}\right\},
 \quad
 \E\!\left[e^{B\norm{\xi_k}^2/[C'(n+a^2)]}\mid\mathcal F_k\right]
 \le2.
 \end{aligned}
 \label{eq:conditional-batch-bounds}
\end{equation}

Put \(x=(K+30)\log n\ge1\). The increments \(\eta\xi_k\) are
\(\mathcal F_{k+1}\)-measurable and have conditional mean zero given
\(\mathcal F_k\). The second inequality in
\eqref{eq:conditional-batch-bounds} verifies the hypothesis of
Lemma~\ref{lem:martingale} with the deterministic bounds
\(C'\eta^2(n+a^2)/B\). Their sum is at most
$\frac{CH\eta(n+a^2)}B$,
because \(T\eta\le H\). Define the first exceptional event by
\[
 \mathcal E_1=\left\{
 2\max_{0\le t\le T}\left\|\eta\sum_{k<t}\xi_k\right\|_2>d_{n,m,a}
 \right\}.
\]
By \eqref{eq:small-constant} and \eqref{eq:noise-size},
\[
 \sqrt{H\eta(n+a^2)x/B}
 \le\frac{\sqrt{30}}{C_{\ref{lem:energy}}}\,d_{n,m,a}.
\]
Thus we may fix \(C_{\ref{lem:energy}}\) in \eqref{eq:noise-size}
large enough, independently of \(c_*\), so that
Lemma~\ref{lem:martingale} gives
\(\Prob(\mathcal E_1\mid\mathcal F_0)\le2e^{-x}\).
On \(\mathcal E_1^c\),
\[
 \begin{aligned}
 \sup_{0\le s\le t\le T}
 \left\|\eta\sum_{k=s}^{t-1}\xi_k\right\|_2
 \le2\max_{0\le t\le T}\left\|\eta\sum_{k<t}\xi_k\right\|_2
 \le d_{n,m,a}.
 \end{aligned}
\]
For \(0\le s\le t\le T\wedge\tau\), summing the actual updates gives
\[
 \theta_t-\theta_s+\eta\sum_{k=s}^{t-1}g_k
       =-\eta\sum_{k=s}^{t-1}\xi_k.
\]
All gradients in this identity are evaluated before the neighborhood exit determined by $\tau$, so
\(g_k=\nabla R(\theta_k)\); this proves \eqref{eq:noise-displacement}, i.e gives (i).

\medskip

Next, we turn to proving (ii).
On \(\mathcal E_1^c\), for \(k<T\wedge\tau\),
\eqref{eq:population-gradient-bound} in Lemma~\ref{lem:risk-gradient}
and the one step case of \eqref{eq:noise-displacement} give
\[
 \norm{\theta_{k+1}-\theta_k}
 \le C\eta\sqrt{m+a^2}+d_{n,m,a}
 \le \frac{Cc_*s_*^2}{\sqrt m}+\frac{r_{\ref{prop:gradient}}}{8}
 \le r_{\ref{prop:gradient}}.
\]
Indeed, use \eqref{eq:small-constant} for the first term and
Remark~\ref{rem:energy-displacement} for the comparison with the
exit radius, taking \(c_*\) sufficiently small. The triangle
inequality and the definition of \(\tau\) now give
\begin{equation}
 \norm{\theta_{k+1}-\theta_0}
 \le2r_{\ref{prop:gradient}}
 \le r_{\ref{lem:nondegeneracy}}.
 \label{eq:exit-iterate-bound}
\end{equation}
The last inequality uses the choice
\(2r_{\ref{prop:gradient}}\le r_{\ref{lem:nondegeneracy}}\)
in Proposition~\ref{prop:gradient}. This verifies both endpoint hypotheses
of Proposition~\ref{prop:taylor} for every update with \(k<T\wedge\tau\),
including \(k=\tau-1\) when \(\tau\le T\).

Next, iteration of the second conditional bound in
\eqref{eq:conditional-batch-bounds} gives
\[
 \E\!\left[\exp\!\left\{
       \frac{B}{C'(n+a^2)}\sum_{k<T}\norm{\xi_k}^2\right\}
                   \middle|\mathcal F_0\right]\le2^T.
\]
Define
\[
 \mathcal E_2=\left\{\sum_{k<T}\norm{\xi_k}^2>
       \frac{C'(n+a^2)}B(T\log2+x)\right\}.
\]
Markov's inequality gives
\(\Prob(\mathcal E_2\mid\mathcal F_0)\le e^{-x}\).
On \(\mathcal E_2^c\), the learning rate bound
\eqref{eq:small-constant} and \(T\eta\le H\) yield
\begin{equation}
 \begin{aligned}
 &2C_{\ref{prop:taylor}}(m+a^2)\eta^2
                           \sum_{k<T}\norm{\xi_k}^2\\
 &\quad\le C(m+a^2)\eta^2\frac{n+a^2}{B}(T+x)
 \le Cc_*\min\{s_*^2,s_* /(1+H)\}\eta(T+x)\\
 &\quad\le Cc_*s_*+
       \frac{Cc_*^2s_*^4x}{m+a^2}
       \le s_*/1600.
 \end{aligned}
 \label{eq:square-noise}
\end{equation}
Here we used \(s_* /(1+H)\) for the term with \(T\) and \(s_*^2\)
for the term with \(x\). Since \(x/(m+a^2)\le30/C_w'\) by
\eqref{eq:width} and \(s_*<1/2\), it suffices to take \(c_*\) small enough.
On \((\mathcal E_1\cup\mathcal E_2)^c\), the endpoint bound
\eqref{eq:exit-iterate-bound} allows us to apply Proposition~\ref{prop:taylor}
for every \(k<T\wedge\tau\), giving
\[
 \begin{aligned}
 R(\theta_{k+1})
 \le{}R(\theta_k)-\eta\norm{g_k}^2-\eta\ip{g_k}{\xi_k}
 +2C_{\ref{prop:taylor}}(m+a^2)\eta^2
                          (\norm{g_k}^2+\norm{\xi_k}^2),
 \end{aligned}
\]
where we used that $\langle\nabla R(\theta_k),\theta_{k+1}-\theta_k\rangle
=-\eta\|g_k\|_2^2-\eta\langle g_k,\xi_k\rangle$. 
We assume that \(c_*\) is small so that
\(2C_{\ref{prop:taylor}}(m+a^2)\eta
\le2C_{\ref{prop:taylor}}c_*s_*^2\le1/8\).
Summing the preceding inequality and using \eqref{eq:square-noise}
then yields, on \((\mathcal E_1\cup\mathcal E_2)^c\),
simultaneously for \(0\le s\le t\le T\wedge\tau\),
\begin{equation}
 \begin{split}
 \frac78\eta\sum_{k=s}^{t-1}\norm{g_k}^2
 &\le R(\theta_s)-R(\theta_t)-(M_t-M_s)+s_*/1600,\\
 M_t&=\eta\sum_{k<t}\ip{g_k}{\xi_k}\qquad(0\le t\le T).
 \end{split}
 \label{eq:energy-preliminary}
\end{equation}
Recall that both \(g_k\) and \(\xi_k\) vanish for \(k\ge\tau\);
in particular \(M_t=M_{t\wedge\tau}\).

To pass from \eqref{eq:energy-preliminary} to \eqref{eq:energy},
it suffices to bound \(-(M_t-M_s)\) from above. Let \(\mathcal E_3\)
be the event that
\begin{equation}
 -(M_t-M_s)\le\frac{\eta}{8}\sum_{k=s}^{t-1}\norm{g_k}^2
                    +s_*/1600
 \label{eq:scalar-martingale-bound}
\end{equation}
fails for some \(0\le s<t\le T\).

Set \(\beta=B/(8C\eta(n+a^2))\), with \(C\) from
\eqref{eq:conditional-batch-bounds}. Since \(g_k\) is
\(\mathcal F_k\)-measurable, the first inequality there, applied with
\(q=g_k\) and \(-\beta\eta\) in place of \(\beta\), gives
\[
 \E\!\left[\exp\!\left\{-\beta\eta\ip{g_k}{\xi_k}
              -\frac{\beta\eta}{8}\norm{g_k}^2\right\}
              \,\middle|\,\mathcal F_k\right]\le1.
\]
For fixed \(s<t\), iterating conditional expectations gives
\[
 \E\!\left[\exp\!\left\{-\beta(M_t-M_s)
           -\frac{\beta\eta}{8}\sum_{k=s}^{t-1}\norm{g_k}^2\right\}
           \,\middle|\,\mathcal F_0\right]\le1.
\]
Markov's inequality and a union bound over all pairs of endpoints give
\[
 \Prob(\mathcal E_3\mid\mathcal F_0)
 \le T^2 e^{-\beta s_*/1600}
 \le (H/\eta)^2 e^{-\beta s_*/1600}.
\]
For uniformity over all the allowed learning rates, put
\(y=\beta s_*/1600\). The definition of \(\beta\) and
\eqref{eq:small-constant} give
\[
 y\ge\frac{c}{c_*}(m+a^2)\max\{1+H,s_*^{-1}\}.
\]
Also,
\[
 \frac H\eta=8C\cdot1600\,\frac{n+a^2}{B}\frac{H}{s_*}y
 \le C' n y^3,
\]
since \(n+a^2\le n(m+a^2)\) and both \((m+a^2)H\) and
\(s_*^{-1}\) are bounded by a constant times \(y\).
As \(m\ge C_w'x/30\), we may take \(c_*\) small enough that
\(y\ge8x\). Since \(x=(K+30)\log n\), for sufficiently large \(n\)
we have \(Cy^6\le e^{y/2}\) for all \(y\ge8x\), uniformly in
\(H,\varepsilon\). Hence
\[
 \Prob(\mathcal E_3\mid\mathcal F_0)
 \le Cn^2y^6e^{-y}\le n^2e^{-y/2}\le e^{-x}.
\]

Outside the three exceptional events, substitution of
\eqref{eq:scalar-martingale-bound} into \eqref{eq:energy-preliminary}
gives \eqref{eq:energy}. Finally,
\[
 \Prob(\mathcal E_1\cup\mathcal E_2\cup\mathcal E_3\mid\mathcal F_0)
 \le2e^{-x}+e^{-x}+e^{-x}
 =4n^{-(K+30)}\le C_{\ref{lem:energy}}n^{-(K+20)}.
\]
\end{proof}

\begin{lemma}[Converting risk to classification]\label{lem:classification}
On the event of Lemma~\ref{lem:norms}, for
\(\norm{\theta-\theta_0}\le1/2\), if \(R(\theta)\le s_*\), with \(s_*\) from \eqref{eq:risk-target}, then
\(\Prob_{X,Y}\{\operatorname{sgn}(f_\theta(X))\ne Y\}\le\varepsilon/2\).
\end{lemma}
\begin{proof}
Fix an initialization in the stated event and an admissible
\(\theta\). Recall \eqref{eq:data}. For \(y\in\{-1,1\}\), let
\(\mu_y=\E_G f_\theta(ya u+G)\), the conditional mean score.
Jensen's inequality gives
\[
 \begin{aligned}
 \mathcal L(y\mu_y)
 \le\E_G\mathcal L\bigl(yf_\theta(ya u+G)\bigr)
 \le2R(\theta)\le2s_*
 =\mathcal L\!\left(F\sqrt{2\log(2/\varepsilon)}\right),
 \end{aligned}
\]
Since \(\mathcal L\) is strictly decreasing,
comparison of the first and last terms gives the lower bound on the mean:
\(y\mu_y\ge F\sqrt{2\log(2/\varepsilon)}>0\).

It remains to bound deviations from this mean. The assumption
\(\norm{\theta-\theta_0}\le1/2\) allows us to apply
Lemma~\ref{lem:basic}: the function
\(x\mapsto yf_\theta(ya u+\Sigma^{1/2}x)\) is \(F\)-Lipschitz.
For \(g\sim N(0,I_n)\), subgaussian concentration
corresponding to \eqref{eq:gaussian-concentration}, with deviation
\(y\mu_y\), therefore gives
\[
 \begin{aligned}
 \Prob_G\{yf_\theta(ya u+G)\le0\}
 =\Prob_G\{yf_\theta(ya u+G)-y\mu_y\le-y\mu_y\}
 \le e^{-\mu_y^2/(2F^2)}\le\varepsilon/2.
 \end{aligned}
\]
Averaging these two class bounds proves the assertion.
\end{proof}

\medskip

For the remainder of the proof, abbreviate the coefficient in
\eqref{eq:gradient-R} by
\begin{equation}
 \lambda=\frac{\kappa_{\ref{lem:initial-witness}}}
 {2\cdot4^{L-1}(6+2F e^{2F^2})}.
 \label{eq:gradient-coefficient}
\end{equation}
Thus \(\norm{\nabla R(\theta)}\ge\lambda a\min\{R(\theta),1\}\)
in the neighborhood of Proposition~\ref{prop:gradient}.

The risk level to be reached during the offset phase, or supplied by
initialization when that phase is absent, is
\begin{equation}
 U_a=\begin{cases}
 40F/\sqrt\varalpha+a\gamma_{n,m},
       &\text{if \eqref{eq:offset-regime} holds},\\
 C_{\ref{lem:initial-loss}}\sqrt{(K+1)\log n}\sqrt{1+a^2/n},
       &\text{otherwise}.
 \end{cases}
 \label{eq:risk-levels}
\end{equation}
Here \(\gamma_{n,m}\) is defined in \eqref{eq:local-gap-bound}.

With \(\lambda\) from \eqref{eq:gradient-coefficient}, define the
offset time bound \(\tau_0\) and an auxiliary iteration count \(T_a\) by
\begin{equation}
 \begin{split}
 \tau_0&=\begin{cases}
 \dfrac{256C_{\ref{lem:initial-loss}}\sqrt{(1+C_w)(K+1)\log n}}
       {\varalpha^2c_{\ref{lem:hidden-mean}}^2m},
       &\text{if \eqref{eq:offset-regime} holds},\\[6pt]
 0,&\text{otherwise},
 \end{cases}\\
 T_a&=\left\lceil\frac1\eta\left(
       \tau_0+\frac{32(U_a+s_*^{-1})}{\lambda^2a^2}
       \right)\right\rceil .
 \label{eq:stages}
 \end{split}
\end{equation}
We use \(T_a\) only to bound the time needed to reach risk below
\(s_*/2\). The algorithm runs \eqref{eq:updates} for the prescribed
number \(T\) of iterations in \eqref{eq:complexity}.

Choose \(C=\sqrt{2}F\) in Theorem~\ref{thm:main}, with \(F\) from
\eqref{eq:F}. Since \(x/2\le\log(1+x)\le x\) for \(0\le x\le1\),
\eqref{eq:risk-target} gives
$
 \tfrac14 e^{-C\sqrt{\log(2/\varepsilon)}}\le s_*
 \le\tfrac12 e^{-C\sqrt{\log(2/\varepsilon)}}.
$
For Lemma~\ref{lem:energy} and \eqref{eq:learning-rate}, take
\begin{equation}
 H=\frac1{s_*},\qquad c_\eta=\min\{1,c_*/32\},
 \label{eq:actual-eta}
\end{equation}
where \(c_*\) is from Lemma~\ref{lem:energy}. Then
\[
 c_\eta e^{-2C\sqrt{\log(2/\varepsilon)}}\le16c_\eta s_*^2
 \le c_*s_*^2/2\le c_*\min\{s_*^2,s_* /(1+H)\}.
\]
Thus \eqref{eq:learning-rate} implies \eqref{eq:small-constant} since
\(a\le a_{ub}\). For the horizon in \eqref{eq:complexity}, we take
\begin{equation}
 c_T=\frac{r_{\ref{prop:gradient}}^2}{2},\qquad\mbox{so that}\;\;
 \left\lfloor\frac{r_{\ref{prop:gradient}}^2}{8\eta s_*}\right\rfloor
 \le T\le
 \left\lfloor\frac{r_{\ref{prop:gradient}}^2}{4\eta s_*}\right\rfloor.
 \label{eq:Gamma}
\end{equation}
The two bounds follow from the preceding estimates on \(s_*\).
In particular, \(T\eta\le H\).

\begin{lemma}[Auxiliary bounds on hyperparameters and training time]
\label{lem:parameter-bounds}
Assume \eqref{eq:width} and \eqref{eq:separation-assumption}.
Fix \(1\le B\le n\) and a learning rate \(\eta\) satisfying
\eqref{eq:learning-rate}. Take \(T_a,H,T\) as in
\eqref{eq:stages}, \eqref{eq:actual-eta}, and \eqref{eq:complexity},
with the constants chosen above.
For sufficiently large \(\widehat C,C_w'\) depending only on
\(\varalpha,L,\Lambda,C_w\), we have
\(a\ge a_{\ref{prop:gradient}}\), \(U_a\ge1\), \(1\le T_a\le T\), and
\begin{equation}
 \frac{2U_a+3\lceil\log_2(2/s_*)\rceil}{\lambda a}
       +\sqrt{T_a\eta s_*}+d_{n,m,a}
 \le\frac{r_{\ref{prop:gradient}}}{2}
             \min\{1,\sqrt{m(1+a^2/n)}/a\}.
 \label{eq:parameter-distance-budget}
\end{equation}
In the regime \eqref{eq:offset-regime}, we also have
\begin{equation}
 n^{-1}\le\delta_{n,m}\le
 \min\{r_{\ref{prop:gradient}}/16,r_{\ref{lem:hidden-mean}}\},
 \qquad d_{n,m,a}\le\delta_{n,m}/20.
 \label{eq:offset-parameter-bounds}
\end{equation}
Here \(s_*,d_{n,m,a},\lambda,\delta_{n,m}\) are defined in
\eqref{eq:risk-target}, \eqref{eq:noise-size},
\eqref{eq:gradient-coefficient}, and \eqref{eq:delta}, respectively.
The assertions hold for all sufficiently large \(n\), uniformly over
the allowed \(\varepsilon,a,a_{ub},m,B,\eta\).
\end{lemma}
\begin{proof}
The implicit constants below depend only on \(\varalpha,L,\Lambda,C_w\).
By \eqref{eq:risk-levels}, \(U_a\ge1\) for sufficiently large \(n\).
Since \(s_*\ge\tfrac14 e^{-F\sqrt{2\log(2/\varepsilon)}}\) by
\eqref{eq:risk-target}, we have
\(\lceil\log_2(2/s_*)\rceil\lesssim\sqrt{\log(2/\varepsilon)}\).
We first show that
\begin{equation}
 \frac{U_a+\lceil\log_2(2/s_*)\rceil}
      {\min\{a,\sqrt{m(1+a^2/n)}\}}
 \lesssim \widehat C^{-1}+(C_w')^{-1/12}.
 \label{eq:distance-budget}
\end{equation}

In the regime \eqref{eq:offset-regime}, the denominator is \(a\).
By \eqref{eq:delta}, \eqref{eq:local-gap-bound}, and the width
bounds \eqref{eq:width},
\[
 \delta_{n,m}\lesssim(C_w')^{-1/2},\qquad
 \gamma_{n,m}\lesssim (C_w')^{-1/2}+(C_w')^{-1/12}+(C_w')^{-1/8}.
\]
Thus \eqref{eq:distance-budget} follows from \(U_a=40F/\sqrt\varalpha+a\gamma_{n,m}\)
and \eqref{eq:separation-assumption}. Also,
\(\delta_{n,m}\gtrsim\sqrt{(K+1)\log n/n}\) since \(m\le C_w n\),
and \(d_{n,m,a}\le\delta_{n,m}/20\) by
Remark~\ref{rem:energy-displacement}.
This gives \eqref{eq:offset-parameter-bounds} for sufficiently large \(C_w'\)
and \(n\).

Outside \eqref{eq:offset-regime}, \(a\gtrsim\sqrt m\). Hence
\[
 \frac{\sqrt{1+a^2/n}}{\min\{a,\sqrt{m(1+a^2/n)}\}}
 =\max\left\{\frac{\sqrt{1+a^2/n}}a,\frac1{\sqrt m}\right\}
 \lesssim\frac1{\sqrt m},
\]
where we used \(m\le C_w n\). By \eqref{eq:risk-levels}, the left hand
side of \eqref{eq:distance-budget} is therefore at most a constant times
\[
 \frac{\sqrt{(K+1)\log n}+\sqrt{\log(2/\varepsilon)}}{\sqrt m}
 \lesssim (C_w')^{-1/2}.
\]

Choose \(\widehat C\) large enough that \(a\ge\max\{1,a_{\ref{prop:gradient}}\}\).
By the definition of \(T_a\) in \eqref{eq:stages},
\[
 \sqrt{T_a\eta s_*}
 \le\sqrt{\tau_0s_*}+\frac{\sqrt{32(U_as_*+1)}}{\lambda a}
                     +\sqrt{\eta s_*}.
\]
The first term vanishes outside the main regime \eqref{eq:offset-regime}. In that
regime, \(\min\{1,\sqrt{m(1+a^2/n)}/a\}=1\), and \eqref{eq:stages}
gives \(\sqrt{\tau_0s_*}\lesssim m^{-1/4}\) by \eqref{eq:width}.
Since \(U_a\ge1\), the second term is at most \(8U_a/(\lambda a)\).
Finally, by \eqref{eq:learning-rate} and
\((m+a^2)\min\{1,m(1+a^2/n)/a^2\}\ge m\),
\[
 \frac{\sqrt{\eta s_*}}{\min\{1,\sqrt{m(1+a^2/n)}/a\}}
 \le\frac1{\sqrt m}.
\]
Combining these bounds with Remark~\ref{rem:energy-displacement}
gives
\[
 \begin{aligned}
 \frac{\sqrt{T_a\eta s_*}+d_{n,m,a}}{\min\{1,\sqrt{m(1+a^2/n)}/a\}}
 &\le\frac{8U_a}{\lambda\min\{a,\sqrt{m(1+a^2/n)}\}}
       +Cm^{-1/4}
       +\frac{r_{\ref{prop:gradient}}}{8}.
 \end{aligned}
\]
Divide the left hand side of \eqref{eq:parameter-distance-budget}
by \(\min\{1,\sqrt{m(1+a^2/n)}/a\}\) and use the preceding estimate.
The terms involving \(U_a\) and the number of risk levels contribute
at most
\[
 \frac{10U_a+3\lceil\log_2(2/s_*)\rceil}
      {\lambda\min\{a,\sqrt{m(1+a^2/n)}\}}
 \le\frac{r_{\ref{prop:gradient}}}{8}
\]
by \eqref{eq:distance-budget} for sufficiently large
\(\widehat C,C_w'\). Since \(m\ge\log n\), we also have
\(Cm^{-1/4}\le r_{\ref{prop:gradient}}/8\) for sufficiently large \(n\).
These two bounds and the contribution \(r_{\ref{prop:gradient}}/8\)
from \(d_{n,m,a}\) prove \eqref{eq:parameter-distance-budget}.
The first two bounds alone give
\(\sqrt{T_a\eta s_*}\le r_{\ref{prop:gradient}}/4\).
Thus \(T_a\le r_{\ref{prop:gradient}}^2/(16\eta s_*)\), and the lower
bound in \eqref{eq:Gamma} gives \(1\le T_a\le T\) by integrality.
\end{proof}

\medskip

\begin{lemma}[Descent from a controlled risk level]
\label{lem:controlled-risk-descent}
Under the assumptions of Lemma~\ref{lem:parameter-bounds}, take \(n\)
sufficiently large for its conclusions to hold. Fix an initialization
in the event of Proposition~\ref{prop:gradient} and a realization of the
SGD samples for which the conclusions of Lemma~\ref{lem:energy} hold.
Let \(\tau\) be the exit time defined in Lemma~\ref{lem:energy}.
Suppose an integer \(0\le\sigma_0\le T\), with \(\sigma_0<\tau\), satisfies
\[
 R(\theta_{\sigma_0})\le U_a,\qquad \sigma_0\eta\le\tau_0.
\]
In the main regime \eqref{eq:offset-regime}, suppose additionally that
\(\norm{\theta_{\sigma_0}-\theta_0}\le\delta_{n,m}/4\).
Then \(\tau>T\) and \(R(\theta_T)\le s_*\).
\end{lemma}
\begin{proof}
We first follow the trajectory until the risk falls below \(s_*/2\)
or the parameters leave the neighborhood of Proposition~\ref{prop:gradient}.
Put
\[
 N=T\wedge\inf\Bigl\{k\ge\sigma_0:\ R(\theta_k)<s_*/2
 \ \text{or}\quad
 \norm{\theta_k-\theta_0}>
 r_{\ref{prop:gradient}}\min\{1,\sqrt{m(1+a^2/n)}/a\}\Bigr\}.
\]
Since \(\sigma_0<\tau\) and this radius is at most \(r_{\ref{prop:gradient}}\),
we have \(N\le T\wedge\tau\). Thus \eqref{eq:noise-displacement} and
\eqref{eq:energy} hold up to and including \(N\), and
\eqref{eq:gradient-R} holds for every \(\sigma_0\le k<N\).

We group the indices \(\sigma_0\le k<N\) according to the size of
\(R(\theta_k)\).
For any nonempty subset \(I\) of these indices, \eqref{eq:energy}
applied from \(i=\min I\) to \(N\) gives
\begin{equation}
 \eta\sum_{k\in I}\norm{\nabla R(\theta_k)}^2
 \le\eta\sum_{k=i}^{N-1}\norm{\nabla R(\theta_k)}^2
 \le\tfrac43(R(\theta_i)+s_*/400).
 \label{eq:subset-energy}
\end{equation}

First consider \(I_{\ge1}=\{k:\sigma_0\le k<N,\ R(\theta_k)\ge1\}\).
Applying \eqref{eq:energy} on \([\sigma_0,N]\) and using
\(R(\theta_{\sigma_0})\le U_a\) and \(U_a\ge1\), we obtain
\[
 \eta\sum_{k\in I_{\ge1}}\norm{\nabla R(\theta_k)}^2
 \le\tfrac43(U_a+s_*/400)\le2U_a.
\]
For \(k\in I_{\ge1}\), \eqref{eq:gradient-R} and
\eqref{eq:gradient-coefficient} give
\(\norm{\nabla R(\theta_k)}\ge\lambda a\).
Bounding one or both factors in each squared norm from below by
\(\lambda a\) gives, respectively,
\[
 \eta\sum_{k\in I_{\ge1}}\norm{\nabla R(\theta_k)}
 \le\frac{2U_a}{\lambda a},
 \qquad \eta|I_{\ge1}|\le\frac{2U_a}{\lambda^2a^2}.
\]

Next, put \(q_j=2^j s_*/2\) for integers \(j\ge0\).
Since \(q_j<1\) exactly when \(j<\log_2(2/s_*)\), the sets
\[
 I_j=\{k:\sigma_0\le k<N,\ q_j\le R(\theta_k)<\min\{2q_j,1\}\},
 \quad 0\le j<\lceil\log_2(2/s_*)\rceil,
\]
partition the indices with \(s_*/2\le R(\theta_k)<1\).
By \eqref{eq:subset-energy},
\[
 \eta\sum_{k\in I_j}\norm{\nabla R(\theta_k)}^2
 \le\tfrac43(2q_j+s_*/400)\le3q_j.
\]
On \(I_j\), \eqref{eq:gradient-R} and \eqref{eq:gradient-coefficient}
give \(\norm{\nabla R(\theta_k)}\ge\lambda a q_j\).
As above, it follows that
\[
 \eta\sum_{k\in I_j}\norm{\nabla R(\theta_k)}\le\frac3{\lambda a},
 \qquad \eta|I_j|\le\frac3{\lambda^2a^2q_j}.
\]
There are \(\lceil\log_2(2/s_*)\rceil\) such indices \(j\), and
\[
 \sum_{j=0}^{\lceil\log_2(2/s_*)\rceil-1}\frac1{q_j}
 =\frac2{s_*}\sum_{j=0}^{\lceil\log_2(2/s_*)\rceil-1}2^{-j}
 \le\frac2{s_*}\sum_{j=0}^{\infty}2^{-j}=\frac4{s_*}.
\]
By the definition of \(N\), every \(\sigma_0\le k<N\) satisfies
\(R(\theta_k)\ge s_*/2\). Summing over \(j\) and adding the bounds
for \(I_{\ge1}\), with empty sets contributing zero, gives
\begin{equation}
 \begin{aligned}
 \eta\sum_{k=\sigma_0}^{N-1}\norm{\nabla R(\theta_k)}
 \le\frac{2U_a+3\lceil\log_2(2/s_*)\rceil}{\lambda a},\qquad
 \eta(N-\sigma_0)
 \le\frac{2U_a+12/s_*}{\lambda^2a^2}.
 \end{aligned}
 \label{eq:stage-sums}
\end{equation}

Since \(\sigma_0\eta\le\tau_0\), the second bound in
\eqref{eq:stage-sums}, the definition \eqref{eq:stages} of \(T_a\)
and Lemma~\ref{lem:parameter-bounds} give
\[
 N\eta\le\tau_0+\frac{2U_a+12/s_*}{\lambda^2a^2}
 <T_a\eta\le T\eta.
\]
Thus \(N<T\). To rule out exit at \(N\), apply
\eqref{eq:noise-displacement} on \([\sigma_0,N]\), the first bound in
\eqref{eq:stage-sums} and \eqref{eq:parameter-distance-budget}. We obtain
\[
 \begin{aligned}
 \norm{\theta_N-\theta_0}
 &\le\norm{\theta_{\sigma_0}-\theta_0}
       +\eta\sum_{k=\sigma_0}^{N-1}\norm{\nabla R(\theta_k)}+d_{n,m,a}\\
 &\le\norm{\theta_{\sigma_0}-\theta_0}
       +\frac{r_{\ref{prop:gradient}}}{2}
         \min\{1,\sqrt{m(1+a^2/n)}/a\}.
 \end{aligned}
\]
Under \eqref{eq:offset-regime}, the minimum equals one and the starting
distance is at most \(\delta_{n,m}/4\le r_{\ref{prop:gradient}}/64\)
by \eqref{eq:offset-parameter-bounds}. Otherwise \(\tau_0=0\), so
\(\sigma_0=0\). In either case the distance at \(N\) is strictly below
the radius in the definition of \(N\). Hence \(R(\theta_N)<s_*/2\).

Set \(t=T\wedge\tau\). Applying \eqref{eq:energy} in
Lemma~\ref{lem:energy} on \([N,t]\) gives
\[
 R(\theta_t)+\tfrac34\eta\sum_{k=N}^{t-1}\norm{\nabla R(\theta_k)}^2
 \le R(\theta_N)+s_*/400\le\tfrac9{16}s_*.
\]
Thus \(R(\theta_t)<s_*\) and, by nonnegativity of the risk,
Cauchy--Schwarz and \eqref{eq:Gamma},
\[
 \eta\sum_{k=N}^{t-1}\norm{\nabla R(\theta_k)}
 \le\sqrt{3T\eta s_*/4}\le\frac{\sqrt3}{4}r_{\ref{prop:gradient}}.
\]
Apply \eqref{eq:noise-displacement} on the entire interval
\([\sigma_0,t]\) to bound the accumulated sampling error by a single
\(d_{n,m,a}\). Splitting the
sum at \(N\) and using \eqref{eq:stage-sums} and
\eqref{eq:parameter-distance-budget} for the first part, we get
\[
 \begin{aligned}
 \norm{\theta_t-\theta_0}
 &\le\norm{\theta_{\sigma_0}-\theta_0}
    +\left(\eta\sum_{k=\sigma_0}^{N-1}\norm{\nabla R(\theta_k)}+d_{n,m,a}\right)
    +\eta\sum_{k=N}^{t-1}\norm{\nabla R(\theta_k)}\\
 &\le\left(\frac1{64}+\frac12+\frac{\sqrt3}{4}\right)r_{\ref{prop:gradient}}
 < r_{\ref{prop:gradient}}.
 \end{aligned}
\]
By the definition of \(\tau\), this rules out \(t=\tau\).
Hence \(\tau>T\) and \(R(\theta_T)<s_*\).
\end{proof}

\begin{proof}[Proof of Theorem~\ref{thm:main}]
Take \(C=\sqrt{2}F\) in the exponents in \eqref{eq:learning-rate} and
\eqref{eq:complexity}, and \(c_\eta,c_T\) as in \eqref{eq:actual-eta}
and \eqref{eq:Gamma}.
Choose \(\widehat C,C_w'\) sufficiently large for
Lemma~\ref{lem:parameter-bounds} and the width assumptions of the
earlier initialization estimates.
Intersect the initialization events of Lemmas~\ref{lem:norms},
\ref{lem:initial-loss}, \ref{lem:nondegeneracy}, and~\ref{lem:initial-score},
and Proposition~\ref{prop:gradient}.
When \eqref{eq:offset-regime} holds, also include the event
of Corollary~\ref{cor:gates} at \(d=\delta_{n,m}\), the event of
Lemma~\ref{lem:local-gap} at this same radius, and the event of
Lemma~\ref{lem:hidden-mean}, including the first bound in
\eqref{eq:activation-lower-tail} for \(\ell=L-1\).
In this regime, \eqref{eq:offset-parameter-bounds} in
Lemma~\ref{lem:parameter-bounds} gives
\(n^{-1}\le\delta_{n,m}\le\min\{1/2,r_{\ref{lem:hidden-mean}}\}\),
as required by these statements. In particular, all the hypotheses
of Lemma~\ref{lem:offset-gradient} then hold.
Let \(c_{\rm init}>0\) be the smallest coefficient of \(m\) in the
factors \(e^{-cm}\) in these failure bounds. Enlarge \(C_w'\), if
necessary, so that \(c_{\rm init}C_w'\ge20\).

Fix an initialization in this intersection. By \eqref{eq:actual-eta}
and \eqref{eq:Gamma}, \eqref{eq:small-constant} holds and \(T\eta\le H\).
We may therefore take the conditional training sample event of
Lemma~\ref{lem:energy}. We show that the first iterate with
\(R(\theta_k)\le U_a\) satisfies the hypotheses of
Lemma~\ref{lem:controlled-risk-descent}.

Suppose first that \eqref{eq:offset-regime} holds. With \(U_a\)
from \eqref{eq:risk-levels}, set
\[
 \sigma_0=T\wedge\inf\bigl\{k\ge0:
 R(\theta_k)\le U_a\ \text{or}\ \norm{\theta_k-\theta_0}>\delta_{n,m}\bigr\},
 \qquad \inf\varnothing=\infty.
\]
The exit radius \(r_{\ref{prop:gradient}}\) in Lemma~\ref{lem:energy}
exceeds \(\delta_{n,m}\) by \eqref{eq:offset-parameter-bounds}.
Thus \(\sigma_0\le T\wedge\tau\). For every \(k<\sigma_0\) we have
\(\norm{\theta_k-\theta_0}\le\delta_{n,m}\) and
\(R(\theta_k)>U_a>U_a-1\). By \eqref{eq:offset-gradient} in
Lemma~\ref{lem:offset-gradient},
\[
 \norm{\nabla R(\theta_k)}\ge
 \frac{\varalpha c_{\ref{lem:hidden-mean}}}{8}\sqrt m
 \qquad(0\le k<\sigma_0).
\]
Since \(a^2\le m\le C_w n\), \eqref{eq:energy} and
\eqref{eq:initial-loss} in Lemma~\ref{lem:initial-loss} give
\[
 \eta\sum_{k<\sigma_0}\norm{\nabla R(\theta_k)}^2
 \le\tfrac43(R(\theta_0)+s_*/400)
 \le2C_{\ref{lem:initial-loss}}\sqrt{(1+C_w)(K+1)\log n}.
\]
Dividing by the square of the gradient lower bound and by the
lower bound itself, respectively, and using \eqref{eq:stages},
\eqref{eq:delta} and \(T_a\le T\) from Lemma~\ref{lem:parameter-bounds},
we obtain
\[
 \sigma_0\eta\le\tau_0<T_a\eta\le T\eta,\qquad
 \eta\sum_{k<\sigma_0}\norm{\nabla R(\theta_k)}\le\delta_{n,m}/5.
\]
Moreover, \eqref{eq:noise-displacement} and \eqref{eq:offset-parameter-bounds}
give
\[
 \norm{\theta_{\sigma_0}-\theta_0}
 \le\delta_{n,m}/5+d_{n,m,a}\le\delta_{n,m}/4.
\]
Consequently \(\sigma_0<T\), \(\sigma_0<\tau\), and the definition
of \(\sigma_0\) forces \(R(\theta_{\sigma_0})\le U_a\).

Outside \eqref{eq:offset-regime}, take \(\sigma_0=0\).
Then \(\tau_0=0\) and \(R(\theta_0)\le U_a\) by
\eqref{eq:initial-loss} and \eqref{eq:risk-levels}.
In either case, Lemma~\ref{lem:controlled-risk-descent} gives
\(\tau>T\) and \(R(\theta_T)\le s_*\). The former proves
Remark~\ref{rem:movement} with \(r_{\ref{rem:movement}}=r_{\ref{prop:gradient}}\).
Applying Lemma~\ref{lem:classification} at \(\theta_T\) gives \eqref{eq:conclusion}.

The failure probabilities of the initialization events and the
conditional training sample event sum to at most
\[
 C'n^{-(K+20)}+C'e^{-c_{\rm init}m}+C'n e^{-cn}.
\]
By \eqref{eq:width} and \(c_{\rm init}C_w'\ge20\),
\(e^{-c_{\rm init}m}\le n^{-20(K+1)}\le n^{-(K+20)}\).
Thus the total failure probability is at most \(n^{-K}\) for sufficiently
large \(n\), under either convention for biases.

To see that the stated lower bound on \(n\) suffices, observe that the initialization
estimates are uniform in the prescribed \(a\) under their respective
hypotheses. The dimension thresholds in Lemmas~\ref{lem:energy}
and~\ref{lem:parameter-bounds} are uniform in \(\varepsilon\), and
the last failure bound is independent of \(\varepsilon\). Since
\(\log(2/\varepsilon)\ge\log 2\), all these estimates hold for
\(n\ge\lceil C_0\log(2/\varepsilon)\rceil\) with a sufficiently large
constant \(C_0\) depending only on \(\varalpha,L,\Lambda,C_w,K\).
Enlarging \(C_0\) so that
\(C_0\ge 2C_w'/C_w\) and \(C_w'(K+1)\log n+2\le C_w n/2\) for
\(n\ge C_0\log 2\) also ensures that the interval in \eqref{eq:width}
has length at least two and hence contains an even integer.
\end{proof}

\section*{AI use statement}

Initial draft of the mathematical argument was generated by AI tools
via a few rounds of prompting, 
while the author explored existing literature on mathematics of neural nets.
The proof was reviewed and revised by the author.
The argument is, to a significant extent, based on techniques developed earlier in literature,
which is indicated in respective sections.
The author is fully responsible
for the content of this paper.

\Needspace{14\baselineskip}

\end{document}